\documentclass[10pt,twocolumn,letterpaper]{article}

\usepackage[pagenumbers]{cvpr}
\usepackage{algorithm}
\usepackage{algpseudocode}
\usepackage{placeins}
\DeclareUnicodeCharacter{2206}{\ensuremath{\Delta}}
\AtBeginDocument{\raggedbottom}

\ifdefined\UWTableStyleLoaded
\else
\newcommand{\UWTableStyleLoaded}{}
\usepackage{array}
\usepackage{colortbl}
\usepackage{multirow}
\usepackage{tabularx}

\definecolor{UWOurBackground}{RGB}{232,243,255}
\definecolor{UWVariantBackground}{RGB}{244,249,255}
\definecolor{UWGroupBackground}{gray}{0.95}
\newcommand{\UWDojoFont}{\scriptsize}
\newcommand{\UWTwinFont}{\footnotesize}
\newcommand{\UWDynamicsFont}{\footnotesize}
\newcommand{\UWPretrainHeader}{{\renewcommand{\arraystretch}{1}\begin{tabular}[c]{@{}c@{}}\textbf{Embodied}\\\textbf{Pretraining}\end{tabular}}}
\newcommand{\UWYes}{\ensuremath{\checkmark}}
\newcommand{\UWNo}{\ensuremath{\times}}
\fi

\usepackage{chapterbib}
\newif\ifUWSuppHasCitations
\makeatletter
\pretocmd{\NAT@sort@cites}{\global\UWSuppHasCitationstrue}{}{\PackageError{uniwave}{Cannot track natbib citations}{Check the natbib setup.}}
\pretocmd{\nocite}{\global\UWSuppHasCitationstrue}{}{\PackageError{uniwave}{Cannot track nocite}{Check the natbib setup.}}
\makeatother

\definecolor{cvprblue}{rgb}{0.21,0.49,0.74}
\usepackage[pagebackref,breaklinks,colorlinks,allcolors=cvprblue]{hyperref}

\def\confName{CVPR}
\def\confYear{2027}

\title{UniWAVE: Unifying World as Video for Embodied Intelligence}

\usepackage{fontawesome5,pifont}
\author{\begin{minipage}{\dimexpr\textwidth-2\tabcolsep\relax}
    \centering
    \fontsize{10.95}{13}\selectfont
    \mbox{Yikun Miao\textsuperscript{1,2,}\thanks{Equal contribution.}\textsuperscript{\phantom{*},}\thanks{This work was conducted during the author's internship at KlingAI.}}\enspace
    \mbox{Hongrui Yin\textsuperscript{1,}\footnotemark[1]}\enspace
    \mbox{Zhiming Liu\textsuperscript{1,}\footnotemark[1]}\enspace
    \mbox{Teng Xi\textsuperscript{2}}\enspace
    \mbox{Xiaoyi Pang\textsuperscript{1}}\\[1pt]
    \mbox{Quanxin Shou\textsuperscript{1}}\enspace
    \mbox{Ziyu Wang\textsuperscript{1}}\enspace
    \mbox{Bohai Gu\textsuperscript{1}}\enspace
    \mbox{Haodong Wang\textsuperscript{1}}\enspace
    \mbox{Guoxin Zhang\textsuperscript{2}}\enspace
    \mbox{Pengfei Wan\textsuperscript{2}}\enspace
    \mbox{Song Guo\textsuperscript{1,}\thanks{Corresponding author: Song Guo (\href{mailto:songguo@cse.ust.hk}{\texttt{songguo@cse.ust.hk}}).}}\\[3pt]
    {\normalfont\normalsize\color{black!75}
      \textsuperscript{1}The Hong Kong University of Science and Technology (HKUST)\qquad\textsuperscript{2}KlingAI Research}\\[5pt]
    {\normalfont\normalsize\bfseries\href{https://joshmiao.github.io/UniWAVE}{\faGlobe\enspace Project Page:\enspace\texttt{https://joshmiao.github.io/UniWAVE}}}
\end{minipage}}

\makeatletter
\newcommand{\UWMakeTitle}{\begingroup
    \patchcmd{\@maketitle}{\vskip .375in}{\vskip 8pt}{}{\PackageError{uniwave}{Cannot adjust title top spacing}{Check cvpr.sty.}}
    \patchcmd{\@maketitle}{\vspace*{12pt}}{\vspace*{0pt}}{}{\PackageError{uniwave}{Cannot adjust author spacing}{Check cvpr.sty.}}
    \let\UWTitleFootnoteSymbol\@fnsymbol
    \renewcommand{\@fnsymbol}[1]{\ifnum##1=3\relax\ding{41}\else\UWTitleFootnoteSymbol{##1}\fi}
    \maketitle
  \endgroup
}
\makeatother

\begin{document}
  \UWMakeTitle
\begin{abstract}
  World Action Models (WAMs) have emerged as a promising paradigm for embodied intelligence by leveraging video models to capture physical dynamics and guide robot behavior. However, the representation gap between video and robot actions often requires additional inverse dynamics models (IDMs) or action experts to translate generated videos into executable actions, leaving visual prediction and robot control loosely coupled. Recent approaches seek to bridge this gap by rendering actions directly in pixel space, enabling a shared representation for video generation and robot control. However, these methods typically rely on camera-dependent, multi-view generation capabilities acquired through specialized pretraining to recover 3D actions, limiting their generality across different robotic settings. Moreover, the high computational cost of multi-view video generation introduces substantial inference latency, making these methods impractical for closed-loop control. In this paper, we present \textbf{UniWAVE} (\textbf{Uni}fying \textbf{W}orld \textbf{A}s \textbf{V}ideo for \textbf{E}mbodied Intelligence), a general, video-only framework for efficient and accurate closed-loop robot control. Specifically, we propose a robot-centric, compact, and camera-decoupled action video representation that enables direct action prediction through video models without imposing specific requirements on observation or action configurations. Other input modalities, such as point maps, can also be directly incorporated into our framework in video form. UniWAVE also supports policy generation, action-conditioned world modeling, and inverse dynamics modeling within a unified architecture, significantly outperforming respective baselines. \textbf{Without specialized pretraining, UniWAVE achieves a success rate of 21.11\% and a score of 27.29 on the RoboDojo benchmark.} Strong results on RoboTwin 2.0 and real-world experiments further demonstrate the effectiveness of UniWAVE as an efficient and robust closed-loop video-only policy.
\end{abstract}

\section{Introduction}
\label{sec:intro}
\begin{figure}[t]
  \centering
  \captionsetup{skip=4pt}
  \includegraphics[width=\columnwidth]{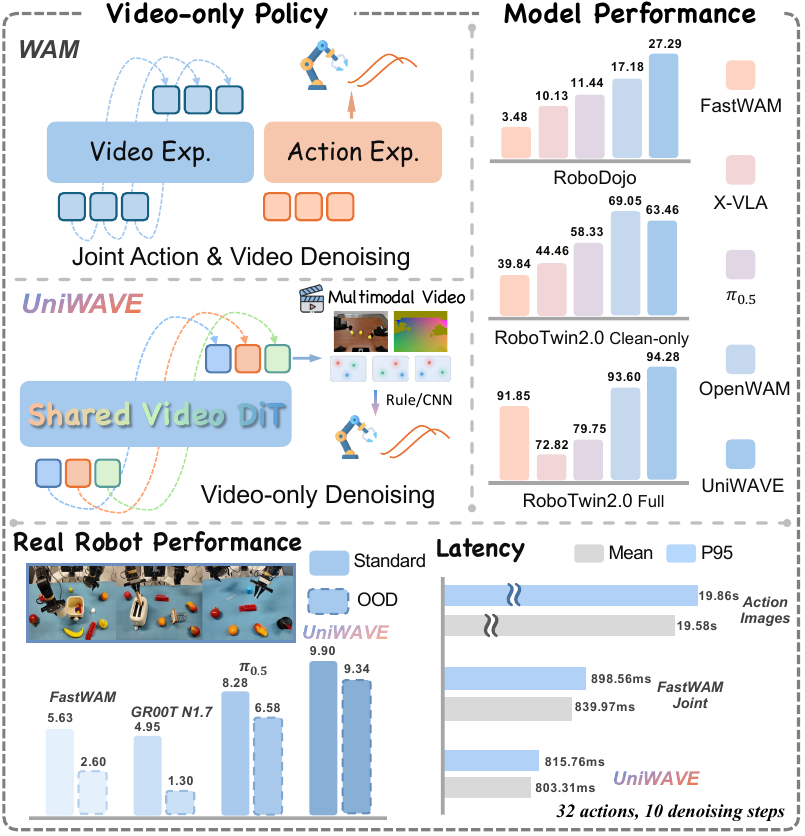}
  \caption{\textbf{Overview and performance of UniWAVE.} UniWAVE unifies robot observations and actions within a single video backbone without separate action experts, enabling efficient closed-loop control. \textbf{Without embodied pretraining}, UniWAVE outperforms competitive Vision-Language-Action Model (VLA) and WAM baselines on RoboDojo and RoboTwin 2.0, while demonstrating strong performance and generalization in real-world tasks. UniWAVE also achieves substantially lower inference latency than Action Images~\cite{zhen2026action} and lower latency than prior WAMs, highlighting its practicality as a reliable closed-loop policy.}

  \label{fig:teaser}
  \vspace{-10pt}
\end{figure}

Video generation models have attracted increasing attention in embodied AI. Trained on large-scale and diverse video datasets, these models can capture motion dynamics and physical interactions~\cite{wan2025wan,agarwal2025cosmos}, capabilities that are crucial for understanding and interacting with the physical world. Recent world models and policies built upon these pretrained backbones have demonstrated strong performance and generalization in robotics~\cite{gao2026dreamdojo,wang2026openwam,li2026causal}, offering a scalable path toward general embodied intelligence.

Action understanding and generation are central to embodied tasks: world models predict how the environment evolves under specified actions, while policy models generate executable robot actions. An appropriate action representation is therefore crucial for adapting pretrained video models to these tasks. For action-conditioned world modeling (ACWM), early approaches such as IRASim~\cite{zhu2025irasim} and DreamDojo~\cite{gao2026dreamdojo} represent actions as numerical vectors and inject them into video models through adaptive layer normalization. More recently, however, a growing body of work has identified a misalignment between these low-dimensional numerical representations and video pretraining, which limits modeling accuracy and generalization. To address this limitation, recent approaches render actions directly in pixel space, using skeletons~\cite{wang2025precise} or URDF-based robot renderings~\cite{alzayer2026masked,gu2026geniworld} as conditioning inputs, substantially improving world-modeling capability.

For policy models, generated outputs must be translated into precise, executable robot actions, yet pixel-space predictions from video models are often noisy and cannot be directly executed. Typically, an inverse dynamics model or an action expert is required to recover the underlying actions~\cite{wang2026openwam,yan2026flex}. These additional modules introduce extra parameters and hinder the direct transfer of video-modeling capabilities to robot control. Recent studies have also found that initializing an action expert with pretrained video-model weights can even yield worse performance than random initialization~\cite{ma2026open}, highlighting the gap between visual generation and numerical action prediction. To bridge this gap, Action Images~\cite{zhen2026action} proposes to render end-effector poses as multi-view images and recover actions from the geometric relationships across views, preserving the connection between action representations and video pretraining. However, accurate action recovery in this approach relies heavily on multi-view consistency and specialized pretraining, limiting its generality across different robotic settings. Moreover, the computational cost of multi-view video generation introduces substantial inference latency, making it impractical for closed-loop control~\cite{zhen2026action}.

We argue that action videos should provide precise, robot-centric representations while remaining sufficiently compact for efficient closed-loop execution. To this end, we propose \textbf{UniWAVE} (\cref{fig:teaser}), a unified video-only framework that enables reliable and efficient closed-loop robot control. First, we represent actions through direct projections onto fixed virtual planes, eliminating the need for multi-view generation and camera-specific perspective geometry. Our key insight is that preserving spatial and temporal continuity in dense 2D pixel space is sufficient to align action representations with video modeling, leaving the video model to learn their correspondence with observed or imagined scenes. This camera-decoupled representation can also reduce action-modeling errors and improve precision. Second, we introduce a compact representation that supports both bimanual manipulation and action chunking by encoding the actions of both arms over a selected time interval into a single frame. Our experiments show that, after further spatial and temporal compression by the video VAE, the resulting representations can still be efficiently and reliably decoded into executable robot actions for closed-loop control. Together, these designs enable an efficient and robust closed-loop policy with only minimal modifications to the pretrained video model. The same architecture also supports action-conditioned world modeling and inverse dynamics modeling by adjusting the corresponding clean conditions and noisy targets within a unified data format. Beyond RGB video, spatial information such as point maps can also be represented in video form and directly incorporated into our framework, enabling more precise perception for embodied manipulation.

We evaluate UniWAVE on both simulation benchmarks and real-world robotic tasks. On RoboDojo~\cite{chen2026robodojo}, UniWAVE achieves \textbf{a success rate of 21.11\% and a score of 27.29 without embodied pretraining}, outperforming the compared VLA and WAM baselines, including models pretrained on large-scale embodied datasets, such as Xiaomi-Robotics-1~\cite{team2026xiaomi} and OpenWAM-$\alpha$~\cite{wang2026openwam}. UniWAVE also substantially outperforms comparable methods on RoboTwin~2.0~\cite{chen2025robotwin} under both clean-only and full-data training settings. Additional experiments demonstrate accurate action-conditioned world modeling and inverse dynamics modeling under challenging out-of-distribution (OOD) actions. Real-world experiments across four tasks show substantial improvements over baselines in both standard and generalization settings, further demonstrating UniWAVE's effectiveness as a reliable closed-loop policy.

Our contributions are threefold:

\begin{itemize}
  \item We propose a robot-centric, camera-decoupled, and compact action video representation that supports bimanual manipulation and action chunking, eliminating the need for specialized pretraining or inference strategy.
  \item We develop UniWAVE, an efficient video-only closed-loop policy that incorporates spatial information, such as point maps, through a unified video representation and supports action-conditioned world modeling and inverse dynamics modeling within a single architecture.
  \item We demonstrate that UniWAVE substantially outperforms comparable methods on simulation benchmarks and real-world tasks, while accurately modeling world and inverse dynamics under OOD actions.
\end{itemize}

\section{Related Work}
\label{sec:related_work}
\paragraph{Generative World Models and World Action Models}
Generative video models learn priors over visual dynamics and physical interactions from large-scale video data~\cite{wan2025wan,ma2026scaling,zheng2024open,agarwal2025cosmos}. Building upon these priors, generative world models aim to predict future visual observations conditioned on actions~\cite{gao2026dreamdojo,jiang2025enerverse,gao2026lome,zhao2026rynnworld}. World action models (WAMs) further extend video backbones to robot control, demonstrating promising performance and generalization across robotic tasks~\cite{ye2026world,miao2026internw0,li2026causal,wang2026openwam,yuan2026fast,bi2026motus,guo2026unified,yan2026flex,ma2026open}. WAMs typically represent actions as numerical end-effector or joint-space commands and employ separate action modules for policy generation. Cosmos Policy~\cite{kim2026cosmos} instead uses a single video backbone for action generation, encoding numerical actions directly as latent frames within the video diffusion process. However, it still relies on numerical action representations that do not explicitly capture the spatial structure of robot motion in pixel space. A recent study~\cite{ma2026open} further shows that randomly initialized action experts can outperform those initialized with pretrained video-model weights, highlighting the gap between video pretraining and numerical action prediction. These findings motivate the exploration of action representations more closely aligned with video pretraining~\cite{alzayer2026masked,zhen2026action}.

\paragraph{Pixel-space Action Representation}
Recent works have explored pixel-space action representations to bridge the gap between numerical action representations and video generation backbones, expressing robot actions as spatially grounded visual signals~\cite{wang2025precise,jiang2025enerverse,alzayer2026masked,gu2026geniworld,kim2026robot,zhao2026rynnworld,zhen2026action}. EnerVerse-AC~\cite{jiang2025enerverse} combines projected end-effector maps with numerical action differences, while Masked Visual Actions~\cite{alzayer2026masked} uses partially revealed robot or object trajectories. GeniWorld~\cite{gu2026geniworld} renders robot motion from URDF models to condition visual predictions. More recently, Action Images~\cite{zhen2026action} extends this direction to policy learning through multi-view Gaussian heatmaps and geometric action decoding, where accurate action recovery depends on camera calibration and cross-view consistency. Motivated by the importance of spatiotemporal continuity in video modeling, UniWAVE introduces a compact, camera-independent action video representation, enabling more reliable and efficient closed-loop control while supporting action-conditioned world modeling and inverse dynamics modeling within the same architecture.

\section{Method}
\label{sec:method}
\begin{figure*}[t]
  \centering
  \captionsetup{skip=4pt}
  \includegraphics[width=\textwidth]{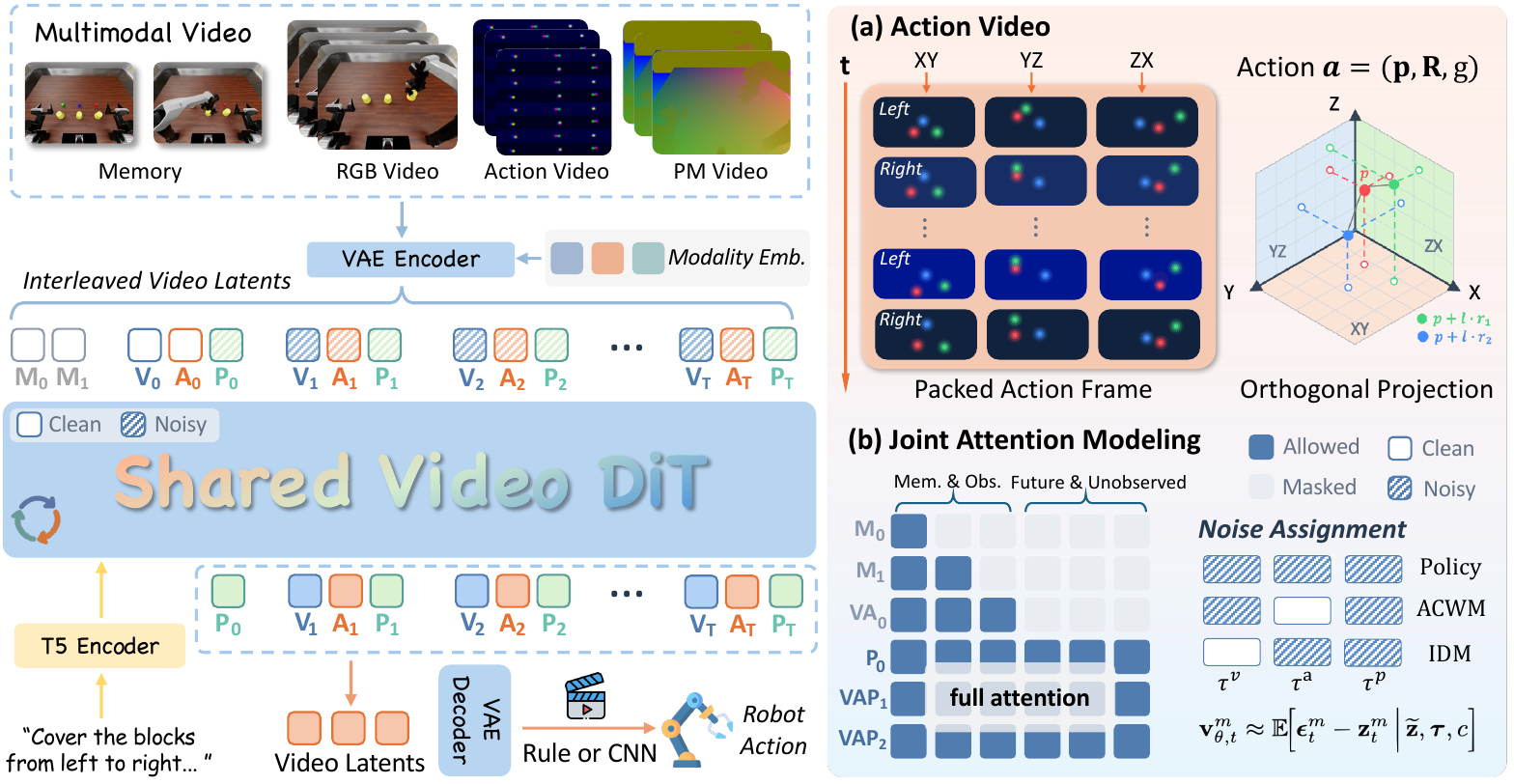}
  \caption{\textbf{Overview of UniWAVE.} UniWAVE unifies robot observations, actions, and spatial information as video streams, which are encoded into interleaved latents and jointly modeled by a shared video diffusion transformer for closed-loop robot control and world modeling. \textbf{(a) Action Video.} A robot-centric, camera-decoupled action representation projects end-effector poses onto fixed orthogonal planes and compactly encodes bimanual action chunks into video frames, enabling efficient and accurate action recovery. \textbf{(b) Joint Attention Modeling.} Structured attention integrates sparse visual memory with multimodal video latents, while modality-specific noise levels enable policy generation, action-conditioned world modeling, and inverse dynamics within a unified architecture.}
  \label{fig:method}

  \vspace{-10pt}
\end{figure*}

\subsection{Problem Formulation}
\label{sec:formulation}
As shown in~\cref{fig:method}, UniWAVE organizes all input information and output targets as video, representing RGB observations, robot actions, and point maps as video streams, denoted by $V$, $A$, and $P$, respectively. A shared frozen video VAE maps each stream to latents $\{\mathbf z_t^m\}$, where $m\in\{V,A,P\}$ identifies the modality and $t=0,\ldots,T$ indexes latent groups aligned over the same physical time interval. Given a language condition $c$, we divide the latents into observed conditions and prediction targets and use flow matching~\cite{lipman2022flow} (FM) to learn to generate the targets from noisy latents,
\begin{equation}
  \widetilde{\mathbf z}_t^m
  = (1-\tau_t^m)\,\mathbf z_t^m
  + \tau_t^m\,\boldsymbol\epsilon_t^m,
  \label{eq:fm-path}
\end{equation}
where $\boldsymbol\epsilon_t^m\sim\mathcal N(\mathbf 0,\mathbf I)$ and $\tau_t^m\in[0,1]$ is the noise level. Observed conditions are assigned $\tau_t^m=0$. The model predicts the velocity $\mathbf v_\theta=f_\theta(\widetilde{\mathbf z},\boldsymbol\tau,c;B)$ under attention mask $B$, with the objective
\begin{equation}
  \mathcal L_{\mathrm{FM}}
  = \sum_m \mathbb E\!\Bigl[
  w(\tau_t^m)\,
  \bigl\|\mathbf v_{\theta,t}^m
  - \bigl(\boldsymbol\epsilon_t^m-\mathbf z_t^m\bigr)\bigr\|_2^2
  \Bigr].
  \label{eq:fm-loss}
\end{equation}
The expectation averages over training samples, noise levels, and valid target elements of modality $m$, where $w$ is the noise-dependent training weight.

For closed-loop policy generation, the clean conditions include the current RGB observation, the encoded robot state at $t=0$, and available context such as memory. Future RGB and action latents are initialized from noise and generated jointly. Additional information that is not directly observable, \eg, the initial point map, is generated alongside future RGB and actions, providing geometric guidance during training and inference. World modeling and inverse dynamics use the same representation with different assignments of conditions and targets, as detailed in \cref{sec:unified-learning}.

\subsection{Building Robot-Centric Video Representation}
\label{sec:action-video}
An action representation for video-based control should preserve motion continuity in image space and support accurate recovery of robot commands. We therefore represent each end-effector pose through \textbf{fixed projections} in the robot coordinate system. Packing these projections across time and arms yields a compact action video that shares the same encoding and generation pipeline as RGB video.

\paragraph{Action Encoding}
Let $\mathbf a=(\mathbf p,\mathbf R,g)$ denote an end-effector command, where $\mathbf p\in\mathbb R^3$ is the position, $\mathbf R\in\mathrm{SO}(3)$ is the orientation, and $g\in[0,1]$ is the gripper openness. We represent the pose by its origin $\mathbf p$ and two axis endpoints, $\mathbf p+\ell\mathbf r_1$ and $\mathbf p+\ell\mathbf r_2$, where $\mathbf r_1,\mathbf r_2$ are the first two columns of $\mathbf R$ and $\ell$ is a fixed length. Each point $\mathbf q=[q_x,q_y,q_z]^{\mathsf T}$ is directly projected onto three orthogonal planes in the robot coordinate system:
\begin{equation}
  \pi_i(\mathbf q)=
  \begin{cases}
    [q_x,q_y]^{\mathsf T}, & i=\mathrm{XY},\\[2pt]
    [q_y,q_z]^{\mathsf T}, & i=\mathrm{YZ},\\[2pt]
    [q_z,q_x]^{\mathsf T}, & i=\mathrm{ZX}.
  \end{cases}
  \label{eq:projection}
\end{equation}
Fixed, embodiment-specific workspace bounds map each projection to image coordinates. We render the origin and two axis endpoints as Gaussian responses in the three color channels and encode continuous gripper openness in the blue background~\cite{zhen2026action}. Each plane thus yields an RGB action patch encoding both the pose and gripper state.

These fixed projections preserve the spatial and temporal continuity of robot motion in a consistent image layout. The video backbone can then learn the correspondence between these representations and RGB observations, while the robot coordinate system provides a direct geometric mapping back to executable commands. This enables accurate action recovery and efficient closed-loop control within the shared video representation.

To further build a \textbf{compact} action representation, we pack $N$ consecutive bimanual commands into a single action frame, as illustrated in \cref{fig:method} (a). Let $I_{k,i}^{b}$ denote the projection patch for command step $k$, plane $i$, and arm $b\in\{L,R\}$. The resulting frame consists of a $2N\times3$ array of rectangular patches arranged as follows:
\begingroup
  \renewcommand{\arraystretch}{1.18}
  \setlength{\arraycolsep}{7pt}
  \begin{equation}
    \mathbf A =
    \begin{bmatrix}
      I_{1,\mathrm{XY}}^{L} & I_{1,\mathrm{YZ}}^{L} & I_{1,\mathrm{ZX}}^{L} \\
      I_{1,\mathrm{XY}}^{R} & I_{1,\mathrm{YZ}}^{R} & I_{1,\mathrm{ZX}}^{R} \\[2pt]
      \vdots & \vdots & \vdots \\[2pt]
      I_{N,\mathrm{XY}}^{L} & I_{N,\mathrm{YZ}}^{L} & I_{N,\mathrm{ZX}}^{L} \\
      I_{N,\mathrm{XY}}^{R} & I_{N,\mathrm{YZ}}^{R} & I_{N,\mathrm{ZX}}^{R}
    \end{bmatrix}.
    \label{eq:action-packing}
  \end{equation}
\endgroup
Each pair of rows represents the left and right arms at a single command step, while the three columns correspond to the orthogonal planes. Consecutive packed frames form the action video, with an initial frame encoding the current robot state. This compact layout allows further spatial and temporal compression by the video VAE.

\paragraph{Action Decoding}
Our action representation enables geometric recovery of end-effector poses from their three projections. To handle generation errors and VAE compression, in addition to designing a more robust decoding strategy, we employ a lightweight CNN~\cite{he2016deep} to assist action decoding with minimal computational overhead. We find that this CNN-based decoder can accurately recover robot actions from our action video representation, providing benefits for efficient and reliable closed-loop execution. A quantitative error analysis is provided in Appendix \ref{appendix:analysis}.

\subsection{Point Map as Video}
\label{sec:pointmap}
Spatial awareness is crucial for accurate robot control, as monocular RGB observations alone cannot recover metric-scale 3D geometry. Point maps represent scene geometry as three-channel images, with each pixel encoding a 3D point. Following prior work on encoding point maps with a frozen video VAE~\cite{yan2026flex}, we construct a video stream from depth-derived coordinates. For a pixel $\mathbf u=(u_x,u_y)$ with depth $d(\mathbf u)$ and camera intrinsics $\mathbf K$,
\begin{equation}
  P(\mathbf u)=\nu\!\left(
  d(\mathbf u)\,\mathbf K^{-1}
  \begin{bmatrix}u_x\\u_y\\1\end{bmatrix}
  \right),
  \label{eq:pointmap}
\end{equation}
where $\nu$ normalizes the camera-space coordinates to the VAE input range. The three channels encode the $X$, $Y$, and $Z$ coordinates, following the same view arrangement as RGB frames. The resulting video latents provide metric-scale geometric targets alongside RGB and action latents, allowing depth supervision to shape the shared representation. During inference, the policy predicts point maps along with other data modalities.

\subsection{Unifying World As Video}
\subsubsection{Model Architecture}
\label{sec:architecture}
UniWAVE builds on Wan2.2-TI2V-5B~\cite{wan2025wan} and retains its pretrained video VAE and diffusion transformer backbone. We independently encode RGB, action, and point-map videos using the shared VAE, then interleave their temporally aligned latent groups:
\begin{equation}
  \mathbf z=\Bigl[
  \mathbf z^{M_g},\mathbf z^{M_r},
  \underbrace{\mathbf z_0^V,\mathbf z_0^A,\mathbf z_0^P}_{t=0},
  \ldots,
  \underbrace{\mathbf z_T^V,\mathbf z_T^A,\mathbf z_T^P}_{t=T}
  \Bigr].
  \label{eq:sequence}
\end{equation}
Here, $M_g$ and $M_r$ denote the global and recent memory frames described below. A shared transformer models relationships across modalities and time using modality embeddings and structured attention. We keep the VAE frozen to preserve the shared visual representation space in which all streams are encoded and decoded.

\paragraph{Memory Design}
Following recent work~\cite{miao2026internw0,guo2026video}, we use sparse visual memory and directly incorporate it into the generation context. At control step $s$, the visual context consists of the episode's initial observation, a recent observation at a fixed historical interval $\Delta$, and the current observation:
\begin{equation}
  \mathcal X_s=\{x_0,\,x_{s-\Delta},\,x_s\}.
  \label{eq:memory}
\end{equation}
The first two observations form $M_g$ and $M_r$ and are independently encoded as clean memory latents, while $x_s$ provides the current RGB frame $V_0$. Recent memory is included only when $s\geq\Delta$. This sparse context provides episode-level information and recent motion history with a small token budget.

\paragraph{Positional and Modality Embedding}
We retain the backbone's 3D RoPE embeddings~\cite{wan2025wan}. Tokens at the same latent time and spatial location share positional coordinates across modalities, while a learnable embedding identifies their source stream:
\begin{equation}
  \mathbf h_{t,\mathbf u}^m
  = \operatorname{PatchEmbed}\!\left(\widetilde{\mathbf z}_t^m\right)_{\mathbf u}
  +\mathbf e_m.
  \label{eq:embeddings}
\end{equation}
The embedding $\mathbf e_m$ distinguishes RGB, action, and point-map tokens. 3D RoPE applies the shared coordinates $(t,u_x,u_y)$ to attention queries and keys, aligning the streams temporally while preserving their spatial structure. Memory tokens occupy dedicated temporal positions before the main sequence.

\subsubsection{World Modeling and Policy Learning}
\label{sec:unified-learning}
We use the same attention mask $B$ for policy generation, action-conditioned world modeling, and inverse dynamics modeling. As illustrated in \cref{fig:method}, future RGB and action groups $V_{1:T},A_{1:T}$, together with all point-map groups $P_{0:T}$, attend to the entire main sequence and available memory. The current observation and robot state, $V_0,A_0$, attend to each other and memory. Global memory $M_g$ attends only to itself, while recent memory $M_r$ attends to both memory frames. This attention pattern combines full attention across the prediction horizon with a separate observed prefix.

UniDiffuser~\cite{bao2023one} unifies joint and conditional generation by estimating conditional expectations at modality-specific noise levels, and we adopt this formulation for our unified flow-matching objective, where the predicted velocity approximates the conditional mean of the target flow:
\begin{equation}
  \mathbf v_{\theta,t}^m
  \approx\mathbb E\!\Bigl[
  \boldsymbol\epsilon_t^m-\mathbf z_t^m
  \,\Big|\,
  \widetilde{\mathbf z},\boldsymbol\tau,c
  \Bigr].
  \label{eq:unified-flow}
\end{equation}
Here, $\widetilde{\mathbf z}$ contains all modality streams and clean observations, and $\boldsymbol\tau$ specifies their noise levels. Setting a stream's noise level to zero makes it a condition, while jointly denoising multiple noisy streams enables joint generation. For future RGB $V_{1:T}$, future actions $A_{1:T}$, and all point maps $P_{0:T}$, the three tasks use
\begin{equation}
  (\tau^V,\tau^A,\tau^P)=
  \begin{cases}
    (\tau,\tau,\tau), & \text{Policy},\\[2pt]
    (\tau,0,\tau), & \text{ACWM},\\[2pt]
    (0,\tau,\tau), & \text{IDM}.
  \end{cases}
  \label{eq:tasks}
\end{equation}
Policy generation jointly predicts future RGB, actions, and point maps. ACWM conditions on future actions, while IDM conditions on future RGB. Current observations, robot state, and available memory remain clean in all three modes.

The model is optimized using the latent flow-matching objective in \cref{eq:fm-loss} with an optional action decoding loss:
\begin{equation}
  \mathcal L=\mathcal L_{\mathrm{FM}}+\lambda\,\mathcal L_{\mathrm{act}}.
  \label{eq:action-loss}
\end{equation}
In~\cref{eq:action-loss}, $\mathcal L_{\mathrm{act}}$ measures the error between decoded and target actions, and $\lambda=1$ controls its weight.

\begin{table*}[t]
  \centering
  \captionsetup{skip=2pt}
  \caption{\textbf{Comparison on RoboDojo}~\cite{chen2026robodojo}. Success rates (SR, \%) and task scores across five capabilities. Gen-Std and Gen-Rand denote standard and randomized generalization. \textbf{Bold} and \underline{underlined} values indicate the best and second-best results, respectively.}
  \label{tab:uw-robodojo}
  \begingroup
    \UWDojoFont
    \setlength{\tabcolsep}{1.8pt}
    \renewcommand{\arraystretch}{1.1000}
    \resizebox{\textwidth}{!}{\begin{tabularx}{\textwidth}{@{}>{\columncolor{white}[0pt][\tabcolsep]}lc>{\hsize=0.9750\hsize\linewidth=\hsize\centering\arraybackslash}X>{\hsize=0.9750\hsize\linewidth=\hsize\centering\arraybackslash}X>{\hsize=0.9750\hsize\linewidth=\hsize\centering\arraybackslash}X>{\hsize=0.9750\hsize\linewidth=\hsize\centering\arraybackslash}X>{\hsize=0.9750\hsize\linewidth=\hsize\centering\arraybackslash}X>{\hsize=0.9750\hsize\linewidth=\hsize\centering\arraybackslash}X>{\hsize=0.9750\hsize\linewidth=\hsize\centering\arraybackslash}X>{\hsize=0.9750\hsize\linewidth=\hsize\centering\arraybackslash}X>{\hsize=0.9750\hsize\linewidth=\hsize\centering\arraybackslash}X>{\hsize=0.9750\hsize\linewidth=\hsize\centering\arraybackslash}X>{\hsize=0.9750\hsize\linewidth=\hsize\centering\arraybackslash}X>{\hsize=0.9750\hsize\linewidth=\hsize\centering\arraybackslash}X>{\hsize=1.1500\hsize\linewidth=\hsize\centering\arraybackslash}X>{\columncolor{white}[\tabcolsep][0pt]\hsize=1.1500\hsize\linewidth=\hsize\centering\arraybackslash}X@{}}
        \toprule
        \multirow{2}{*}{\textbf{Method}} & \multirow{2}{*}{\UWPretrainHeader} & \multicolumn{2}{c}{\textbf{Gen-Std}} & \multicolumn{2}{c}{\textbf{Gen-Rand}} & \multicolumn{2}{c}{\textbf{Precision}} & \multicolumn{2}{c}{\textbf{Long-Horizon}} & \multicolumn{2}{c}{\textbf{Memory}} & \multicolumn{2}{c}{\textbf{Open}} & \multicolumn{2}{c}{\textbf{Overall $\uparrow$}} \\
        \cmidrule(lr){3-4} \cmidrule(lr){5-6} \cmidrule(lr){7-8} \cmidrule(lr){9-10} \cmidrule(lr){11-12} \cmidrule(lr){13-14} \cmidrule(lr){15-16}
        & & \textbf{SR} & \textbf{Score} & \textbf{SR} & \textbf{Score} & \textbf{SR} & \textbf{Score} & \textbf{SR} & \textbf{Score} & \textbf{SR} & \textbf{Score} & \textbf{SR} & \textbf{Score} & \textbf{SR} & \textbf{Score} \\
        \midrule
        \rowcolor{UWGroupBackground}
        \multicolumn{16}{l}{\textbf{\textit{VLA}}} \\
        StarVLA-$\alpha$~\cite{ye2026starvla} & \UWNo & 4.67 & 7.54 & 0.00 & 0.33 & 4.33 & 9.90 & 6.50 & 14.15 & 2.44 & 3.34 & 0.58 & 0.67 & 3.24 & 6.40 \\
        X-VLA~\cite{zheng2026x} & \UWYes & 12.22 & 17.90 & 1.33 & 3.04 & 12.00 & 18.32 & 9.75 & 16.53 & 3.56 & 4.76 & 0.50 & 0.55 & 6.52 & 10.13 \\
        $\pi_{0.5}$~\cite{intelligence2025pi_} & \UWYes & 14.89 & 20.93 & 1.44 & 5.82 & 5.50 & 12.40 & 14.67 & 23.54 & 4.67 & 5.89 & 1.67 & 1.98 & 6.93 & 11.44 \\
        Spatial Forcing~\cite{li2026spatial} & \UWYes & 14.89 & 21.25 & 3.78 & 6.98 & 10.58 & 17.32 & 14.58 & 23.26 & 4.11 & 5.43 & 1.58 & 1.78 & 8.04 & 12.38 \\
        Hy-Embodied-0.5-VLA~\cite{zhang2026hy} & \UWYes & 16.56 & 21.98 & 0.22 & 1.57 & 8.00 & 13.81 & 14.92 & 25.74 & 12.11 & 13.37 & 0.58 & 0.65 & 8.80 & 13.07 \\
        Xiaomi-Robotics-1~\cite{team2026xiaomi} & \UWYes & \textbf{28.00} & \textbf{35.65} & \textbf{6.00} & \textbf{11.44} & 18.83 & 26.69 & 23.67 & 38.39 & 6.56 & 7.81 & \textbf{3.58} & \textbf{3.94} & 13.93 & 20.07 \\
        Galaxea G0.5~\cite{liu2026g0} & \UWYes & 21.44 & 27.72 & 4.22 & \underline{9.20} & \underline{20.42} & 28.25 & \textbf{32.25} & \textbf{44.12} & 7.33 & 8.61 & 1.58 & 1.73 & 14.88 & 20.23 \\
        DM0.5~\cite{dexmal2026dm05} & \UWYes & 17.89 & 23.49 & 4.00 & 8.06 & 16.75 & 24.82 & 19.50 & 33.70 & \textbf{47.44} & \textbf{47.74} & \underline{2.08} & \underline{2.43} & 19.34 & 24.90 \\
        \addlinespace[2pt]
        \rowcolor{UWGroupBackground}
        \multicolumn{16}{l}{\textbf{\textit{WAM}}} \\
        Fast-WAM~\cite{yuan2026fast} & \UWNo & 2.11 & 4.33 & 0.11 & 0.34 & 0.00 & 1.96 & 5.17 & 9.14 & 3.44 & 3.55 & 0.42 & 0.42 & 2.03 & 3.48 \\
        AHA-WAM~\cite{cai2026aha} & \UWNo & 6.22 & 10.32 & 0.33 & 1.26 & 2.42 & 5.86 & 2.67 & 8.61 & 2.78 & 2.97 & 0.83 & 0.88 & 2.39 & 4.82 \\
        GigaWorld-Policy~\cite{ni2026gigaworld} & \UWNo & 5.78 & 10.28 & 0.00 & 0.41 & 1.83 & 6.15 & 8.92 & 15.51 & 2.22 & 3.46 & 0.50 & 0.54 & 3.27 & 6.20 \\
        X-WAM~\cite{guo2026unified} & \UWNo & 5.33 & 11.24 & 1.33 & 3.54 & 1.83 & 6.72 & 9.08 & 17.47 & 4.67 & 6.32 & 0.25 & 0.57 & 3.83 & 7.69 \\
        OpenWAM-$\alpha$~\cite{wang2026openwam} & \UWYes & 25.56 & 33.16 & 4.11 & 8.26 & 9.25 & 18.45 & 25.33 & 34.93 & 9.11 & 10.41 & 1.08 & 1.41 & 11.92 & 17.18 \\
        \midrule
        \rowcolor{UWOurBackground}
        \textbf{UniWAVE} & \UWNo & \underline{26.89} & \underline{35.01} & \underline{4.44} & 7.01 & \textbf{21.00} & \textbf{31.14} & \underline{28.33} & \underline{42.90} & \underline{38.89} & \underline{39.17} & 1.67 & 2.21 & \textbf{21.11} & \textbf{27.29} \\
        \rowcolor{UWVariantBackground}
        \hspace{1em}\textit{w/o PM} & \UWNo & 26.56 & 33.75 & 4.22 & 7.50 & 19.58 & \underline{30.70} & 25.75 & 41.37 & 36.11 & 36.44 & 0.83 & 1.20 & \underline{19.53} & \underline{26.07} \\
        \bottomrule
      \end{tabularx}
  }\endgroup
  \vspace{-10pt}
\end{table*}

\section{Experiment}
\label{sec:experiment}
\subsection{Benchmarks}
We evaluate UniWAVE on two simulation benchmarks.

\paragraph{RoboDojo}
RoboDojo~\cite{chen2026robodojo} comprises 42 bimanual manipulation tasks spanning five capability dimensions: \emph{generalization}, \emph{memory}, \emph{precision}, \emph{long-horizon execution}, and \emph{open-vocabulary instruction}. Beyond short-horizon pick-and-place behaviors, these tasks involve challenging multi-stage interactions, precision-sensitive manipulation, and diverse object and scene configurations, providing a comprehensive evaluation of robotic manipulation capabilities.

\vspace{-10pt}

\paragraph{RoboTwin 2.0}
RoboTwin 2.0~\cite{chen2025robotwin} provides 50 bimanual tabletop manipulation tasks, which we evaluate using the ALOHA-AgileX embodiment. It includes two evaluation conditions: \emph{\textbf{Clean}}, with standardized scene appearances, and \emph{\textbf{Rand}}, with randomized lighting, backgrounds, clutter, and table height. We consider two training settings: \emph{clean-only training}, using only Clean demonstrations, and \emph{full training}, using both Clean and Rand demonstrations.

\subsection{Implementation Details}
We initialize all UniWAVE models from the official Wan2.2-TI2V-5B checkpoint~\cite{wan2025wan}. We resize and arrange the head and two wrist camera views into a $384\times320$ composite image for both benchmarks following FastWAM~\cite{yuan2026fast}. Each training window contains nine visual frames sampled at a stride of four, together with 32 future actions. Action images encode pose markers through orthographic projections with fixed per-arm workspace normalization. Point maps (PM) store camera-frame XYZ coordinates obtained by backprojecting depth, with fixed coordinate-wise clipping and normalization. We use the AdamW~\cite{loshchilov2017decoupled} optimizer with a weight decay of $0.01$ and linear learning rate warmup over the first $5\%$ of training updates, followed by the cosine decay schedule.

On \textbf{RoboDojo}, we use the official 3,500 training demonstrations across 35 tasks. Policy models are trained with a global batch size of 512 and a peak learning rate of $10^{-4}$. On \textbf{RoboTwin 2.0}, \emph{clean-only training} uses 2,500 demonstrations, while \emph{full training} additionally includes 25,000 Rand demonstrations, yielding 27,500 demonstrations in total. Both settings use a global batch size of 256 and a peak learning rate of $2\times10^{-4}$. During inference, we execute the first 24 steps of each 32-step action chunk before replanning. Please refer to Appendix~\ref{appendix:implementation_details} for more details.

\subsection{Simulation Performance}
\subsubsection{RoboDojo}
Table~\ref{tab:uw-robodojo} compares UniWAVE against VLA and WAM baselines. Without embodied pretraining, UniWAVE achieves the highest overall success rate of $21.11\%$ and score of $27.29$, outperforming DM0.5, a strong baseline pretrained on large-scale robotic datasets, on both metrics. It also substantially outperforms pretrained OpenWAM-$\alpha$ ($11.92\%$ success rate) and WAMs trained without embodied pretraining across multiple capability dimensions. These results demonstrate the effective transfer of general video priors to robot control through a shared visual action representation.

UniWAVE achieves the best precision results and remains competitive in long-horizon execution and memory. The variant without PM already surpasses all baselines in overall success ($19.53\%$), while adding PM further improves these capabilities and raises success to $21.11\%$. This supports the complementary value of geometric supervision on challenging manipulation tasks. Randomized and open-vocabulary settings leave room for further improvement.

\subsubsection{RoboTwin 2.0}
\begin{table*}[t]
  \centering
  \captionsetup{skip=4pt}
  \caption{\textbf{Comparison on RoboTwin 2.0}~\cite{chen2025robotwin}. Success rates (\%) under clean-only and full training. Clean and Rand. denote clean and randomized evaluation. \textbf{Bold} and \underline{underlined} values indicate the best and second-best results, respectively.}
  \label{tab:uw-robotwin}
  \captionsetup[subtable]{position=top,justification=centering,singlelinecheck=false,labelfont=bf,textfont=bf}
  \makebox[\textwidth][c]{\begin{subtable}[t]{\dimexpr(\textwidth-\columnsep)/2\relax}
      \centering
      \captionsetup{skip=2pt}
      \caption{Clean-only training}
      \label{tab:uw-robotwin-clean}
      \begingroup
        \UWTwinFont
        \setlength{\tabcolsep}{2.2pt}
        \renewcommand{\arraystretch}{1.1000}
        \resizebox{0.95\linewidth}{!}{\begin{tabularx}{\linewidth}{@{}>{\columncolor{white}[0pt][\tabcolsep]}lc>{\hsize=0.9250\hsize\linewidth=\hsize\centering\arraybackslash}X>{\hsize=0.9250\hsize\linewidth=\hsize\centering\arraybackslash}X>{\columncolor{white}[\tabcolsep][0pt]\hsize=1.1500\hsize\linewidth=\hsize\centering\arraybackslash}X@{}}
            \toprule
            \textbf{Method} & \UWPretrainHeader & \textbf{Clean} & \textbf{Rand.} & \textbf{Avg.} $\uparrow$ \\
            \midrule
            \rowcolor{UWGroupBackground}
            \multicolumn{5}{l}{\textbf{\textit{VLA}}} \\
            StarVLA~\cite{community2026starvla} & \UWNo & 46.52 & 3.16 & 24.84 \\
            EventVLA~\cite{yang2026eventvla} & \UWNo & 65.58 & 15.74 & 40.66 \\
            GR00T-N1.7~\cite{bjorck2025gr00t} & \UWYes & 43.60 & 20.70 & 32.15 \\
            GalaxeaVLA (G0)~\cite{jiang2509galaxea} & \UWYes & 62.72 & 12.72 & 37.72 \\
            Xiaomi-Robotics-0~\cite{cai2026xiaomi} & \UWYes & 62.86 & 18.22 & 40.54 \\
            X-VLA~\cite{zheng2026x} & \UWYes & 67.96 & 20.95 & 44.46 \\
            Spatial Forcing~\cite{li2026spatial} & \UWYes & 77.18 & 26.74 & 51.96 \\
            $\pi_{0.5}$~\cite{intelligence2025pi_} & \UWYes & 70.66 & 46.00 & 58.33 \\
            GigaBrain-0.7~\cite{team2026gigabrain} & \UWYes & 66.80 & \underline{67.92} & 67.36 \\
            Qwen-RobotManip~\cite{yuan2026qwen} & \UWYes & 73.20 & 62.60 & 67.90 \\
            Qwen-RobotManip-Context~\cite{yuan2026qwen} & \UWYes & 84.70 & \textbf{69.40} & \textbf{77.05} \\
            \addlinespace[2pt]
            \rowcolor{UWGroupBackground}
            \multicolumn{5}{l}{\textbf{\textit{WAM}}} \\
            AHA-WAM~\cite{cai2026aha} & \UWNo & 64.32 & 3.20 & 33.76 \\
            Fast-WAM~\cite{yuan2026fast} & \UWNo & 77.76 & 1.92 & 39.84 \\
            X-WAM~\cite{guo2026unified} & \UWYes & 69.98 & 25.84 & 47.91 \\
            4D-WAM~\cite{yang20264d} & \UWYes & 81.50 & 41.80 & 61.65 \\
            OpenWAM-$\alpha$~\cite{wang2026openwam} & \UWYes & 89.40 & 48.70 & 69.05 \\
            OLA-Sem (UniWAM)~\cite{chen2026uniwam} & \UWYes & 75.12 & 67.56 & \underline{71.34} \\
            \midrule
            \rowcolor{UWOurBackground}
            \textbf{UniWAVE} & \UWNo & \textbf{91.32} & 35.60 & 63.46 \\
            \rowcolor{UWVariantBackground}
            \hspace{1em}\textit{w/o PM} & \UWNo & \underline{90.20} & 33.20 & 61.70 \\
            \bottomrule
          \end{tabularx}
      }\endgroup
    \end{subtable}\hspace{6pt}\begin{subtable}[t]{\dimexpr(\textwidth-\columnsep)/2\relax}
      \centering
      \captionsetup{skip=2pt}
      \caption{Full training}
      \label{tab:uw-robotwin-full}
      \begingroup
        \UWTwinFont
        \setlength{\tabcolsep}{2.2pt}
        \renewcommand{\arraystretch}{1.1000}
        \resizebox{0.95\linewidth}{!}{\begin{tabularx}{\linewidth}{@{}>{\columncolor{white}[0pt][\tabcolsep]}lc>{\hsize=0.9250\hsize\linewidth=\hsize\centering\arraybackslash}X>{\hsize=0.9250\hsize\linewidth=\hsize\centering\arraybackslash}X>{\columncolor{white}[\tabcolsep][0pt]\hsize=1.1500\hsize\linewidth=\hsize\centering\arraybackslash}X@{}}
            \toprule
            \textbf{Method} & \UWPretrainHeader & \textbf{Clean} & \textbf{Rand.} & \textbf{Avg.} $\uparrow$ \\
            \midrule
            \rowcolor{UWGroupBackground}
            \multicolumn{5}{l}{\textbf{\textit{VLA}}} \\
            StarVLA~\cite{community2026starvla} & \UWNo & 88.18 & 88.32 & 88.25 \\
            X-VLA~\cite{zheng2026x} & \UWYes & 72.80 & 72.84 & 72.82 \\
            $\pi_{0.5}$~\cite{intelligence2025pi_} & \UWYes & 82.70 & 76.80 & 79.75 \\
            Qwen-RobotManip~\cite{yuan2026qwen} & \UWYes & 93.40 & 92.50 & 92.95 \\
            Galaxea G0.5~\cite{liu2026g0} & \UWYes & 93.70 & 92.80 & 93.25 \\
            Qwen-RobotManip-Context~\cite{yuan2026qwen} & \UWYes & 93.70 & 94.00 & 93.85 \\
            \addlinespace[2pt]
            \rowcolor{UWGroupBackground}
            \multicolumn{5}{l}{\textbf{\textit{WAM}}} \\
            Fast-WAM~\cite{yuan2026fast} & \UWNo & 91.90 & 91.80 & 91.85 \\
            ImageWAM~\cite{zhang2026imagewam} & \UWNo & 93.20 & 93.56 & 93.38 \\
            Motus~\cite{bi2026motus} & \UWYes & 88.66 & 87.02 & 87.84 \\
            X-WAM~\cite{guo2026unified} & \UWYes & 89.76 & 90.68 & 90.22 \\
            LaWAM~\cite{chen2026lawam} & \UWYes & 92.64 & 89.80 & 91.22 \\
            LingBot-VA~\cite{li2026causal} & \UWYes & 92.93 & 91.55 & 92.24 \\
            LingBot-VA 2.0~\cite{zhang2026native} & \UWYes & 93.80 & 93.40 & 93.60 \\
            OpenWAM-$\alpha$~\cite{wang2026openwam} & \UWYes & 93.74 & 93.46 & 93.60 \\
            Next Forcing~\cite{xu2026next} & \UWYes & 94.10 & 93.50 & 93.80 \\
            ABot-M0.5~\cite{chen2026abot} & \UWYes & 94.00 & 94.20 & 94.10 \\
            Flex-$\pi$ (joint)~\cite{yan2026flex} & \UWYes & 94.34 & \underline{94.84} & \underline{94.59} \\
            \midrule
            \rowcolor{UWOurBackground}
            \textbf{UniWAVE} & \UWNo & \underline{94.50} & 94.06 & 94.28 \\
            \rowcolor{UWVariantBackground}
            \hspace{1em}\textit{w/o PM} & \UWNo & \textbf{95.24} & \textbf{95.22} & \textbf{95.23} \\
            \bottomrule
          \end{tabularx}
      }\endgroup
  \end{subtable}}
  \vspace{-10pt}
\end{table*}

With clean-only training, UniWAVE achieves the highest Clean success rate of $91.32\%$ from 2,500 demonstrations without additional embodied pretraining (Table~\ref{tab:uw-robotwin}). Its $63.46\%$ average also exceeds the compared methods without embodied pretraining. PM improves both Clean and Rand performance, supporting its value when visual diversity is limited, although some pretrained baselines remain stronger under clean-to-random transfer.

With full training, UniWAVE achieves $94.28\%$ average success, and its no-PM variant reaches the best reported average of $95.23\%$. These results further confirm robust control with UniWAVE. With most methods achieving success rates above 90\%, the modest decline with PM may reflect limited need for auxiliary geometry and a greater tendency to overfit under full training.

\begin{figure*}[!t]
  \centering
  \captionsetup{skip=4pt}
  \includegraphics[width=\textwidth]{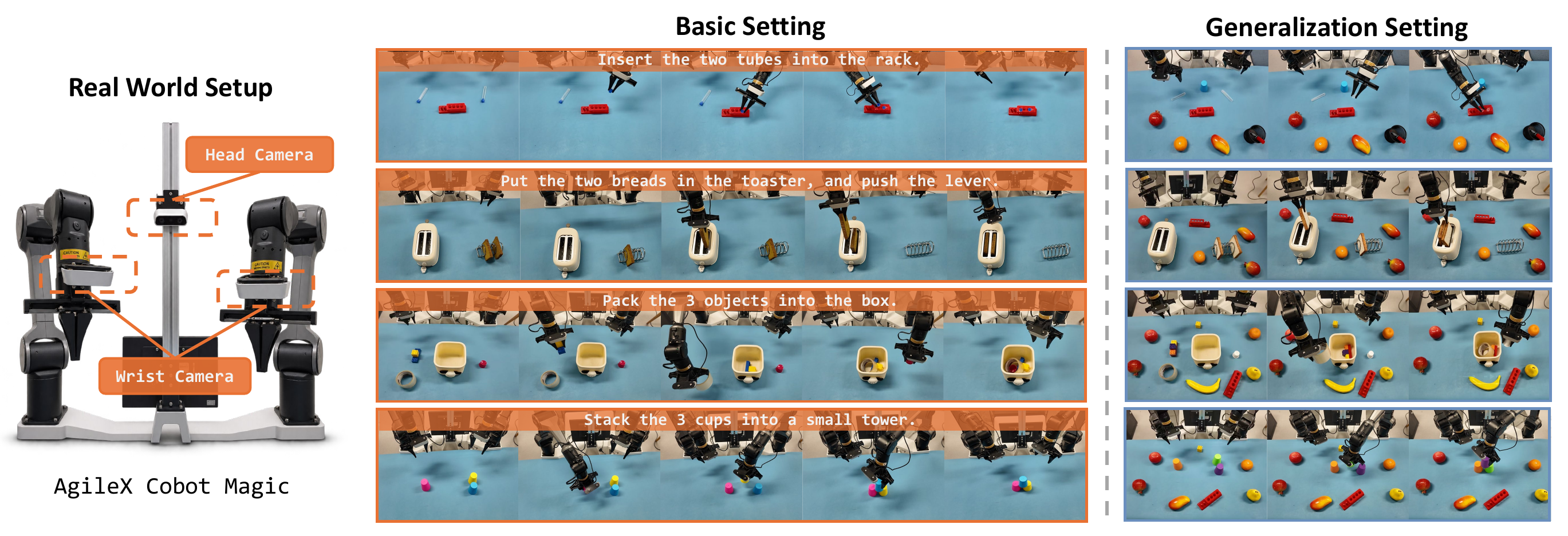}
  \caption{\textbf{Real-world experimental setup and tasks.} We evaluate UniWAVE on four manipulation tasks using the AgileX Cobot Magic platform under both basic and generalization settings: tube insertion, bread toasting, object packing, and cup stacking.}
  \label{fig:real-robot-vis}
  \vspace{-10pt}
\end{figure*}

\begin{figure}[!t]
  \centering
  \captionsetup{skip=-2pt}
  \includegraphics[width=\columnwidth]{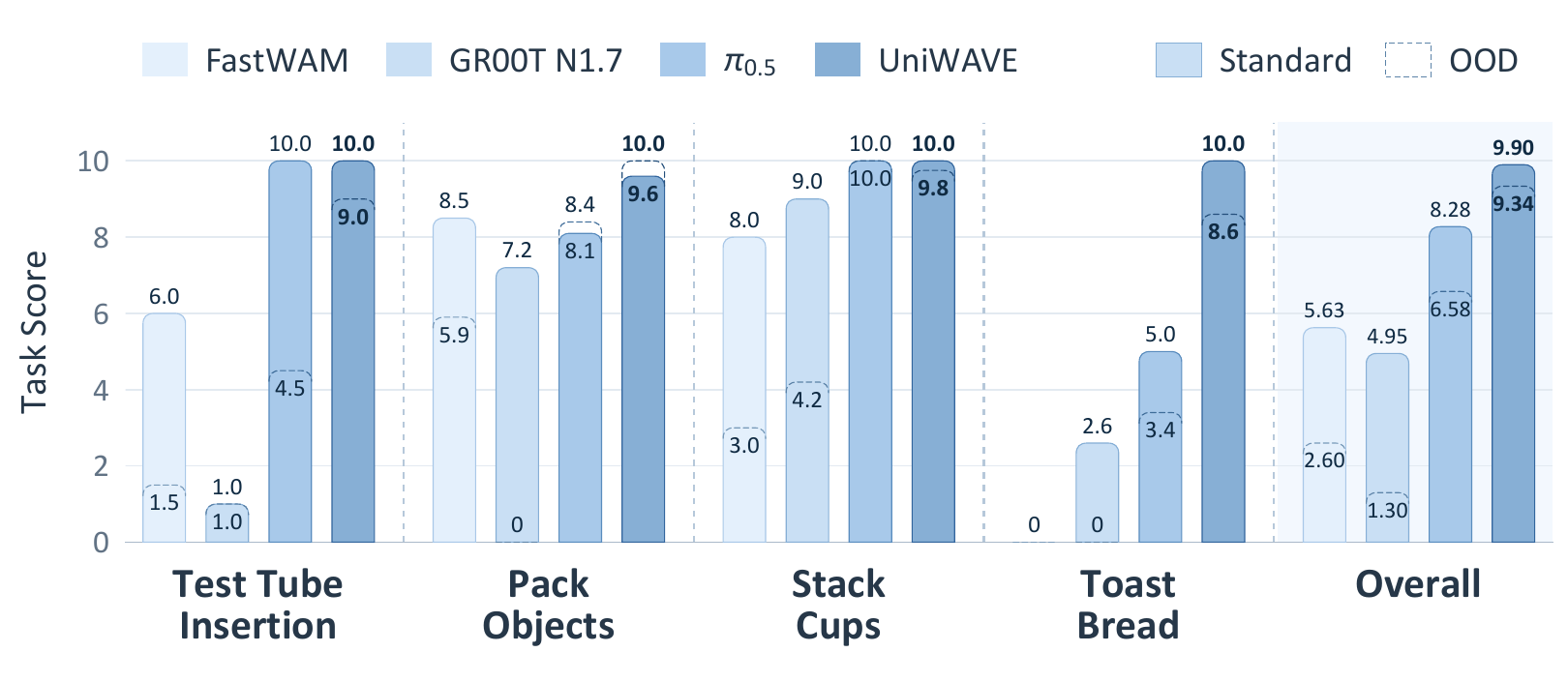}
  \caption{\textbf{Real-world task scores.} Comparison of UniWAVE with FastWAM, GR00T N1.7, and $\pi_{0.5}$ across four tasks. Solid bars show scores under standard settings, while dashed markers indicate scores under out-of-distribution (OOD) settings. Overall reports the mean across the four tasks.}
  \label{fig:real-robot-score}
  \vspace{-5pt}
\end{figure}

\subsection{World Modeling and Inverse Dynamics}
We evaluate task-specific ACWM and IDM models under two groups of conditions. \emph{Seen actions} averages results across two command-replay conditions, while \emph{perturbed actions} averages results across two perturbed-trajectory conditions. All metrics, including FVD and P95, are averaged equally across conditions. For ACWM, we compare UniWAVE against Cosmos~\cite{agarwal2025cosmos} and DreamDojo~\cite{gao2026dreamdojo}, both pretrained on large-scale action datasets. For IDM, we compare against FastWAM~\cite{yuan2026fast} and OpenWAM~\cite{wang2026openwam}, both of which use the Wan2.2-TI2V-5B backbone and numerical action representations, with the latter additionally pretrained on large-scale embodied data. FastWAM uses a similar architecture to UniWAVE, despite adopting a separate numerical action expert. Other evaluation and implementation details can be found in Appendix~\ref{appendix:implementation_details}.

\vspace{-10pt}

\paragraph{Action-Conditioned World Modeling}

Table~\ref{tab:uw-acwm} shows that UniWAVE improves video prediction in both action groups. On seen actions, it achieves a PSNR of 31.88 dB versus $29.94$ for DreamDojo, with better structural similarity~\cite{wang2004image} and perceptual quality~\cite{zhang2018unreasonable}. Under perturbed actions, it raises PSNR from $20.76$ to $23.31$ and reduces FVD~\cite{unterthiner2018towards} from $131.26$ to $86.30$. The consistent improvements under action perturbations demonstrate the effectiveness of our action representation in modeling action-conditioned visual dynamics. PM also provides further gains under perturbations.

\vspace{-10pt}

\paragraph{Inverse Dynamics Modeling}
\begin{table}[!ht]
  \centering
  \captionsetup{skip=2pt}
  \caption{\textbf{Action-conditioned world modeling.} Video prediction quality on RoboDojo. \textbf{Bold} and \underline{underlined} values indicate the best and second-best results, respectively.}
  \label{tab:uw-acwm}
  \begingroup
    \UWDynamicsFont
    \setlength{\tabcolsep}{2.5pt}
    \renewcommand{\arraystretch}{1.10}
    \resizebox{\columnwidth}{!}{\begin{tabularx}{\columnwidth}{@{}>{\columncolor{white}[0pt][\tabcolsep]}l>{\centering\arraybackslash}X>{\centering\arraybackslash}X>{\centering\arraybackslash}X>{\columncolor{white}[\tabcolsep][0pt]\centering\arraybackslash}X@{}}
        \toprule
        \textbf{Method} & \textbf{PSNR} $\uparrow$ & \textbf{SSIM} $\uparrow$ & \textbf{LPIPS} $\downarrow$ & \textbf{FVD} $\downarrow$ \\
        \midrule
        \rowcolor{UWGroupBackground}
        \multicolumn{5}{l}{\textbf{\textit{(a) Seen actions}}} \\
        Cosmos~\cite{agarwal2025cosmos} & 27.52 & 0.8581 & 0.0918 & 117.78 \\
        DreamDojo~\cite{gao2026dreamdojo} & \underline{29.94} & 0.8980 & 0.0624 & 65.11 \\
        \rowcolor{UWOurBackground}
        \textbf{UniWAVE} & \textbf{31.88} & \textbf{0.9137} & \textbf{0.0482} & \underline{49.71} \\
        \rowcolor{UWVariantBackground}
        \hspace{1em}\textit{w/o PM} & \textbf{31.88} & \underline{0.9133} & \underline{0.0498} & \textbf{49.33} \\
        \midrule
        \rowcolor{UWGroupBackground}
        \multicolumn{5}{l}{\textbf{\textit{(b) Perturbed actions}}} \\
        Cosmos~\cite{agarwal2025cosmos} & 17.57 & 0.6308 & 0.2389 & 301.23 \\
        DreamDojo~\cite{gao2026dreamdojo} & 20.76 & 0.7302 & 0.1366 & 131.26 \\
        \rowcolor{UWOurBackground}
        \textbf{UniWAVE} & \textbf{23.31} & \textbf{0.7864} & \textbf{0.0881} & \textbf{86.30} \\
        \rowcolor{UWVariantBackground}
        \hspace{1em}\textit{w/o PM} & \underline{23.19} & \underline{0.7812} & \underline{0.0919} & \underline{87.14} \\
        \bottomrule
      \end{tabularx}
  }\endgroup
\end{table}

\begin{table}[!ht]
  \centering
  \captionsetup{skip=2pt}
  \caption{\textbf{Inverse dynamics modeling.} Bimanual action reconstruction errors. \textbf{Bold} and \underline{underlined} values indicate the best and second-best results, respectively.}
  \label{tab:uw-idm}
  \begingroup
    \UWDynamicsFont
    \setlength{\tabcolsep}{1.6pt}
    \renewcommand{\arraystretch}{1.10}
    \resizebox{\columnwidth}{!}{\begin{tabularx}{\columnwidth}{@{}>{\columncolor{white}[0pt][\tabcolsep]}l>{\centering\arraybackslash}X>{\centering\arraybackslash}X>{\centering\arraybackslash}X>{\centering\arraybackslash}X>{\centering\arraybackslash}X>{\columncolor{white}[\tabcolsep][0pt]\centering\arraybackslash}X@{}}
        \toprule
        \multirow{2}{*}{\textbf{Method}} & \multicolumn{2}{c}{\textbf{Pos. (mm) $\downarrow$}} & \multicolumn{2}{c}{\textbf{Angle ($^\circ$) $\downarrow$}} & \multicolumn{2}{c}{\textbf{Gripper $\downarrow$}} \\
        \cmidrule(lr){2-3} \cmidrule(lr){4-5} \cmidrule(lr){6-7}
        & \textbf{Mean} & \textbf{P95} & \textbf{Mean} & \textbf{P95} & \textbf{Mean} & \textbf{P95} \\
        \midrule
        \rowcolor{UWGroupBackground}
        \multicolumn{7}{l}{\textbf{\textit{(a) Seen actions}}} \\
        Fast-WAM~\cite{yuan2026fast} & 2.44 & 7.05 & 0.86 & 2.98 & 0.0045 & 0.0152 \\
        OpenWAM~\cite{wang2026openwam} & 3.24 & 7.94 & 0.97 & \textbf{2.30} & 0.0059 & 0.0233 \\
        \rowcolor{UWOurBackground}
        \textbf{UniWAVE} & \textbf{1.15} & \textbf{4.47} & \textbf{0.64} & \underline{2.54} & \underline{0.0020} & \underline{0.0099} \\
        \rowcolor{UWVariantBackground}
        \hspace{1em}\textit{w/o PM} & \underline{1.27} & \underline{4.97} & \underline{0.71} & 2.83 & \textbf{0.0018} & \textbf{0.0088} \\
        \midrule
        \rowcolor{UWGroupBackground}
        \multicolumn{7}{l}{\textbf{\textit{(b) Perturbed actions}}} \\
        Fast-WAM~\cite{yuan2026fast} & 5.73 & 14.29 & 2.96 & 6.97 & 0.0291 & 0.0748 \\
        OpenWAM~\cite{wang2026openwam} & \textbf{4.13} & \textbf{9.25} & \textbf{1.97} & \textbf{4.59} & 0.0240 & \underline{0.0478} \\
        \rowcolor{UWOurBackground}
        \textbf{UniWAVE} & 4.86 & 11.45 & \underline{2.32} & \underline{6.37} & \textbf{0.0173} & \textbf{0.0446} \\
        \rowcolor{UWVariantBackground}
        \hspace{1em}\textit{w/o PM} & \underline{4.56} & \underline{10.03} & 2.92 & 7.32 & \underline{0.0186} & 0.0507 \\
        \bottomrule
      \end{tabularx}
  }\endgroup
  \vspace{-10pt}
\end{table}

On seen actions, UniWAVE achieves a mean position error of only $1.15$\,mm, compared with $2.44$\,mm for Fast-WAM and $3.24$\,mm for OpenWAM, while also achieving the lowest mean angular error (Table~\ref{tab:uw-idm}). These results suggest that preserving spatiotemporal consistency in action representations facilitates accurate pose recovery by video models. Under action perturbations, UniWAVE achieves lower mean position and angular errors than the comparable baseline Fast-WAM, while OpenWAM benefits from large-scale embodied pretraining and achieves better pose reconstruction. Overall, these results demonstrate the effectiveness and generalization of our action representation for inverse dynamics modeling.

\subsection{Real World Experiments}
\paragraph{Task Settings}
We evaluate four tasks on the AgileX Cobot Magic platform: tube insertion, bread toasting, object packing, and cup stacking (Fig.~\ref{fig:real-robot-vis}). These tasks cover precise alignment, multi-stage interactions, and coordinated manipulation. We evaluate robustness under both standard and out-of-distribution (OOD) settings, with additional objects and distractors introduced in the latter. We compare UniWAVE against FastWAM~\cite{yuan2026fast}, GR00T N1.7~\cite{bjorck2025gr00t}, and $\pi_{0.5}$~\cite{intelligence2025pi_}, using their official pretrained checkpoints and fine-tuning all baselines on the same collected data. We adopt detailed process-based task scores to provide a more comprehensive evaluation of model performance. Further training and evaluation details are provided in Appendix~\ref{appendix:implementation_details}.

\vspace{-10pt}

\paragraph{Results}
UniWAVE achieves the highest overall score in both settings: $9.90$ under standard conditions and $9.34$ under OOD conditions, compared with $8.28$ and $6.58$ for $\pi_{0.5}$ (Fig.~\ref{fig:real-robot-score}). Its strong performance and limited degradation under scene changes support compact action videos for reliable closed-loop manipulation. Together with the simulation results, these findings demonstrate effective robot control with our video-only framework.

\section{Conclusion}
\label{sec:conclusion}
In this paper, we present UniWAVE, a unified video-only framework for efficient closed-loop robot control and world modeling. By introducing a robot-centric, camera-decoupled, and compact action video representation, UniWAVE enables direct action prediction through pretrained video models without relying on specialized multi-view pretraining. Extensive experiments on simulation benchmarks and real robots demonstrate the effectiveness and generality of UniWAVE, highlighting the potential of unified video-based modeling for embodied intelligence.

\section*{LLM Usage Statement}
\label{sec:LLM_usage}
We used ChatGPT and Codex to refine the language of the manuscript, check for notation errors, and assist with code implementation and testing according to author-provided specifications. The authors take full responsibility for the manuscript, code, and reported results.

  \clearpage
\appendix
\makeatletter
\setlength{\@fptop}{0pt}
\makeatother
\interfootnotelinepenalty=10000
\setcounter{page}{1}
\renewcommand{\thepage}{S\arabic{page}}
\setcounter{figure}{0}
\setcounter{table}{0}
\renewcommand{\thefigure}{S\arabic{figure}}
\renewcommand{\thetable}{S\arabic{table}}
\renewcommand{\theHfigure}{supp.\arabic{figure}}
\renewcommand{\theHtable}{supp.\arabic{table}}
\global\UWSuppHasCitationsfalse
\maketitlesupplementary
\renewcommand{\thealgorithm}{S\arabic{algorithm}}
\section{Additional Implementation Details}
\label{appendix:implementation_details}
\subsection{Training and Evaluation Details}
\label{appendix:training_configuration}

We train separate policy, action-conditioned world model (ACWM), and inverse dynamics model (IDM) variants, each with and without point maps (PM), using the same UniWAVE architecture. Starting from Wan2.2-TI2V-5B~\cite{wan2025wan}, we fine-tune the diffusion transformer and modality embeddings while keeping the VAE and text encoder frozen. We additionally update the pretrained CNN action decoders for policy and IDM models. Tables~\ref{tab:supp-dojo-config} and~\ref{tab:supp-twin-config} summarize the training configurations for both benchmarks.

Table~\ref{tab:supp-mode-prompts} summarizes the prompts used for each task during training and inference. For policy generation, we replace \texttt{\{task\}} with the corresponding task instruction, while ACWM and IDM use fixed, task-independent prompts.

\begin{table*}[tp]
  \centering
  \begin{minipage}[t]{\columnwidth}
    \vspace{0pt}
    \centering
\caption{\textbf{RoboDojo configuration.}}
\label{tab:supp-dojo-config}
\begingroup\small
  \setlength{\tabcolsep}{3pt}
  \renewcommand{\arraystretch}{1.05}
  \begin{tabularx}{\linewidth}{@{}>{\raggedright\arraybackslash}p{0.47\linewidth}>{\centering\arraybackslash}X>{\centering\arraybackslash}X>{\centering\arraybackslash}X@{}}
    \toprule
    \multicolumn{1}{c}{\textbf{Parameter}} & \textbf{Policy} & \textbf{ACWM} & \textbf{IDM} \\
    \midrule
    \rowcolor{UWGroupBackground}
    \multicolumn{4}{l}{\textbf{\textit{(a) Model modes}}} \\
    Optimizer updates & 108,780 & 18,130 & 18,130 \\
    Future condition & None & Actions & RGB \\
    Prediction (+ optional PM) & RGB, action & RGB & Action \\
    \midrule
    \rowcolor{UWGroupBackground}
    \multicolumn{4}{l}{\textbf{\textit{(b) Data}}} \\
    Training tasks & \multicolumn{3}{c}{35} \\
    Demonstrations & \multicolumn{3}{c}{3,500} \\
    \midrule
    \rowcolor{UWGroupBackground}
    \multicolumn{4}{l}{\textbf{\textit{(c) Optimization}}} \\
    Global batch & \multicolumn{3}{c}{512} \\
    Peak learning rate & \multicolumn{3}{c}{$10^{-4}$} \\
    Optimizer & \multicolumn{3}{c}{AdamW} \\
    Precision & \multicolumn{3}{c}{BF16} \\
    Optimizer betas & \multicolumn{3}{c}{$(0.9,0.95)$} \\
    Weight decay & \multicolumn{3}{c}{$0.01$} \\
    Gradient norm cap & \multicolumn{3}{c}{$1$} \\
    Warmup fraction & \multicolumn{3}{c}{$5\%$} \\
    Final learning-rate fraction & \multicolumn{3}{c}{$1\%$ of peak} \\
    Learning-rate schedule & \multicolumn{3}{c}{Cosine} \\
    Training noise & \multicolumn{3}{c}{$\begin{gathered}\tau=5u/(1+4u)\\u\sim\mathcal{U}(0,1)\end{gathered}$} \\
    \midrule
    \rowcolor{UWGroupBackground}
    \multicolumn{4}{l}{\textbf{\textit{(d) Representation}}} \\
    Backbone & \multicolumn{3}{c}{Wan2.2-TI2V-5B} \\
    RGB composite (H$\times$W) & \multicolumn{3}{c}{$384\times320$} \\
    Head view (H$\times$W) & \multicolumn{3}{c}{$256\times320$} \\
    Each wrist view (H$\times$W) & \multicolumn{3}{c}{$128\times160$} \\
    Frames: raw $\to$ sampled & \multicolumn{3}{c}{$33\to9$} \\
    VAE compression ($T\times H\times W$) & \multicolumn{3}{c}{$4\times16\times16$} \\
    Future commands & \multicolumn{3}{c}{32} \\
    RGB and PM sample offsets & \multicolumn{3}{c}{$0,4,\ldots,32$} \\
    PM $X,Y$ bounds (m) & \multicolumn{3}{c}{\texttt{[-1,1]}} \\
    PM depth bounds (m) & \multicolumn{3}{c}{\texttt{[0,2]}} \\
    Valid input depth (m) & \multicolumn{3}{c}{\texttt{(0.01,2)}} \\
    \midrule
    \rowcolor{UWGroupBackground}
    \multicolumn{4}{l}{\textbf{\textit{(e) Augmentation}}} \\
    Augmentation probability & \multicolumn{3}{c}{$0.8$} \\
    Unchanged probability & \multicolumn{3}{c}{$0.2$} \\
    Brightness factor & \multicolumn{3}{c}{\texttt{[0.7,1.3]}} \\
    Contrast factor & \multicolumn{3}{c}{\texttt{[0.7,1.3]}} \\
    Saturation factor & \multicolumn{3}{c}{\texttt{[0.7,1.3]}} \\
    Gamma & \multicolumn{3}{c}{\texttt{[0.85,1.15]}} \\
    Hue shift & \multicolumn{3}{c}{\texttt{[-0.03,0.03]}} \\
    \midrule
    \rowcolor{UWGroupBackground}
    \multicolumn{4}{l}{\textbf{\textit{(f) Inference}}} \\
    Euler steps & \multicolumn{3}{c}{10} \\
    Noise schedule & \multicolumn{3}{c}{$5u/(1+4u)$} \\
    CFG & \multicolumn{3}{c}{1} \\
    \bottomrule
  \end{tabularx}
\endgroup

  \end{minipage}\hfill
  \begin{minipage}[t]{\columnwidth}
    \vspace{0pt}
    \centering
\caption{\textbf{RoboTwin 2.0 Policy configuration.}}
\label{tab:supp-twin-config}
\begingroup\small
  \setlength{\tabcolsep}{3pt}
  \renewcommand{\arraystretch}{0.97}
  \begin{tabularx}{\linewidth}{@{}>{\raggedright\arraybackslash}p{0.47\linewidth}>{\centering\arraybackslash}X>{\centering\arraybackslash}X@{}}
    \toprule
    \multicolumn{1}{c}{\textbf{Parameter}} & \textbf{Clean-only} & \textbf{Full} \\
    \midrule
    \rowcolor{UWGroupBackground}
    \multicolumn{3}{l}{\textbf{\textit{(a) Training sets}}} \\
    Training tasks & \multicolumn{2}{c}{50} \\
    Demonstrations & 2,500 & 27,500 \\
    Optimizer updates & 175,288 & 169,092 \\
    \midrule
    \rowcolor{UWGroupBackground}
    \multicolumn{3}{l}{\textbf{\textit{(b) Optimization}}} \\
    Global batch & \multicolumn{2}{c}{256} \\
    Peak learning rate & \multicolumn{2}{c}{$2\times10^{-4}$} \\
    Optimizer & \multicolumn{2}{c}{AdamW} \\
    Precision & \multicolumn{2}{c}{BF16} \\
    Optimizer betas & \multicolumn{2}{c}{$(0.9,0.95)$} \\
    Weight decay & \multicolumn{2}{c}{$0.01$} \\
    Gradient norm cap & \multicolumn{2}{c}{$1$} \\
    Warmup fraction & \multicolumn{2}{c}{$5\%$} \\
    Final learning-rate fraction & \multicolumn{2}{c}{$1\%$ of peak} \\
    Learning-rate schedule & \multicolumn{2}{c}{Cosine} \\
    Training noise & \multicolumn{2}{c}{$\begin{gathered}\tau=5u/(1+4u)\\u\sim\mathcal{U}(0,1)\end{gathered}$} \\
    \midrule
    \rowcolor{UWGroupBackground}
    \multicolumn{3}{l}{\textbf{\textit{(c) Representation}}} \\
    Backbone & \multicolumn{2}{c}{Wan2.2-TI2V-5B} \\
    RGB composite (H$\times$W) & \multicolumn{2}{c}{$384\times320$} \\
    Head view (H$\times$W) & \multicolumn{2}{c}{$256\times320$} \\
    Each wrist view (H$\times$W) & \multicolumn{2}{c}{$128\times160$} \\
    Frames: raw $\to$ sampled & \multicolumn{2}{c}{$33\to9$} \\
    VAE compression ($T\times H\times W$) & \multicolumn{2}{c}{$4\times16\times16$} \\
    Future commands & \multicolumn{2}{c}{32} \\
    RGB and PM sample offsets & \multicolumn{2}{c}{$0,4,\ldots,32$} \\
    PM $X,Y$ bounds (m) & \multicolumn{2}{c}{\texttt{[-1,1]}} \\
    PM depth bounds (m) & \multicolumn{2}{c}{\texttt{[0,2]}} \\
    Valid input depth (m) & \multicolumn{2}{c}{\texttt{(0.01,2)}} \\
    \midrule
    \rowcolor{UWGroupBackground}
    \multicolumn{3}{l}{\textbf{\textit{(d) Augmentation}}} \\
    \multicolumn{3}{l}{\textit{Appearance}} \\
    Brightness factor & \multicolumn{2}{c}{\texttt{[0.7,1.3]}} \\
    Contrast factor & \multicolumn{2}{c}{\texttt{[0.7,1.3]}} \\
    Saturation factor & \multicolumn{2}{c}{\texttt{[0.7,1.3]}} \\
    Gamma & \multicolumn{2}{c}{\texttt{[0.8,1.2]}} \\
    Channel-gain probability & \multicolumn{2}{c}{$0.7$} \\
    Channel-gain range & \multicolumn{2}{c}{\texttt{[0.9,1.1]}} \\
    Shadow probability & \multicolumn{2}{c}{$0.7$} \\
    Shadow center & \multicolumn{2}{c}{\texttt{[0,1]}$^2$} \\
    Shadow width & \multicolumn{2}{c}{\texttt{[0.25,0.6]}} \\
    Shadow depth & \multicolumn{2}{c}{\texttt{[0.15,0.35]}} \\
    Blur probability & \multicolumn{2}{c}{$0.3$} \\
    Blur sigma (native pixels) & \multicolumn{2}{c}{\texttt{[0.1,1.0]}} \\
    \multicolumn{3}{l}{\textit{Head view}} \\
    Geometry probability & \multicolumn{2}{c}{$0.5$} \\
    Crop ratio & \multicolumn{2}{c}{\texttt{[0.95,1]}} \\
    Rotation & \multicolumn{2}{c}{$[-3^\circ,3^\circ]$} \\
    \midrule
    \rowcolor{UWGroupBackground}
    \multicolumn{3}{l}{\textbf{\textit{(e) Inference}}} \\
    Euler steps & \multicolumn{2}{c}{10} \\
    Noise schedule & \multicolumn{2}{c}{$5u/(1+4u)$} \\
    CFG & \multicolumn{2}{c}{1} \\
    \bottomrule
  \end{tabularx}
\endgroup

  \end{minipage}
\end{table*}
\begin{table*}[tp]
  \centering
  \caption{\textbf{Text prompts.}}
  \label{tab:supp-mode-prompts}
  \begingroup\small
    \setlength{\tabcolsep}{3pt}
    \renewcommand{\arraystretch}{1.05}
    \begin{tabularx}{\textwidth}{@{}l>{\raggedright\arraybackslash}X@{}}
      \toprule
      \textbf{Mode} & \textbf{Prompt} \\
      \midrule
      Policy & \texttt{A video recorded from a robot\textquotesingle{}s point of view executing the following instruction: \{task\}} \\
      ACWM & \texttt{Generate future RGB observations conditioned on the current RGB observation, current robot state, and the given future robot actions.} \\
      IDM & \texttt{Recover the robot actions from the observed RGB video, conditioned on the current robot state.} \\
      \bottomrule
    \end{tabularx}
  \endgroup
\end{table*}

\subsubsection{Policy}
\paragraph{RoboDojo}
We use the official RoboDojo fine-tuning data with end-effector labels and task instructions. Visual memory retains the initial RGB observation throughout the episode and incorporates a recent observation to provide short-term temporal context. The recent memory frame is masked until it becomes available. We apply consistent color transformations across cameras and time, including memory frames. We follow the official evaluation protocol with three random seeds and 50 layouts per task, and report baseline results from the official leaderboard.

\paragraph{RoboTwin 2.0}
On RoboTwin 2.0, we use forward kinematics (FK) to convert the released joint commands into end-effector commands. We train without visual memory and apply consistent appearance augmentation across time. Appearance augmentations are applied only to RGB observations, while RGB and point maps share the same geometric transformation for the head view. For evaluation, we follow the official evaluation protocol with 100 episodes per task in both clean and randomized settings.

On both benchmarks, the first action frame repeats the current robot state across all slots, while subsequent frames pack consecutive commands. The frozen VAE encodes each stream independently into temporally aligned latent groups. At episode boundaries, we repeat the final entry for padding and exclude fully padded groups from the flow loss and padded commands from the action loss.

We optimize all models using AdamW~\cite{loshchilov2017decoupled}. In Eq.~\ref{eq:fm-loss}, we average the squared flow error over valid target tokens within each modality and sum the modality-wise means with equal weights. Target noise levels follow the shifted schedule specified in the configuration tables, while observed conditions remain clean.

Point maps are represented in camera coordinates, with axes pointing right, down, and forward. The normalization function in Eq.~\ref{eq:pointmap} is defined as
\begin{equation}
  \nu(\mathbf x)=
  2\frac{\operatorname{clip}(\mathbf x,\mathbf b^-,\mathbf b^+)-\mathbf b^-}
  {\mathbf b^+-\mathbf b^-}-1,
  \label{eq:supp-pm-normalization}
\end{equation}
where $\mathbf b^-$ and $\mathbf b^+$ denote the coordinate-wise lower and upper bounds for camera-space points $\mathbf x$. We set invalid points to zero before normalization, apply nearest-neighbor resampling for resizing, and arrange the views consistently with the RGB stream. All point-map groups, including the current frame, serve as prediction targets during both training and inference.

\paragraph{Real Robot Experiments}
\begin{table}[tbp]
  \centering
  \caption{\textbf{Real-world scoring rubric.} Task progress is scored with a maximum of 10 points per task.}
  \label{tab:uw-realworld-rubric}
  \begingroup\small
    \setlength{\tabcolsep}{3pt}
    \renewcommand{\arraystretch}{1.05}
    \begin{tabularx}{\columnwidth}{@{}lXc@{}}
      \toprule
      \textbf{Task} & \textbf{Completed action} & \textbf{Points} \\
      \midrule
      \multirow{3}{*}{\texttt{Pack3Objects}} & Pack the first object & 3 \\
      & Pack the second object & 3 \\
      & Pack the third object & 4 \\
      \midrule
      \multirow{4}{*}{\texttt{Stack3Cups}} & Place the left base cup & 3 \\
      & Place the right base cup & 2 \\
      & Place the top cup & 2.5 \\
      & Achieve a stable stack & 2.5 \\
      \midrule
      \multirow{4}{*}{\texttt{InsertTubes}} & Grasp the left tube & 2.5 \\
      & Insert the left tube & 2.5 \\
      & Grasp the right tube & 2.5 \\
      & Insert the right tube & 2.5 \\
      \midrule
      \multirow{7}{*}{\texttt{ToastBread}} & Grasp the first bread slice & 1 \\
      & Transfer the first bread slice & 2 \\
      & Insert the first bread slice & 1 \\
      & Grasp the second bread slice & 1 \\
      & Transfer the second bread slice & 2 \\
      & Insert the second bread slice & 1 \\
      & Press the toaster switch & 2 \\
      \bottomrule
    \end{tabularx}
  \endgroup
\end{table}

For real-world robot training, we collect $80$ demonstrations each for \texttt{Pack3Objects} and \texttt{Stack3Cups}, and $30$ each for \texttt{InsertTubes} and \texttt{ToastBread}. We evaluate FastWAM~\cite{yuan2026fast}, GR00T N1.7~\cite{bjorck2025gr00t}, $\pi_{0.5}$~\cite{intelligence2025pi_}, and UniWAVE using the same 10-point scoring rubric (Table~\ref{tab:uw-realworld-rubric}). For example, \texttt{Stack3Cups} assigns separate scores for placing the top cup and achieving a stable stack, distinguishing partial progress from successful task completion and providing a more comprehensive evaluation of model performance. We evaluate each model over 20 trials per task, with 10 trials each under standard and generalization settings.

For generalization evaluation, we introduce additional task-irrelevant objects and distractors across all four tasks. In \texttt{InsertTubes}, we place the tubes at unseen locations and remove their caps, exposing the transparent tubes. In \texttt{ToastBread}, we change the bread colors and place the bread at unseen locations. In \texttt{Pack3Objects}, we vary the colors of the target objects, while in \texttt{Stack3Cups}, we vary both the colors and sizes of the cups. These settings evaluate policy robustness to changes in object appearance, placement, and additional visual distractions.

\subsubsection{Action-Conditioned World Modeling}
\label{appendix:dynamics_protocol}
\paragraph{Data Collection}
\begin{table*}[tp]
  \centering
  \caption{\textbf{World-model evaluation sets.} Sample counts and perturbation settings across five fixed evaluation conditions.}
  \label{tab:supp-evaluation-protocol}
  \begingroup\small
    \setlength{\tabcolsep}{3pt}
    \renewcommand{\arraystretch}{1.05}
    \begin{tabularx}{\textwidth}{l>{\centering\arraybackslash}X>{\centering\arraybackslash}X>{\centering\arraybackslash}X>{\centering\arraybackslash}X>{\centering\arraybackslash}X>{\centering\arraybackslash}X}
      \toprule
      \textbf{Condition} & \textbf{Tasks} & \textbf{Layouts/task} & \textbf{Windows} & \textbf{Commands} & \textbf{Rotation} & \textbf{Gripper mix} \\
      \midrule
      Training actions & 35 & --- & 700 & 22,400 & --- & --- \\
      Seen actions (6\,cm pair) & 34 & 5 & 170 & 5,440 & --- & --- \\
      Seen actions (15\,cm pair) & 34 & 5 & 170 & 5,440 & --- & --- \\
      Perturbed actions (6\,cm) & 34 & 5 & 170 & 5,440 & $20^\circ$ & 0.35 \\
      Perturbed actions (15\,cm) & 34 & 5 & 170 & 5,440 & $45^\circ$ & 0.65 \\
      \bottomrule
    \end{tabularx}
  \endgroup
\end{table*}

Table~\ref{tab:supp-evaluation-protocol} summarizes the training demonstrations and two pairs of out-of-distribution (OOD) trajectory conditions. For each scene layout and perturbation magnitude, we collect both a replay of the demonstration trajectory and a smoothly perturbed trajectory. We retain trajectories that pass inverse-kinematics, continuity, and visual-support checks, regardless of task success or model prediction error. To provide an unperturbed reference, we replay the original demonstration trajectory from the same initial scene as each perturbed trajectory. ACWM is conditioned on the initial observation of each trajectory, together with demonstration actions for training-source windows or future end-effector states for collected windows.

\paragraph{Evaluation}
We evaluate the final ACWM checkpoints of UniWAVE and two baseline methods. Cosmos and DreamDojo are evaluated with the same denoising budget as UniWAVE (Table~\ref{tab:supp-dojo-config}) and are trained using the same batch size and number of epochs, starting from their official checkpoints. We use the default guidance scales from their official action-conditioned inference implementations: $7.0$ for Cosmos and $0.0$ for DreamDojo.

We evaluate predicted future frames using PSNR, SSIM~\cite{wang2004image} (with an $11\times11$ Gaussian window and a standard deviation of 1.5), and calibrated AlexNet LPIPS~\cite{zhang2018unreasonable}. We first average scores across frames within each window, then across windows within each episode, and finally across episodes, with equal weighting across cameras. For FVD~\cite{unterthiner2018towards}, we extract 400-dimensional I3D~\cite{carreira2017quo} features from each full clip, including the shared initial observation frame, and average the FVD scores across cameras. The main paper reports the average over the two replay conditions for seen actions and the two perturbed conditions for perturbed actions, including for FVD.

\subsubsection{Inverse Dynamics Modeling}
\paragraph{Data Collection}
IDM uses the same observations and trajectories as the ACWM evaluation. The targets are the original action labels for training-source windows and the future end-effector states for collected windows. For the latter, the preceding filtered gripper action serves as a normalized proxy for finger aperture. We evaluate CNN-decoded actions for UniWAVE and numerical action predictions for FastWAM and OpenWAM.

\paragraph{Evaluation}
We measure Euclidean position error in millimeters (mm), geodesic rotation error in degrees, and absolute gripper error. For unit quaternions $\widehat{\mathbf q}$ and $\mathbf q$, the rotation error is computed as $2\arccos(\min(1,|\widehat{\mathbf q}^{\mathsf T}\mathbf q|))$, converted to degrees. We aggregate per-arm errors within each condition to compute the mean and linearly interpolated 95th percentile (P95). Grouped results are obtained by averaging the condition-specific means or P95 values.

For the main comparison, we retain only predictions with finite, valid decoder outputs, quaternion norm error below $10^{-3}$, and gripper values within $[0,1]$. All UniWAVE predictions pass these validity checks due to the bounded outputs of our image-space representation. The \emph{unfiltered} rows in Table~\ref{tab:uw-idm-appendix} include all saved predictions, with quaternions normalized for angular error computation and gripper values left unclipped. For trajectories with 15\,cm perturbations, including all predictions increases FastWAM's mean position error from 5.51\,mm to 11.14\,mm and OpenWAM's from 4.50\,mm to 6.96\,mm.

\subsection{Action Video Decoding}
\label{appendix:action_decoding}
\begin{table}[tbp]
  \centering
  \caption{\textbf{Action encoding and decoder parameters.} Configuration settings for action rendering and learned decoding.}
  \label{tab:supp-action-codec}
  \begingroup\small
    \setlength{\tabcolsep}{3pt}
    \renewcommand{\arraystretch}{1.0}
    \begin{tabularx}{\columnwidth}{@{}l>{\centering\arraybackslash}X@{}}
      \toprule
      \textbf{Parameter} & \textbf{Value} \\
      \midrule
      \rowcolor{UWGroupBackground}
      \multicolumn{2}{l}{\textbf{\textit{(a) Action image}}} \\
      Image (H$\times$W) & $384\times320$ \\
      Patch (H$\times$W) & $48\times106$ \\
      Commands per image & 4 \\
      Patches per image & 24 \\
      Padding columns & 2 \\
      Numerical action dimension & 16 \\
      Quaternion order & \texttt{wxyz} \\
      Projections & XY, YZ, ZX \\
      Marker length (m) & 0.14 \\
      Gaussian sigma (pixels) & 3 \\
      Gripper background coefficient & $\beta=0.25$ \\
      Background quantile & $0.2$ \\
      Relative peak threshold & $0.2$ \\
      Horizontal pixel span & $S_h=105$ \\
      Vertical pixel span & $S_v=47$ \\
      Fusion weights & $105^2:47^2$ \\
      Centroid floor & $10^{-8}$ \\
      Signal floor & $\epsilon_s=10^{-7}$ \\
      Gripper correction bound & $\rho=0.2$ \\
      \midrule
      \rowcolor{UWGroupBackground}
      \multicolumn{2}{l}{\textbf{\textit{(b) CNN pretraining}}} \\
      Backbone & ResNet-18 \\
      Residual maps & 3 \\
      Synthetic : demonstration patches & $1:10$ \\
      Patch batch & 512 \\
      Precision & FP32 \\
      Optimizer & AdamW \\
      Learning rate & $10^{-4}$ \\
      Optimizer betas & $(0.9,0.999)$ \\
      Weight decay & $10^{-4}$ \\
      Gradient norm cap & $1$ \\
      Schedule & Cosine \\
      Warmup updates & 0 \\
      SmoothL1 transition (pixels) & 1 \\
      RoboDojo optimizer updates & 147,702 \\
      RoboTwin 2.0 Clean optimizer updates & 23,100 \\
      RoboTwin 2.0 Full optimizer updates & 254,700 \\
      \bottomrule
    \end{tabularx}
  \endgroup
\end{table}

\begin{table*}[tp]
  \centering
  \caption{\textbf{Action workspace bounds.} Cartesian coordinates in meters.}
  \label{tab:supp-action-workspaces}
  \begingroup\small
    \setlength{\tabcolsep}{3pt}
    \renewcommand{\arraystretch}{1.05}
    \begin{tabularx}{0.8\textwidth}{@{}lc>{\centering\arraybackslash}X>{\centering\arraybackslash}X@{}}
      \toprule
      \textbf{Dataset} & \textbf{Arm} & \textbf{Lower XYZ (m)} & \textbf{Upper XYZ (m)} \\
      \midrule
      RoboDojo & Left & \texttt{(-1.19,-1.34,0.00)} & \texttt{(0.59,0.44,1.73)} \\
      RoboDojo & Right & \texttt{(-0.59,-1.34,0.00)} & \texttt{(1.19,0.44,1.73)} \\
      RoboTwin 2.0 & Left & \texttt{(-1.20,-1.32,0.01)} & \texttt{(0.61,0.48,1.76)} \\
      RoboTwin 2.0 & Right & \texttt{(-0.60,-1.32,0.01)} & \texttt{(1.21,0.48,1.75)} \\
      \bottomrule
    \end{tabularx}
  \endgroup
\end{table*}

Our action videos can be decoded using either a rule-based or a CNN-based decoder, both of which recover the pose and gripper openness from three marker centers and the gripper estimate in each individual projection patch, without requiring additional information. Both decoders follow the same geometric reconstruction procedure described in Algorithm~\ref{alg:supp-action-decoding}. We denote the estimated marker centers and gripper openness by $\widehat{\mathbf C}$ and $\widehat{\mathbf g}$, respectively.

\begin{algorithm}[t]
  \caption{\textbf{Action Video Decoding.}}
  \label{alg:supp-action-decoding}
  \small
  \begin{algorithmic}[1]
    \Require Decoded action video $A$, decoder $D\in\{\mathrm{Rule},\mathrm{CNN}\}$
    \Ensure Reconstructed bimanual action trajectory $\widehat{\mathcal A}$
    \State Discard the initial state frame of $A$
    \ForAll{future action--arm pairs $(t,b)$ \textbf{in parallel}}
    \Statex \hspace{\algorithmicindent}\textbf{Projection Readout}
    \State $\mathcal I\gets\Call{Unpack}{A,t,b}$
    \If{$D=\mathrm{Rule}$}
    \State $(\widehat{\mathbf C},\widehat{\mathbf g})\gets\Call{RuleReadout}{\mathcal I}$
    \Else
    \State $(\widehat{\mathbf C},\widehat{\mathbf g})\gets\Call{CNNReadout}{\mathcal I}$
    \EndIf
    \Statex \hspace{\algorithmicindent}\textbf{Geometric Reconstruction}
    \State $\{\mathbf q_j\}_{j=0}^{2}\gets\Call{FuseProjections}{\widehat{\mathbf C},b}$
    \State $(\widehat{\mathbf p},\widehat{\mathbf R})\gets\Call{RecoverPose}{\mathbf q_0,\mathbf q_1,\mathbf q_2}$
    \State $\widehat g\gets\operatorname{clip}_{[0,1]}\!\left(\frac{1}{3}\sum_{i=1}^{3}\widehat g_i\right)$
    \State $\widehat{\mathcal A}_t^b\gets(\widehat{\mathbf p},\widehat{\mathbf R},\widehat g)$
    \EndFor
    \State \Return $\widehat{\mathcal A}$
  \end{algorithmic}
\end{algorithm}

\subsubsection{Rule-based Decoding}
Each marker is rendered as a Gaussian response in its corresponding color channel. We estimate the blue background intensity $b$ as the 20th percentile of blue-channel intensities and obtain the initial gripper estimate $g_0=b/\beta$. After subtracting $b$ from the blue channel, we retain positive intensities in each channel and discard responses below 20\% of the corresponding peak intensity. The remaining intensity $w(\mathbf u)$ at pixel $\mathbf u$ is used to compute the marker centroid:
\begin{equation}
  \widehat{\mathbf c}
  = \frac{\sum_{\mathbf u}w(\mathbf u)\,\mathbf u}
  {\sum_{\mathbf u}w(\mathbf u)} .
  \label{eq:supp-marker-centroid}
\end{equation}
All intensities are normalized to $[0,1]$. Table~\ref{tab:supp-action-codec} provides the rendering coefficient $\beta$ and the numerical floor applied to the denominator.

\subsubsection{CNN Decoding}
VAE compression and video generation can introduce noise and shift the intensity centroids of markers. We employ a ResNet-18~\cite{he2016deep} to refine the three marker locations and gripper estimate for each arm, projection, and action step independently. The decoder does not model dependencies across patches or time steps, which are instead captured by the video backbone.

For each marker, the CNN predicts a residual map $r$ that adjusts the log intensity after flooring the thresholded signal at $\epsilon_s$. A scalar output $s$ adjusts the gripper estimate within a range controlled by $\rho$, yielding
\begin{equation}
  \begin{aligned}
    w_{\mathrm{CNN}}(\mathbf u)
    &= \max\{w(\mathbf u),\epsilon_s\}\,\exp\!\bigl(r(\mathbf u)\bigr),\\
    \widehat g_{\mathrm{patch}}
    &= g_0+\rho\,\tanh(s).
  \end{aligned}
  \label{eq:supp-cnn-readout}
\end{equation}
We compute each marker center by substituting the refined weights into Eq.~\ref{eq:supp-marker-centroid}. Table~\ref{tab:supp-action-codec} provides the values of $\epsilon_s$ and $\rho$.

\paragraph{Recovering the Action.}
Each coordinate is represented along two image axes; for example, $x$ appears horizontally in the XY plane and vertically in the ZX plane. Reversing the workspace normalization (Table~\ref{tab:supp-action-workspaces}) yields two estimates, $q_h$ and $q_v$. Since each pixel corresponds to a smaller physical distance along the longer image axis, we weight these estimates by their squared pixel spans $S_h^2$ and $S_v^2$:
\begin{equation}
  \widehat q
  = \frac{S_h^2 q_h+S_v^2 q_v}{S_h^2+S_v^2}.
  \label{eq:supp-coordinate-fusion}
\end{equation}
The red marker represents the origin $\mathbf q_0$, while the green and blue markers represent the axis endpoints $\mathbf q_1$ and $\mathbf q_2$. We apply Gram--Schmidt orthogonalization to $\mathbf q_1-\mathbf q_0$ and $\mathbf q_2-\mathbf q_0$, in that order, to recover the first two columns of the rotation matrix. The resulting pose is given by
\begin{equation}
  \begin{aligned}
    \widehat{\mathbf p} &= \mathbf q_0,\\
    \widehat{\mathbf R} &=
    \bigl[\,\widehat{\mathbf r}_1,\,
    \widehat{\mathbf r}_2,\,
    \widehat{\mathbf r}_1\times\widehat{\mathbf r}_2\,\bigr].
  \end{aligned}
  \label{eq:supp-pose-recovery}
\end{equation}

\paragraph{Decoder Pretraining.}
To account for VAE compression, we pretrain the CNN decoders on reconstructed patches with known marker centers $\mathbf c$ and gripper openness $g$, using demonstrations and synthetic trajectories. We train separate decoders for RoboDojo, RoboTwin 2.0 Clean, and RoboTwin 2.0 Full with the following loss:
\begin{equation}
  \mathcal L_{\mathrm{pre}}
  = \operatorname{SmoothL1}(\widehat{\mathbf c},\mathbf c)
  + 5\,\operatorname{MSE}(\widehat g_{\mathrm{patch}},g).
  \label{eq:supp-decoder-pretraining}
\end{equation}
We average the Smooth L1 loss over both coordinates of all three markers in each patch, using a one-pixel transition, and average the squared gripper error over the same patches.

\paragraph{Joint Training.}
For policy and IDM models, we additionally train the decoder using predictions from the video model. We estimate the clean future action latents as $\widetilde{\mathbf z}^{A}-\tau^A\mathbf v_\theta^A$ (Eq.~\ref{eq:fm-path}), restore the observed initial action latent, and decode the resulting latents through the frozen VAE and CNN decoder. For each future bimanual action, the loss is defined as
\begin{equation}
  \begin{aligned}
    \ell_{\mathrm{act}}
    &= \operatorname{MSE}(\widehat{\mathbf p},\mathbf p)
    + \operatorname{MSE}(\widehat{\mathbf R},\mathbf R)\\
    &\quad + \operatorname{MSE}(\widehat g,g).
  \end{aligned}
  \label{eq:supp-decoder-joint-loss}
\end{equation}
Each mean is computed over both arms and all elements of the corresponding quantity. Expressing positions in decimeters scales the mean squared error computed in meters by a factor of 100.

Eligible training windows have an action noise level $\tau^A\leq0.5$ and contain at least one nonpadding future action. We weight the sum of nonpadding action losses in each sampled window by the inverse of its inclusion probability and normalize the total by the number of nonpadding actions across all eligible windows. The resulting $\mathcal L_{\mathrm{act}}$ is assigned a unit weight in Eq.~\ref{eq:action-loss}. Gradients update the CNN decoder and propagate through the frozen VAE to the video model, while the CNN's BatchNorm statistics remain fixed. ACWM is trained using only the flow-matching loss.

\FloatBarrier
\section{Additional Evaluation Results}
\label{appendix:evaluation}
\subsection{Full Results for ACWM and IDM}
\begin{table}[tbp]
  \centering
  \caption{\textbf{World modeling across evaluation conditions.} Video prediction quality on RoboDojo.}
  \label{tab:uw-acwm-appendix}
  \begingroup\small
    \setlength{\tabcolsep}{3pt}
    \renewcommand{\arraystretch}{1.05}
    \begin{tabularx}{\columnwidth}{l>{\centering\arraybackslash}X>{\centering\arraybackslash}X>{\centering\arraybackslash}X>{\centering\arraybackslash}X}
      \toprule
      \textbf{Method} & \textbf{PSNR $\uparrow$} & \textbf{SSIM $\uparrow$} & \textbf{LPIPS $\downarrow$} & \textbf{FVD $\downarrow$} \\
      \midrule
      \rowcolor{UWGroupBackground}
      \multicolumn{5}{l}{\textbf{\textit{(a) Training actions}}} \\
      Cosmos~\cite{agarwal2025cosmos} & 28.79 & 0.8661 & 0.0645 & 46.46 \\
      DreamDojo~\cite{gao2026dreamdojo} & 31.97 & 0.9049 & 0.0419 & 22.72 \\
      \rowcolor{UWOurBackground}
      \textbf{UniWAVE} & \underline{34.80} & \underline{0.9323} & \textbf{0.0232} & \textbf{13.32} \\
      \rowcolor{UWVariantBackground}
      \hspace{1em}\textit{w/o PM} & \textbf{34.83} & \textbf{0.9324} & \underline{0.0235} & \underline{13.43} \\
      \midrule
      \rowcolor{UWGroupBackground}
      \multicolumn{5}{l}{\textbf{\textit{(b) Seen actions (6\,cm pair)}}} \\
      Cosmos~\cite{agarwal2025cosmos} & 27.51 & 0.8578 & 0.0917 & 118.33 \\
      DreamDojo~\cite{gao2026dreamdojo} & 29.92 & 0.8983 & 0.0621 & 65.04 \\
      \rowcolor{UWOurBackground}
      \textbf{UniWAVE} & \textbf{31.88} & \textbf{0.9138} & \textbf{0.0480} & \underline{50.04} \\
      \rowcolor{UWVariantBackground}
      \hspace{1em}\textit{w/o PM} & \underline{31.84} & \underline{0.9132} & \underline{0.0497} & \textbf{49.80} \\
      \midrule
      \rowcolor{UWGroupBackground}
      \multicolumn{5}{l}{\textbf{\textit{(c) Seen actions (15\,cm pair)}}} \\
      Cosmos~\cite{agarwal2025cosmos} & 27.53 & 0.8585 & 0.0918 & 117.23 \\
      DreamDojo~\cite{gao2026dreamdojo} & 29.97 & 0.8978 & 0.0626 & 65.18 \\
      \rowcolor{UWOurBackground}
      \textbf{UniWAVE} & \underline{31.88} & \textbf{0.9136} & \textbf{0.0484} & \underline{49.38} \\
      \rowcolor{UWVariantBackground}
      \hspace{1em}\textit{w/o PM} & \textbf{31.92} & \underline{0.9133} & \underline{0.0498} & \textbf{48.85} \\
      \midrule
      \rowcolor{UWGroupBackground}
      \multicolumn{5}{l}{\textbf{\textit{(d) Perturbed actions (6\,cm)}}} \\
      Cosmos~\cite{agarwal2025cosmos} & 18.17 & 0.6518 & 0.2248 & 345.36 \\
      DreamDojo~\cite{gao2026dreamdojo} & 20.83 & 0.7383 & 0.1397 & 157.32 \\
      \rowcolor{UWOurBackground}
      \textbf{UniWAVE} & \underline{23.31} & \textbf{0.7943} & \textbf{0.0879} & \underline{89.71} \\
      \rowcolor{UWVariantBackground}
      \hspace{1em}\textit{w/o PM} & \textbf{23.45} & \underline{0.7937} & \underline{0.0887} & \textbf{88.80} \\
      \midrule
      \rowcolor{UWGroupBackground}
      \multicolumn{5}{l}{\textbf{\textit{(e) Perturbed actions (15\,cm)}}} \\
      Cosmos~\cite{agarwal2025cosmos} & 16.98 & 0.6097 & 0.2529 & 257.10 \\
      DreamDojo~\cite{gao2026dreamdojo} & 20.68 & 0.7220 & 0.1335 & 105.20 \\
      \rowcolor{UWOurBackground}
      \textbf{UniWAVE} & \textbf{23.32} & \textbf{0.7786} & \textbf{0.0883} & \textbf{82.88} \\
      \rowcolor{UWVariantBackground}
      \hspace{1em}\textit{w/o PM} & \underline{22.94} & \underline{0.7686} & \underline{0.0952} & \underline{85.49} \\
      \bottomrule
    \end{tabularx}
  \endgroup
\end{table}

\begin{table}[tbp]
  \centering
  \caption{\textbf{Inverse dynamics across evaluation conditions.} Bimanual action reconstruction errors on RoboDojo.}
  \label{tab:uw-idm-appendix}
  \begingroup\small
    \setlength{\tabcolsep}{1.5pt}
    \renewcommand{\arraystretch}{1.0}
    \begin{tabularx}{\columnwidth}{l>{\centering\arraybackslash}X>{\centering\arraybackslash}X>{\centering\arraybackslash}X>{\centering\arraybackslash}X>{\centering\arraybackslash}X>{\centering\arraybackslash}X}
      \toprule
      \textbf{Method} & \multicolumn{2}{c}{\textbf{Pos. (mm) $\downarrow$}} & \multicolumn{2}{c}{\textbf{Angle ($^\circ$) $\downarrow$}} & \multicolumn{2}{c}{\textbf{Grip. $\downarrow$}} \\
      \cmidrule(lr){2-3}\cmidrule(lr){4-5}\cmidrule(lr){6-7}
      & \textbf{Mean} & \textbf{P95} & \textbf{Mean} & \textbf{P95} & \textbf{Mean} & \textbf{P95} \\
      \midrule
      \rowcolor{UWGroupBackground}
      \multicolumn{7}{l}{\textbf{\textit{(a) Training actions}}} \\
      Fast-WAM~\cite{yuan2026fast} & 3.19 & 7.98 & 1.22 & 3.75 & 0.0081 & 0.0290 \\
      \hspace{1em}\textit{unfiltered} & 3.69 & 9.41 & 1.30 & 3.72 & 0.0070 & 0.0234 \\
      OpenWAM~\cite{wang2026openwam} & 2.58 & 6.04 & 0.86 & 2.25 & 0.0056 & 0.0196 \\
      \hspace{1em}\textit{unfiltered} & 2.37 & 6.00 & 0.88 & 2.52 & 0.0050 & 0.0168 \\
      \rowcolor{UWOurBackground}
      \textbf{UniWAVE} & \underline{1.05} & \underline{3.50} & \textbf{0.55} & \textbf{2.01} & \underline{0.0014} & \underline{0.0067} \\
      \rowcolor{UWVariantBackground}
      \hspace{1em}\textit{w/o PM} & \textbf{1.04} & \textbf{3.47} & \underline{0.55} & \underline{2.03} & \textbf{0.0014} & \textbf{0.0067} \\
      \midrule
      \rowcolor{UWGroupBackground}
      \multicolumn{7}{l}{\textbf{\textit{(b) Seen actions (6\,cm pair)}}} \\
      Fast-WAM~\cite{yuan2026fast} & 2.37 & 7.41 & 0.87 & 3.07 & 0.0045 & 0.0145 \\
      \hspace{1em}\textit{unfiltered} & 3.43 & 9.78 & 1.24 & 3.97 & 0.0051 & 0.0147 \\
      OpenWAM~\cite{wang2026openwam} & 3.33 & 8.06 & 0.96 & \textbf{2.37} & 0.0044 & 0.0120 \\
      \hspace{1em}\textit{unfiltered} & 2.37 & 7.12 & 0.88 & 2.71 & 0.0044 & 0.0146 \\
      \rowcolor{UWOurBackground}
      \textbf{UniWAVE} & \textbf{1.15} & \textbf{4.44} & \textbf{0.64} & \underline{2.55} & \underline{0.0020} & \underline{0.0096} \\
      \rowcolor{UWVariantBackground}
      \hspace{1em}\textit{w/o PM} & \underline{1.27} & \underline{4.98} & \underline{0.71} & 2.84 & \textbf{0.0018} & \textbf{0.0086} \\
      \midrule
      \rowcolor{UWGroupBackground}
      \multicolumn{7}{l}{\textbf{\textit{(c) Seen actions (15\,cm pair)}}} \\
      Fast-WAM~\cite{yuan2026fast} & 2.50 & 6.68 & 0.86 & 2.89 & 0.0046 & 0.0160 \\
      \hspace{1em}\textit{unfiltered} & 3.45 & 9.81 & 1.26 & 3.97 & 0.0051 & 0.0147 \\
      OpenWAM~\cite{wang2026openwam} & 3.14 & 7.81 & 0.98 & \textbf{2.22} & 0.0073 & 0.0345 \\
      \hspace{1em}\textit{unfiltered} & 2.39 & 7.07 & 0.87 & 2.66 & 0.0045 & 0.0138 \\
      \rowcolor{UWOurBackground}
      \textbf{UniWAVE} & \textbf{1.15} & \textbf{4.50} & \textbf{0.64} & \underline{2.54} & \underline{0.0020} & \underline{0.0101} \\
      \rowcolor{UWVariantBackground}
      \hspace{1em}\textit{w/o PM} & \underline{1.27} & \underline{4.97} & \underline{0.71} & 2.82 & \textbf{0.0018} & \textbf{0.0090} \\
      \midrule
      \rowcolor{UWGroupBackground}
      \multicolumn{7}{l}{\textbf{\textit{(d) Perturbed actions (6\,cm)}}} \\
      Fast-WAM~\cite{yuan2026fast} & 5.95 & 16.67 & 2.90 & 6.92 & 0.0333 & 0.0899 \\
      \hspace{1em}\textit{unfiltered} & 7.83 & 21.52 & 3.81 & 8.87 & 0.0402 & 0.1109 \\
      OpenWAM~\cite{wang2026openwam} & \underline{3.75} & \underline{8.31} & \underline{1.85} & \textbf{4.09} & 0.0221 & \textbf{0.0422} \\
      \hspace{1em}\textit{unfiltered} & 4.93 & 10.39 & 2.24 & 4.86 & 0.0193 & 0.0450 \\
      \rowcolor{UWOurBackground}
      \textbf{UniWAVE} & 4.05 & 9.52 & \textbf{1.74} & \underline{4.42} & \textbf{0.0163} & \underline{0.0429} \\
      \rowcolor{UWVariantBackground}
      \hspace{1em}\textit{w/o PM} & \textbf{3.71} & \textbf{8.26} & 2.20 & 4.98 & \underline{0.0175} & 0.0470 \\
      \midrule
      \rowcolor{UWGroupBackground}
      \multicolumn{7}{l}{\textbf{\textit{(e) Perturbed actions (15\,cm)}}} \\
      Fast-WAM~\cite{yuan2026fast} & 5.51 & 11.91 & 3.02 & \underline{7.02} & 0.0248 & 0.0598 \\
      \hspace{1em}\textit{unfiltered} & 11.14 & 29.55 & 6.23 & 15.86 & 0.0308 & 0.0860 \\
      OpenWAM~\cite{wang2026openwam} & \textbf{4.50} & \textbf{10.19} & \textbf{2.08} & \textbf{5.10} & 0.0259 & \underline{0.0534} \\
      \hspace{1em}\textit{unfiltered} & 6.96 & 15.79 & 3.02 & 7.26 & 0.0274 & 0.0798 \\
      \rowcolor{UWOurBackground}
      \textbf{UniWAVE} & 5.66 & 13.39 & \underline{2.91} & 8.33 & \textbf{0.0182} & \textbf{0.0464} \\
      \rowcolor{UWVariantBackground}
      \hspace{1em}\textit{w/o PM} & \underline{5.41} & \underline{11.81} & 3.64 & 9.65 & \underline{0.0197} & 0.0543 \\
      \bottomrule
    \end{tabularx}
  \endgroup
\end{table}

UniWAVE outperforms Cosmos and DreamDojo across all four ACWM metrics at both perturbation levels (Table~\ref{tab:uw-acwm-appendix}). At 15\,cm, incorporating PM improves all four metrics over the variant without PM, while at 6\,cm, improvements are observed only in SSIM and LPIPS. For IDM, adding PM reduces the mean angular and gripper errors at both perturbation levels, whereas the variant without PM achieves lower position errors. At 15\,cm, OpenWAM achieves the lowest mean position and angular errors among valid predictions after filtering (Table~\ref{tab:uw-idm-appendix}).

\subsection{Rule-based Decoding for Policy Execution}
\begin{table}[tbp]
  \centering
  \caption{\textbf{RoboTwin 2.0 decoding comparison.} Success rates (\%) using CNN-based and rule-based decoding with the same model checkpoint for each PM setting.}
  \label{tab:uw-robotwin-decoding}
  \begingroup\small
    \setlength{\tabcolsep}{3pt}
    \renewcommand{\arraystretch}{1.05}
    \begin{tabularx}{\columnwidth}{ll>{\centering\arraybackslash}X>{\centering\arraybackslash}X>{\centering\arraybackslash}X}
      \toprule
      \textbf{PM} & \textbf{Decoder} & \textbf{Clean} & \textbf{Rand} & \textbf{Average} \\
      \midrule
      \rowcolor{UWGroupBackground}
      \multicolumn{5}{l}{\textbf{\textit{(a) Clean-only training}}} \\
      Yes & CNN & \underline{91.32} & \textbf{35.60} & \textbf{63.46} \\
      & Rule & \textbf{91.78} & \underline{32.44} & \underline{62.11} \\
      No & CNN & \textbf{90.20} & \textbf{33.20} & \textbf{61.70} \\
      & Rule & \underline{90.02} & \underline{29.60} & \underline{59.81} \\
      \midrule
      \rowcolor{UWGroupBackground}
      \multicolumn{5}{l}{\textbf{\textit{(b) Full training}}} \\
      Yes & CNN & \textbf{94.50} & \textbf{94.06} & \textbf{94.28} \\
      & Rule & \underline{93.16} & \underline{90.98} & \underline{92.07} \\
      No & CNN & \textbf{95.24} & \textbf{95.22} & \textbf{95.23} \\
      & Rule & \underline{92.98} & \underline{92.60} & \underline{92.79} \\
      \bottomrule
    \end{tabularx}
  \endgroup
\end{table}

\begin{table*}[tp]
  \centering

  \caption{\textbf{RoboDojo decoding comparison.} Success rates (\%) and scores (0--100) using CNN-based and rule-based decoding with the same model checkpoint for each PM setting.}

  \label{tab:uw-dojo-decoding}
  \begingroup\small
    \setlength{\tabcolsep}{3pt}
    \renewcommand{\arraystretch}{1.05}
    \begin{tabularx}{\textwidth}{l>{\centering\arraybackslash}X>{\centering\arraybackslash}X>{\centering\arraybackslash}X>{\centering\arraybackslash}X>{\centering\arraybackslash}X>{\centering\arraybackslash}X>{\centering\arraybackslash}X>{\centering\arraybackslash}X}
      \toprule
      & \multicolumn{4}{c}{\textbf{PM}} & \multicolumn{4}{c}{\textbf{No PM}} \\
      \cmidrule(lr){2-5}\cmidrule(lr){6-9}
      & \multicolumn{2}{c}{\textbf{CNN}} & \multicolumn{2}{c}{\textbf{Rule}} & \multicolumn{2}{c}{\textbf{CNN}} & \multicolumn{2}{c}{\textbf{Rule}} \\
      \cmidrule(lr){2-3}\cmidrule(lr){4-5}\cmidrule(lr){6-7}\cmidrule(lr){8-9}
      \textbf{Category} & \textbf{SR (\%)} & \textbf{Score} & \textbf{SR (\%)} & \textbf{Score} & \textbf{SR (\%)} & \textbf{Score} & \textbf{SR (\%)} & \textbf{Score} \\
      \midrule
      Normal & \textbf{26.89} & \textbf{35.01} & \underline{25.33} & \underline{32.75} & \textbf{26.56} & \underline{33.75} & \underline{26.33} & \textbf{33.84} \\
      Random & \textbf{4.44} & \textbf{7.01} & \underline{3.56} & \underline{6.37} & \underline{4.22} & \underline{7.50} & \textbf{4.89} & \textbf{8.22} \\
      Precision & \textbf{21.00} & \textbf{31.14} & \underline{17.42} & \underline{25.61} & \textbf{19.58} & \textbf{30.70} & \underline{17.25} & \underline{26.42} \\
      Long-horizon & \textbf{28.33} & \textbf{42.90} & \underline{17.67} & \underline{29.33} & \textbf{25.75} & \textbf{41.37} & \underline{18.75} & \underline{30.41} \\
      Memory & \textbf{38.89} & \textbf{39.17} & \underline{35.22} & \underline{35.56} & \textbf{36.11} & \textbf{36.44} & \underline{34.89} & \underline{35.27} \\
      Open & \underline{1.67} & \underline{2.21} & \textbf{2.50} & \textbf{2.91} & \underline{0.83} & \underline{1.20} & \textbf{1.00} & \textbf{1.43} \\
      \midrule
      Overall & \textbf{21.11} & \textbf{27.29} & \underline{17.45} & \underline{22.59} & \textbf{19.53} & \textbf{26.07} & \underline{17.50} & \underline{22.91} \\
      \bottomrule
    \end{tabularx}
  \endgroup
\end{table*}

We compare the two decoding methods while keeping policy weights and inference settings fixed within each PM setting (Tables~\ref{tab:uw-robotwin-decoding} and~\ref{tab:uw-dojo-decoding}). With PM, CNN decoding improves the overall RoboDojo success rate from 17.45\% to 21.11\%, with the largest gain observed on long-horizon tasks (17.67\% to 28.33\%). On RoboTwin 2.0, CNN decoding improves Rand success rates under both training settings, with and without PM. For Clean scenes under clean-only training, the two decoders differ by less than half a percentage point.

\subsection{Task-level Breakdown for Policy Evaluation}
\begin{table*}[tp]
  \centering
  \caption{\textbf{RoboDojo task results.} Success rate (\%) and score for each task.}
  \label{tab:uw-dojo-tasks}
  \begingroup\small
    \setlength{\tabcolsep}{3pt}
    \renewcommand{\arraystretch}{1.05}
    \begin{tabularx}{\textwidth}{l>{\centering\arraybackslash}X>{\centering\arraybackslash}X>{\centering\arraybackslash}X>{\centering\arraybackslash}X>{\centering\arraybackslash}X>{\centering\arraybackslash}X>{\centering\arraybackslash}X>{\centering\arraybackslash}X}
      \toprule
      & \multicolumn{4}{c}{\textbf{PM}} & \multicolumn{4}{c}{\textbf{No PM}} \\
      \cmidrule(lr){2-5}\cmidrule(lr){6-9}
      & \multicolumn{2}{c}{\textbf{CNN}} & \multicolumn{2}{c}{\textbf{Rule}} & \multicolumn{2}{c}{\textbf{CNN}} & \multicolumn{2}{c}{\textbf{Rule}} \\
      \cmidrule(lr){2-3}\cmidrule(lr){4-5}\cmidrule(lr){6-7}\cmidrule(lr){8-9}
      \textbf{Task} & \textbf{SR (\%)} & \textbf{Score} & \textbf{SR (\%)} & \textbf{Score} & \textbf{SR (\%)} & \textbf{Score} & \textbf{SR (\%)} & \textbf{Score} \\
      \midrule
      \rowcolor{UWGroupBackground}
      \multicolumn{9}{l}{\textbf{\textit{(a) Generalization}}} \\
      Arrange largest number (Normal) & 0.00 & 6.67 & 0.00 & 6.80 & \textbf{8.00} & \textbf{13.80} & \underline{5.33} & \underline{12.67} \\
      Arrange largest number (Random) & 0.00 & 0.87 & 0.00 & 0.87 & 0.00 & \textbf{1.47} & 0.00 & \underline{1.07} \\
      Fold clothes (Normal) & 62.67 & 67.73 & \underline{65.33} & \underline{70.93} & 60.00 & 65.60 & \textbf{66.67} & \textbf{71.73} \\
      Fold clothes (Random) & \underline{12.00} & 13.07 & 10.67 & 12.27 & \underline{12.00} & \underline{13.33} & \textbf{14.67} & \textbf{15.47} \\
      Hang mugs (Normal) & \underline{13.33} & \textbf{37.47} & \textbf{16.00} & \underline{36.07} & \underline{13.33} & 33.07 & 12.00 & 34.47 \\
      Hang mugs (Random) & 0.00 & \underline{1.53} & 0.00 & \textbf{1.80} & 0.00 & 1.40 & 0.00 & 1.40 \\
      Make toast (Normal) & \textbf{12.00} & \textbf{25.00} & \underline{5.33} & 18.00 & \textbf{12.00} & \underline{19.00} & 1.33 & 9.67 \\
      Make toast (Random) & 0.00 & \underline{7.33} & 0.00 & 3.67 & 0.00 & 4.00 & \textbf{1.33} & \textbf{9.00} \\
      Pack objects into box (Normal) & \textbf{9.33} & \textbf{34.47} & \underline{8.00} & \underline{32.33} & 5.33 & 29.87 & 4.00 & 27.33 \\
      Pack objects into box (Random) & 0.00 & 6.27 & \underline{1.33} & 10.60 & 0.00 & \underline{12.47} & \textbf{2.67} & \textbf{14.07} \\
      Pour liquid into cup (Normal) & 49.33 & 49.33 & \underline{52.00} & \underline{52.00} & 44.00 & 44.00 & \textbf{61.33} & \textbf{61.33} \\
      Pour liquid into cup (Random) & \underline{17.33} & \underline{17.33} & 13.33 & 13.33 & \underline{17.33} & 17.33 & \textbf{18.67} & \textbf{18.67} \\
      Push T (Normal) & 0.00 & 0.00 & 0.00 & 0.00 & 0.00 & 0.00 & 0.00 & 0.00 \\
      Push T (Random) & 0.00 & 0.00 & 0.00 & 0.00 & 0.00 & 0.00 & 0.00 & 0.00 \\
      Sort nesting dolls by size (Normal) & \underline{10.67} & \underline{10.67} & 6.67 & 6.67 & \underline{10.67} & \underline{10.67} & \textbf{14.67} & \textbf{14.67} \\
      Sort nesting dolls by size (Random) & 0.00 & 0.00 & 0.00 & 0.00 & 0.00 & 0.00 & 0.00 & 0.00 \\
      Stack blocks (Normal) & 70.67 & 73.67 & \underline{72.00} & \underline{75.20} & \textbf{73.33} & \textbf{76.33} & 64.00 & 68.60 \\
      Stack blocks (Random) & 0.00 & 1.20 & 0.00 & \underline{1.80} & \textbf{1.33} & \textbf{3.13} & 0.00 & 1.80 \\
      Stack bowls (Normal) & \textbf{78.67} & \textbf{81.27} & 68.00 & 72.60 & \underline{74.67} & \underline{78.27} & 73.33 & 76.53 \\
      Stack bowls (Random) & \underline{10.67} & 15.67 & \textbf{12.00} & \underline{17.40} & 8.00 & 14.20 & \underline{10.67} & \textbf{17.67} \\
      Store laptop and headphones (Normal) & \underline{13.33} & \underline{31.20} & 6.67 & 18.40 & \textbf{16.00} & \textbf{33.07} & 9.33 & 25.07 \\
      Store laptop and headphones (Random) & \textbf{12.00} & 19.47 & 4.00 & 13.33 & \textbf{12.00} & \textbf{22.67} & \underline{10.67} & \underline{19.47} \\
      Sweep blocks (Normal) & \underline{2.67} & \underline{2.67} & \textbf{4.00} & \textbf{4.00} & 1.33 & 1.33 & \textbf{4.00} & \textbf{4.00} \\
      Sweep blocks (Random) & \textbf{1.33} & \textbf{1.33} & \textbf{1.33} & \textbf{1.33} & 0.00 & 0.00 & 0.00 & 0.00 \\
      \bottomrule
    \end{tabularx}
  \endgroup
\end{table*}

\begin{table*}[tp]
  \centering
  \ContinuedFloat
  \caption{\textbf{RoboDojo task results (continued).} Success rate (\%) and score for each task.}
  \label{tab:uw-dojo-tasks-continued}
  \begingroup\small
    \setlength{\tabcolsep}{3pt}
    \renewcommand{\arraystretch}{1.05}
    \begin{tabularx}{\textwidth}{l>{\centering\arraybackslash}X>{\centering\arraybackslash}X>{\centering\arraybackslash}X>{\centering\arraybackslash}X>{\centering\arraybackslash}X>{\centering\arraybackslash}X>{\centering\arraybackslash}X>{\centering\arraybackslash}X}
      \toprule
      & \multicolumn{4}{c}{\textbf{PM}} & \multicolumn{4}{c}{\textbf{No PM}} \\
      \cmidrule(lr){2-5}\cmidrule(lr){6-9}
      & \multicolumn{2}{c}{\textbf{CNN}} & \multicolumn{2}{c}{\textbf{Rule}} & \multicolumn{2}{c}{\textbf{CNN}} & \multicolumn{2}{c}{\textbf{Rule}} \\
      \cmidrule(lr){2-3}\cmidrule(lr){4-5}\cmidrule(lr){6-7}\cmidrule(lr){8-9}
      \textbf{Task} & \textbf{SR (\%)} & \textbf{Score} & \textbf{SR (\%)} & \textbf{Score} & \textbf{SR (\%)} & \textbf{Score} & \textbf{SR (\%)} & \textbf{Score} \\
      \midrule
      \rowcolor{UWGroupBackground}
      \multicolumn{9}{l}{\textbf{\textit{(b) Precision}}} \\
      Build tower & 46.00 & \underline{57.73} & \textbf{49.33} & 57.40 & \underline{48.67} & \textbf{60.47} & 43.33 & 53.47 \\
      Deposit coin & \textbf{20.00} & \textbf{26.27} & 6.67 & 15.33 & \underline{16.00} & \underline{22.80} & 6.00 & 14.67 \\
      Fasten screws & \underline{4.00} & \underline{35.80} & 1.33 & 27.60 & \textbf{7.33} & \textbf{39.13} & \underline{4.00} & 30.20 \\
      Insert key & 0.00 & \textbf{14.80} & 0.00 & 4.30 & 0.00 & \underline{14.50} & 0.00 & 4.50 \\
      Insert tubes & \textbf{50.00} & \textbf{66.53} & \underline{35.33} & 53.60 & 33.33 & \underline{57.33} & 28.00 & 51.87 \\
      Play xylophone & 0.67 & 0.67 & \underline{9.33} & \underline{9.33} & 0.00 & 0.00 & \textbf{14.00} & \textbf{14.00} \\
      Plug in charger & \underline{8.00} & \underline{8.00} & 1.33 & 1.33 & \textbf{10.00} & \textbf{10.00} & 4.00 & 4.00 \\
      Pour balls into vase & \underline{39.33} & \underline{39.33} & 36.00 & 36.00 & \textbf{41.33} & \textbf{41.33} & 38.67 & 38.67 \\
      \midrule
      \rowcolor{UWGroupBackground}
      \multicolumn{9}{l}{\textbf{\textit{(c) Long-Horizon}}} \\
      Classify objects & \textbf{4.67} & \textbf{11.90} & \textbf{4.67} & \underline{11.30} & \textbf{4.67} & \underline{11.30} & \underline{4.00} & 10.17 \\
      Fill egg holder & 0.00 & \textbf{5.93} & 0.00 & \underline{5.00} & 0.00 & 3.97 & 0.00 & 4.13 \\
      Fill pen holder & \underline{10.00} & 24.63 & 9.33 & 26.07 & \textbf{15.33} & \textbf{32.99} & 7.33 & \underline{26.70} \\
      Make kong & \textbf{58.00} & \textbf{58.00} & 21.33 & 21.33 & \underline{50.00} & \underline{50.00} & 35.33 & 35.33 \\
      Organize table & 18.00 & \underline{63.17} & \underline{19.33} & \textbf{63.50} & 11.33 & 58.50 & \textbf{20.67} & 63.00 \\
      Play stacking toy & \underline{1.33} & \textbf{11.00} & 0.00 & 7.73 & \textbf{3.33} & \underline{10.73} & 0.00 & 6.40 \\
      Play tic tac toe & \textbf{47.33} & \textbf{77.53} & 2.00 & 10.47 & \underline{36.00} & \underline{74.17} & 0.67 & 10.37 \\
      Put bottles into dustbin & \textbf{87.33} & \textbf{91.03} & 84.67 & 89.27 & \underline{85.33} & \underline{89.30} & 82.00 & 87.17 \\
      \midrule
      \rowcolor{UWGroupBackground}
      \multicolumn{9}{l}{\textbf{\textit{(d) Memory}}} \\
      Cover blocks & \textbf{100.00} & \textbf{100.00} & \textbf{100.00} & \textbf{100.00} & \textbf{100.00} & \textbf{100.00} & \textbf{100.00} & \textbf{100.00} \\
      Imitate sorting sequence & 0.00 & 1.70 & 0.00 & 2.03 & \textbf{1.33} & \textbf{3.30} & \underline{0.67} & \underline{2.97} \\
      Match and pick from conveyor & \textbf{87.33} & \textbf{87.33} & \textbf{87.33} & \textbf{87.33} & \underline{85.33} & \underline{85.33} & 84.67 & 84.67 \\
      Press by number & \textbf{18.00} & \textbf{18.00} & 2.00 & 2.00 & \underline{7.33} & \underline{7.33} & 1.33 & 1.33 \\
      Swap T & \textbf{22.00} & \textbf{22.00} & \underline{16.67} & \underline{16.67} & 15.33 & 15.33 & 16.00 & 16.00 \\
      Swap blocks & 6.00 & 6.00 & 5.33 & 5.33 & \textbf{7.33} & \textbf{7.33} & \underline{6.67} & \underline{6.67} \\
      \midrule
      \rowcolor{UWGroupBackground}
      \multicolumn{9}{l}{\textbf{\textit{(e) Open}}} \\
      Align blocks & 0.00 & 0.00 & 0.00 & 0.00 & 0.00 & 0.00 & 0.00 & 0.00 \\
      Classify objects by language & 0.00 & \underline{1.47} & \textbf{1.33} & \textbf{2.20} & 0.00 & 0.93 & 0.00 & 0.93 \\
      General pickup & \textbf{10.00} & \textbf{10.00} & \textbf{10.00} & \textbf{10.00} & 6.00 & 6.00 & \underline{7.33} & \underline{7.33} \\
      Pick from conveyor by image & 0.00 & 0.00 & 0.00 & 0.00 & 0.00 & 0.00 & 0.00 & 0.00 \\
      Pour by language & 0.00 & 0.00 & 0.00 & 0.00 & 0.00 & 0.00 & 0.00 & 0.00 \\
      Solve equation & 0.00 & 0.00 & 0.00 & 0.00 & 0.00 & 0.00 & 0.00 & 0.00 \\
      Stack blocks by language & \underline{3.33} & \underline{5.87} & \textbf{8.67} & \textbf{11.07} & 0.67 & 2.53 & 0.67 & 3.20 \\
      Store tools in toolbox & 0.00 & \textbf{0.33} & 0.00 & 0.00 & 0.00 & \underline{0.17} & 0.00 & 0.00 \\
      \bottomrule
    \end{tabularx}
  \endgroup
\end{table*}

\begin{table*}[tp]
  \centering
  \caption{\textbf{RoboTwin 2.0 task success under clean-only training.} Success rates (\%) evaluated on Clean and Rand test scenes.}
  \label{tab:uw-robotwin-tasks-clean}
  \begingroup\small
    \setlength{\tabcolsep}{3pt}
    \renewcommand{\arraystretch}{1.0}
    \begin{tabularx}{\textwidth}{l>{\centering\arraybackslash}X>{\centering\arraybackslash}X>{\centering\arraybackslash}X>{\centering\arraybackslash}X>{\centering\arraybackslash}X>{\centering\arraybackslash}X>{\centering\arraybackslash}X>{\centering\arraybackslash}X}
      \toprule
      & \multicolumn{4}{c}{\textbf{Clean}} & \multicolumn{4}{c}{\textbf{Rand}} \\
      \cmidrule(lr){2-5}\cmidrule(lr){6-9}
      & \multicolumn{2}{c}{\textbf{PM}} & \multicolumn{2}{c}{\textbf{No PM}} & \multicolumn{2}{c}{\textbf{PM}} & \multicolumn{2}{c}{\textbf{No PM}} \\
      \cmidrule(lr){2-3}\cmidrule(lr){4-5}\cmidrule(lr){6-7}\cmidrule(lr){8-9}
      \textbf{Task} & \textbf{CNN} & \textbf{Rule} & \textbf{CNN} & \textbf{Rule} & \textbf{CNN} & \textbf{Rule} & \textbf{CNN} & \textbf{Rule} \\
      \midrule
      Adjust bottle & \textbf{100} & \textbf{100} & \textbf{100} & \underline{92} & \underline{34} & 19 & \textbf{35} & 5 \\
      Beat block hammer & \underline{99} & \textbf{100} & 97 & 96 & \textbf{39} & 26 & \underline{35} & 25 \\
      Blocks ranking RGB & 97 & 97 & \underline{99} & \textbf{100} & \textbf{50} & \underline{45} & 43 & 35 \\
      Blocks ranking size & 52 & \textbf{55} & 52 & \underline{54} & 1 & 1 & \textbf{4} & \underline{3} \\
      Click alarmclock & \underline{78} & \textbf{87} & 59 & 70 & \underline{43} & \textbf{44} & 41 & 32 \\
      Click bell & \underline{82} & \textbf{98} & 56 & 81 & \underline{29} & \textbf{30} & 12 & 13 \\
      Dump bin large bin & 88 & \textbf{91} & \underline{90} & 80 & \textbf{47} & 24 & \underline{45} & 11 \\
      Grab roller & \textbf{100} & \textbf{100} & \textbf{100} & \textbf{100} & \textbf{33} & \underline{32} & 28 & 26 \\
      Handover block & \textbf{100} & \textbf{100} & \textbf{100} & \underline{99} & 56 & \underline{60} & 57 & \textbf{61} \\
      Handover microphone & \underline{96} & 93 & \textbf{100} & 91 & \textbf{19} & \underline{18} & 17 & 16 \\
      Hanging mug & 48 & \textbf{53} & 45 & \underline{49} & \textbf{15} & 6 & \underline{14} & 7 \\
      Lift pot & \underline{99} & \textbf{100} & 96 & 97 & \underline{15} & 14 & \textbf{16} & \textbf{16} \\
      Move can pot & \textbf{99} & 95 & \textbf{99} & \underline{98} & \textbf{25} & \underline{22} & 16 & 14 \\
      Move pill bottle pad & \textbf{100} & 98 & \textbf{100} & \underline{99} & 10 & 9 & \underline{14} & \textbf{16} \\
      Move playing card away & \textbf{100} & \textbf{100} & \underline{98} & \underline{98} & \textbf{44} & \underline{40} & 35 & 29 \\
      Move stapler pad & \underline{96} & \textbf{97} & 88 & 85 & 18 & 15 & \textbf{20} & \underline{19} \\
      Open laptop & 86 & \underline{91} & \textbf{92} & \underline{91} & 11 & 9 & \underline{20} & \textbf{24} \\
      Open microwave & \textbf{59} & 52 & \underline{56} & 53 & \textbf{15} & \underline{11} & 9 & 9 \\
      Pick diverse bottles & \underline{93} & \underline{93} & \textbf{94} & 91 & \underline{56} & 55 & \textbf{58} & \textbf{58} \\
      Pick dual bottles & \textbf{100} & \textbf{100} & \textbf{100} & \textbf{100} & \underline{78} & \textbf{82} & 77 & 77 \\
      Place A to B left & \textbf{95} & \underline{94} & 93 & \underline{94} & \underline{24} & 15 & \textbf{26} & 18 \\
      Place A to B right & \underline{95} & 93 & \textbf{96} & \textbf{96} & \textbf{25} & 18 & \underline{23} & 20 \\
      Place bread basket & 92 & \textbf{94} & 89 & \underline{93} & \underline{59} & \textbf{60} & 52 & 52 \\
      Place bread skillet & \underline{92} & 89 & \textbf{93} & 90 & \textbf{33} & \textbf{33} & 22 & \underline{24} \\
      Place burger fries & \underline{98} & \textbf{99} & 96 & 97 & 39 & \underline{40} & \textbf{45} & \underline{40} \\
      Place can basket & \textbf{83} & 81 & \underline{82} & 81 & \underline{24} & \textbf{26} & 22 & \underline{24} \\
      Place cans plastic box & \textbf{100} & \textbf{100} & \textbf{100} & \textbf{100} & 67 & 61 & \textbf{69} & \underline{68} \\
      Place container plate & \underline{96} & \underline{96} & \textbf{97} & \textbf{97} & \textbf{46} & \underline{42} & 34 & 33 \\
      Place dual shoes & 92 & \underline{94} & \textbf{97} & 92 & \underline{45} & \textbf{48} & 42 & 44 \\
      Place empty cup & \textbf{100} & \underline{99} & \underline{99} & \underline{99} & \textbf{31} & \underline{28} & 27 & 26 \\
      Place fan & \textbf{91} & \underline{90} & 89 & \underline{90} & \underline{5} & 2 & \textbf{10} & 4 \\
      Place mouse pad & \underline{92} & \underline{92} & \textbf{93} & \underline{92} & 15 & 14 & \textbf{22} & \underline{19} \\
      Place object basket & 86 & \textbf{92} & \underline{87} & 86 & \textbf{32} & \underline{27} & 25 & 17 \\
      Place object scale & \underline{96} & \textbf{97} & 95 & \textbf{97} & \textbf{19} & 14 & 16 & \underline{17} \\
      Place object stand & 97 & \underline{99} & \underline{99} & \textbf{100} & \textbf{55} & \underline{54} & 52 & 48 \\
      Place phone stand & \textbf{96} & \underline{94} & \underline{94} & 93 & 21 & 22 & \textbf{25} & \underline{23} \\
      Place shoe & \textbf{97} & \underline{96} & 94 & 93 & \textbf{43} & \underline{42} & 34 & 34 \\
      Press stapler & 87 & 89 & \textbf{93} & \underline{92} & \underline{20} & 14 & 18 & \textbf{22} \\
      Put bottles dustbin & \underline{99} & 95 & \textbf{100} & 97 & \textbf{39} & 28 & \underline{35} & 31 \\
      Put object cabinet & \underline{82} & 77 & \textbf{86} & 68 & \textbf{27} & 19 & \underline{21} & 13 \\
      Rotate QR code & \underline{94} & 91 & \underline{94} & \textbf{96} & 2 & \underline{3} & \textbf{6} & 2 \\
      Scan object & \underline{96} & \textbf{97} & \underline{96} & 95 & 32 & 32 & \textbf{39} & \underline{34} \\
      Shake bottle & \textbf{100} & \textbf{100} & \textbf{100} & \textbf{100} & \textbf{71} & \underline{68} & 60 & 60 \\
      Shake bottle horizontally & \textbf{100} & \underline{99} & \textbf{100} & \textbf{100} & \textbf{71} & \textbf{71} & \underline{68} & 65 \\
      Stack blocks three & \underline{99} & 98 & \underline{99} & \textbf{100} & \textbf{62} & \underline{59} & 46 & 43 \\
      Stack blocks two & \textbf{100} & \textbf{100} & \textbf{100} & \textbf{100} & \underline{73} & \textbf{76} & 55 & 52 \\
      Stack bowls three & 77 & \textbf{84} & 79 & \underline{80} & 55 & 49 & \textbf{58} & \underline{57} \\
      Stack bowls two & \textbf{96} & 91 & 91 & \underline{93} & \textbf{77} & 66 & \underline{74} & 70 \\
      Stamp seal & \textbf{91} & 88 & 87 & \underline{90} & \underline{15} & 14 & \textbf{21} & \underline{15} \\
      Turn switch & 75 & \textbf{81} & 71 & \underline{76} & \underline{15} & \underline{15} & \textbf{17} & 9 \\
      \midrule
      \textbf{Average} & \underline{91.32} & \textbf{91.78} & 90.20 & 90.02 & \textbf{35.60} & 32.44 & \underline{33.20} & 29.60 \\
      \bottomrule
    \end{tabularx}
  \endgroup
\end{table*}

\begin{table*}[tp]
  \centering

  \caption{\textbf{RoboTwin 2.0 task success under full training.} Success rates (\%) evaluated on Clean and Rand test scenes.}

  \label{tab:uw-robotwin-tasks-full}
  \begingroup\small
    \setlength{\tabcolsep}{3pt}
    \renewcommand{\arraystretch}{1.0}
    \begin{tabularx}{\textwidth}{l>{\centering\arraybackslash}X>{\centering\arraybackslash}X>{\centering\arraybackslash}X>{\centering\arraybackslash}X>{\centering\arraybackslash}X>{\centering\arraybackslash}X>{\centering\arraybackslash}X>{\centering\arraybackslash}X}
      \toprule
      & \multicolumn{4}{c}{\textbf{Clean}} & \multicolumn{4}{c}{\textbf{Rand}} \\
      \cmidrule(lr){2-5}\cmidrule(lr){6-9}
      & \multicolumn{2}{c}{\textbf{PM}} & \multicolumn{2}{c}{\textbf{No PM}} & \multicolumn{2}{c}{\textbf{PM}} & \multicolumn{2}{c}{\textbf{No PM}} \\
      \cmidrule(lr){2-3}\cmidrule(lr){4-5}\cmidrule(lr){6-7}\cmidrule(lr){8-9}
      \textbf{Task} & \textbf{CNN} & \textbf{Rule} & \textbf{CNN} & \textbf{Rule} & \textbf{CNN} & \textbf{Rule} & \textbf{CNN} & \textbf{Rule} \\
      \midrule
      Adjust bottle & \textbf{100} & 97 & \textbf{100} & \underline{99} & \textbf{100} & \textbf{100} & \textbf{100} & \textbf{100} \\
      Beat block hammer & 95 & \underline{98} & 93 & \textbf{100} & \underline{98} & 97 & \underline{98} & \textbf{100} \\
      Blocks ranking RGB & 96 & \underline{99} & \textbf{100} & 98 & 97 & \underline{99} & \underline{99} & \textbf{100} \\
      Blocks ranking size & \textbf{87} & \underline{84} & 82 & 83 & 86 & \underline{87} & \textbf{90} & 86 \\
      Click alarmclock & \textbf{99} & \underline{98} & 96 & 96 & \underline{99} & \underline{99} & \textbf{100} & \underline{99} \\
      Click bell & \textbf{100} & \textbf{100} & \textbf{100} & \textbf{100} & \textbf{100} & \textbf{100} & \textbf{100} & \textbf{100} \\
      Dump bin large bin & \underline{94} & 77 & \textbf{96} & 77 & \textbf{96} & 67 & \underline{92} & 89 \\
      Grab roller & \textbf{100} & \underline{95} & \textbf{100} & \textbf{100} & \underline{99} & 93 & \textbf{100} & \underline{99} \\
      Handover block & \textbf{100} & \textbf{100} & \textbf{100} & \textbf{100} & \textbf{98} & \underline{97} & 95 & \textbf{98} \\
      Handover microphone & \textbf{99} & \underline{96} & \textbf{99} & 95 & 92 & \underline{96} & \textbf{99} & 91 \\
      Hanging mug & \underline{88} & 80 & \textbf{89} & 72 & \textbf{79} & 56 & \underline{78} & 63 \\
      Lift pot & \textbf{100} & \underline{99} & \textbf{100} & \textbf{100} & \textbf{99} & \textbf{99} & \textbf{99} & \underline{98} \\
      Move can pot & \textbf{100} & \underline{99} & \textbf{100} & \underline{99} & \underline{99} & \textbf{100} & \underline{99} & \underline{99} \\
      Move pill bottle pad & 98 & \underline{99} & \textbf{100} & \underline{99} & \underline{99} & \underline{99} & \textbf{100} & \textbf{100} \\
      Move playing card away & \textbf{100} & \textbf{100} & \textbf{100} & \textbf{100} & \textbf{100} & \textbf{100} & \textbf{100} & \textbf{100} \\
      Move stapler pad & \textbf{100} & 94 & \underline{97} & \underline{97} & \textbf{98} & 86 & \textbf{98} & \underline{88} \\
      Open laptop & \underline{97} & 96 & \textbf{98} & 94 & \textbf{100} & \underline{96} & \textbf{100} & \textbf{100} \\
      Open microwave & \underline{58} & 47 & \textbf{76} & 49 & \underline{82} & 43 & \textbf{90} & 44 \\
      Pick diverse bottles & \textbf{99} & \underline{98} & \textbf{99} & 97 & \underline{97} & \underline{97} & \underline{97} & \textbf{98} \\
      Pick dual bottles & \textbf{100} & \textbf{100} & \textbf{100} & \textbf{100} & \textbf{100} & \textbf{100} & \textbf{100} & \textbf{100} \\
      Place A to B left & \textbf{96} & \underline{95} & 94 & 94 & 96 & \textbf{99} & \underline{97} & 96 \\
      Place A to B right & \underline{99} & \textbf{100} & 97 & \underline{99} & \textbf{98} & 94 & 95 & \underline{96} \\
      Place bread basket & \textbf{93} & \textbf{93} & \underline{90} & \textbf{93} & 89 & \underline{93} & \textbf{95} & \underline{93} \\
      Place bread skillet & \textbf{96} & 89 & \underline{94} & 92 & 88 & 85 & \underline{91} & \textbf{93} \\
      Place burger fries & \textbf{100} & \underline{98} & \textbf{100} & 96 & \textbf{100} & 95 & \underline{99} & 98 \\
      Place can basket & 53 & 61 & \underline{80} & \textbf{81} & \underline{47} & 44 & \textbf{71} & \textbf{71} \\
      Place cans plastic box & \textbf{100} & \textbf{100} & \textbf{100} & \textbf{100} & \textbf{100} & \textbf{100} & \textbf{100} & \textbf{100} \\
      Place container plate & \textbf{100} & \textbf{100} & \underline{97} & \underline{97} & \underline{98} & 97 & \textbf{100} & \textbf{100} \\
      Place dual shoes & \underline{97} & \underline{97} & \textbf{98} & \textbf{98} & 92 & \underline{97} & 96 & \textbf{99} \\
      Place empty cup & \textbf{100} & \textbf{100} & \textbf{100} & \underline{99} & \textbf{100} & \textbf{100} & \textbf{100} & \textbf{100} \\
      Place fan & \underline{98} & \textbf{99} & \underline{98} & 96 & \textbf{97} & 91 & \underline{96} & 92 \\
      Place mouse pad & \underline{99} & \underline{99} & \textbf{100} & \textbf{100} & \underline{98} & \underline{98} & \textbf{99} & 97 \\
      Place object basket & 88 & \underline{89} & 88 & \textbf{90} & \underline{90} & 88 & \textbf{95} & 89 \\
      Place object scale & \textbf{100} & \underline{99} & 98 & \underline{99} & \textbf{99} & \textbf{99} & \underline{98} & 97 \\
      Place object stand & 98 & \underline{99} & \textbf{100} & 98 & \underline{99} & 98 & \underline{99} & \textbf{100} \\
      Place phone stand & \textbf{98} & 96 & \textbf{98} & \underline{97} & \textbf{98} & \underline{93} & \textbf{98} & \underline{93} \\
      Place shoe & \textbf{100} & \textbf{100} & \textbf{100} & \textbf{100} & \textbf{100} & \textbf{100} & \textbf{100} & \textbf{100} \\
      Press stapler & \textbf{71} & 67 & \underline{70} & 52 & \underline{67} & 56 & \textbf{77} & 57 \\
      Put bottles dustbin & \textbf{98} & 94 & \underline{97} & \underline{97} & \underline{90} & \textbf{92} & \textbf{92} & \textbf{92} \\
      Put object cabinet & \underline{86} & 81 & \textbf{89} & 72 & \textbf{90} & 77 & \underline{85} & 75 \\
      Rotate QR code & 93 & \underline{96} & \textbf{98} & 94 & \textbf{97} & 93 & \underline{95} & 86 \\
      Scan object & \textbf{98} & \underline{95} & \textbf{98} & \underline{95} & \underline{97} & 96 & \textbf{98} & \underline{97} \\
      Shake bottle & \underline{99} & \underline{99} & \textbf{100} & \textbf{100} & \underline{98} & \textbf{99} & \underline{98} & \underline{98} \\
      Shake bottle horizontally & \underline{99} & 98 & \textbf{100} & \textbf{100} & \textbf{99} & \underline{98} & \underline{98} & \textbf{99} \\
      Stack blocks three & \textbf{99} & \textbf{99} & \textbf{99} & \underline{98} & \underline{96} & \textbf{99} & 95 & \textbf{99} \\
      Stack blocks two & \textbf{100} & \textbf{100} & \textbf{100} & \textbf{100} & \textbf{100} & \textbf{100} & \textbf{100} & \textbf{100} \\
      Stack bowls three & 77 & \underline{84} & \textbf{85} & 82 & 79 & \underline{80} & \textbf{84} & \textbf{84} \\
      Stack bowls two & \underline{94} & \textbf{95} & 93 & 93 & \underline{96} & 94 & 95 & \textbf{98} \\
      Stamp seal & \underline{99} & 97 & 97 & \textbf{100} & \underline{99} & \textbf{100} & 97 & 98 \\
      Turn switch & \textbf{87} & \underline{83} & 79 & 82 & \textbf{88} & 83 & \underline{84} & 81 \\
      \midrule
      \textbf{Average} & \underline{94.50} & 93.16 & \textbf{95.24} & 92.98 & \underline{94.06} & 90.98 & \textbf{95.22} & 92.60 \\
      \bottomrule
    \end{tabularx}
  \endgroup
\end{table*}

On RoboDojo, the improvement in long-horizon performance from CNN decoding with PM is particularly pronounced on Play Tic Tac Toe, where success increases from 2.00\% to 47.33\%. Generalization remains challenging for the same policy on Fold Clothes, where success drops from 62.67\% in Normal scenes to 12.00\% in Random scenes (Table~\ref{tab:uw-dojo-tasks}). On RoboTwin 2.0, full training improves Rand success rates over clean-only training across all 50 tasks for the PM policy with CNN decoding, including an increase from 1\% to 86\% on Blocks Ranking Size (Tables~\ref{tab:uw-robotwin-tasks-clean} and~\ref{tab:uw-robotwin-tasks-full}).

\section{Additional Analysis}
\label{appendix:analysis}
\subsection{Action Encoding Error Comparison}
\begin{figure*}[!tp]
  \centering
  \includegraphics[width=0.85\textwidth]{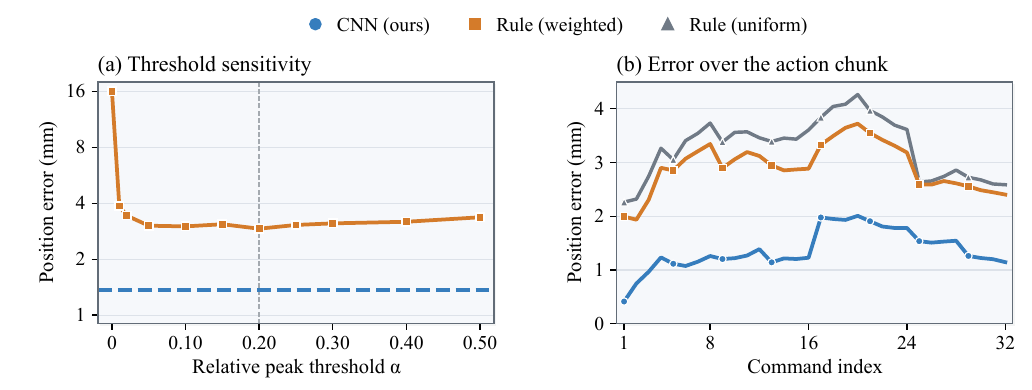}
  \caption{\textbf{Action decoding on collected trajectories.} Position error after VAE reconstruction versus (a) relative peak threshold and (b) action step, evaluated on 680 RoboDojo windows. Panel (a) uses a logarithmic y-axis, while panel (b) uses a fixed threshold of 0.20.}
  \label{fig:uw-error-curves}
\end{figure*}
\begin{table}[tbp]
  \centering

  \caption{\textbf{Action reconstruction after VAE compression.} Reconstruction errors evaluated on training-source and re-collected trajectories.}

  \label{tab:uw-action-reconstruction}
  \begingroup\small
    \setlength{\tabcolsep}{1.5pt}
    \renewcommand{\arraystretch}{1.05}
    \begin{tabularx}{\columnwidth}{>{\raggedright\arraybackslash}Xrrrrrr}
      \toprule
      \textbf{Decoder} & \multicolumn{2}{c}{\textbf{Pos. (mm) $\downarrow$}} & \multicolumn{2}{c}{\textbf{Angle ($^\circ$) $\downarrow$}} & \multicolumn{2}{c}{\textbf{Grip. $\downarrow$}} \\
      \cmidrule(lr){2-3}\cmidrule(lr){4-5}\cmidrule(lr){6-7}
      & \textbf{Mean} & \textbf{P95} & \textbf{Mean} & \textbf{P95} & \textbf{Mean} & \textbf{P95} \\
      \midrule
      \rowcolor{UWGroupBackground}
      \multicolumn{7}{l}{\textbf{\textit{(a) Training demonstrations}}} \\
      Rule (uniform) & 3.049 & 7.945 & 1.788 & 5.069 & 0.00883 & 0.01706 \\
      Rule (weighted) & 2.647 & 7.458 & 1.568 & 4.973 & 0.00883 & 0.01706 \\
      CNN (perspective) & \underline{1.890} & \underline{5.777} & \underline{0.952} & \underline{3.388} & \textbf{0.00165} & \textbf{0.00648} \\
      MLP (latent) & 3.133 & 8.432 & 1.661 & 5.205 & 0.00619 & 0.02691 \\
      \rowcolor{UWOurBackground}
      \textbf{CNN (ours)} & \textbf{1.114} & \textbf{3.603} & \textbf{0.624} & \textbf{2.220} & \underline{0.00174} & \underline{0.00700} \\
      \midrule
      \rowcolor{UWGroupBackground}
      \multicolumn{7}{l}{\textbf{\textit{(b) Re-collected trajectories}}} \\
      Rule (uniform) & 3.282 & 8.374 & 2.075 & 5.591 & 0.00952 & 0.01921 \\
      Rule (weighted) & 2.920 & 7.469 & 1.845 & 5.307 & 0.00952 & 0.01921 \\
      CNN (perspective) & \underline{2.260} & \underline{6.292} & \underline{1.304} & \underline{3.842} & \textbf{0.00263} & \textbf{0.01089} \\
      MLP (latent) & 4.715 & 12.914 & 2.733 & 8.579 & 0.01693 & 0.06628 \\
      \rowcolor{UWOurBackground}
      \textbf{CNN (ours)} & \textbf{1.373} & \textbf{3.938} & \textbf{0.829} & \textbf{2.549} & \underline{0.00268} & \underline{0.01098} \\
      \bottomrule
    \end{tabularx}
  \endgroup
\end{table}

We render known actions, compress them using the frozen VAE, and compare the reconstructed actions with the originals. The two rule-based methods fuse orthographic projections using either uniform or resolution-based weights, while the CNN variants learn to locate the markers. The MLP directly predicts marker coordinates and gripper openness from the action latents, bypassing VAE image decoding. Following the causal temporal structure of the VAE, each block of 16 actions is decoded using its corresponding latent frame and all preceding latent frames. The perspective CNN retains the same marker encoding, action packing, and network architecture, but uses fixed virtual cameras and ray-based reconstruction following Action Images~\cite{zhen2026action}. All learned decoders use the same training budget and settings.

Table~\ref{tab:uw-action-reconstruction} reports results separately for training-source and collected windows. For future actions, we first weight tasks equally, followed by demonstrations within each task, unique source actions within each demonstration, and repeated contexts within each action, with equal weighting for both arms. P95 is computed using the same weighted distribution. The orthographic CNN achieves the lowest mean and P95 position and angular errors on both sets. On collected windows, it achieves a mean position error of 1.37\,mm, compared with 2.26\,mm for the perspective CNN, which achieves a slightly lower gripper error. These results suggest that perspective-based encoding makes accurate action decoding more challenging, even with CNN-based refinement.

On collected windows, suppressing weak responses improves rule-based marker localization, with little variation across relative thresholds of 0.05--0.25 (Fig.~\ref{fig:uw-error-curves}(a)). The CNN achieves lower mean position error than either rule-based method at every action step (Fig.~\ref{fig:uw-error-curves}(b)). For each step, we average errors across arms within windows, windows within episodes, episodes within tasks, and finally across tasks.

\subsection{Attention Weight Analysis}
\begin{figure*}[!tp]
  \centering
  \includegraphics[width=0.89\textwidth]{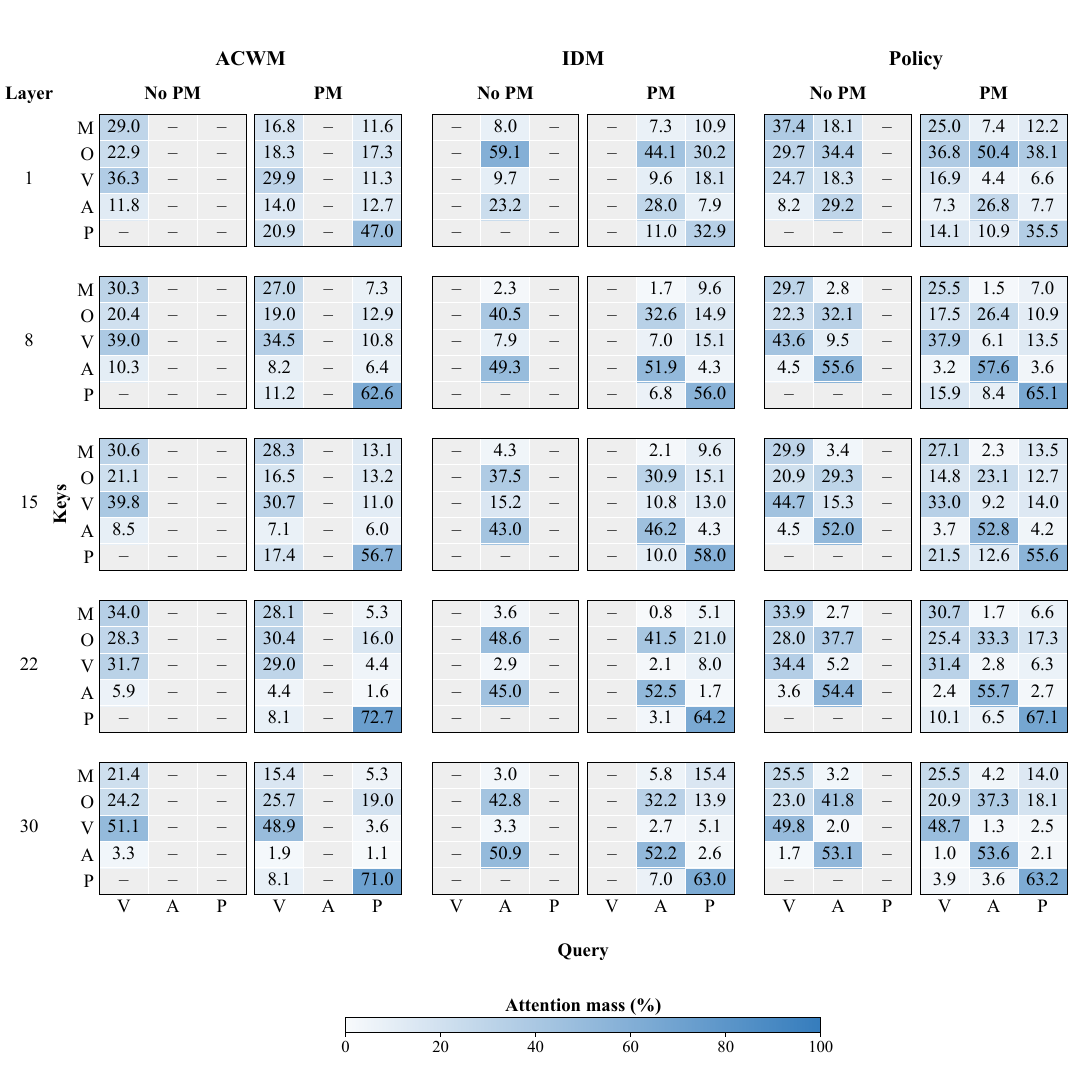}
  \caption{\textbf{Attention allocation across modalities.} Each matrix represents one of five sampled layers from an ACWM, IDM, or policy model, with or without point maps. For each query group (columns), cells show the mean percentage of attention assigned to each key group (rows). The groups are memory ($M$), current RGB and action ($O$), future RGB ($V$), future actions ($A$), and point maps ($P$). Gray dashes indicate absent or conditioned groups.}
  \label{fig:uw-attention-depth}
\end{figure*}

We analyze attention weights from a single forward pass at $\tau=0.5$ on six RoboDojo windows from distinct tasks. For each task-specific model, the PM and no-PM variants use the same RGB and action latents, text prompts, memory, and noise for the shared streams. Figure~\ref{fig:uw-attention-depth} reports the total attention assigned to each key group, averaged over spatial queries, attention heads, and windows, with equal weighting across point-map query frames. The accompanying data also report attention per visible key to account for differences in group size.

At layer 30, action queries in the policy models assign 53--54\% of their attention to future action keys and 37--42\% to current observations across the two variants. In all three models with PM, point-map queries assign most of their attention to point-map keys at this layer (63--71\%). These results suggest that action queries maintain strong connections to current observations, while point-map queries primarily aggregate geometric information.

\subsection{Latency}
\begin{table}[tbp]
  \centering
  \caption{\textbf{Action-decoder latency on an A800 GPU (ms).} Decoding latency per 32-action chunk.}
  \label{tab:uw-action-decoder-latency}
  \begingroup\small
    \setlength{\tabcolsep}{3pt}
    \renewcommand{\arraystretch}{1.05}
    \begin{tabularx}{\columnwidth}{l>{\centering\arraybackslash}X>{\centering\arraybackslash}X>{\centering\arraybackslash}X}
      \toprule
      \textbf{Decoder} & \textbf{Mean} & \textbf{P50} & \textbf{P95} \\
      \midrule
      Rule (uniform) & \underline{3.618} & \underline{3.614} & \underline{3.662} \\
      Rule (weighted) & \textbf{3.412} & \textbf{3.411} & \textbf{3.450} \\
      CNN (perspective) & 10.680 & 10.631 & 10.822 \\
      MLP (latent) & 5.109 & 5.106 & 5.146 \\
      \rowcolor{UWOurBackground}
      CNN (ours) & 8.373 & 8.347 & 8.493 \\
      \bottomrule
    \end{tabularx}
  \endgroup
\end{table}

\begin{table}[tbp]
  \centering
  \caption{\textbf{Native inference latency on an A800 GPU (ms).} End-to-end latency for generating 32 actions with 10 denoising steps.}
  \label{tab:uw-latency-a800}
  \begingroup\small
    \setlength{\tabcolsep}{3pt}
    \renewcommand{\arraystretch}{1.05}
    \begin{tabularx}{\columnwidth}{l>{\centering\arraybackslash}X>{\centering\arraybackslash}X>{\centering\arraybackslash}X}
      \toprule
      \textbf{Method} & \textbf{Mean} & \textbf{P50} & \textbf{P95} \\
      \midrule
      Action Images~\cite{zhen2026action} & 19581.91 & 19630.77 & 19859.52 \\
      Fast-WAM (joint)~\cite{yuan2026fast} & 839.97 & 824.59 & 898.56 \\
      \rowcolor{UWOurBackground}
      \textbf{UniWAVE} & 803.31 & 804.06 & 815.76 \\
      \bottomrule
    \end{tabularx}
  \endgroup
\end{table}

We measure latency per 32-action chunk with a batch size of one on an A800 GPU, using fixed inputs and CUDA synchronization. For decoder timing, BF16 inputs and FP32 decoder weights are kept on the GPU, excluding VAE execution. The CNN variants take 8.37\,ms and 10.68\,ms on average, compared with 3.41\,ms for the weighted rule-based decoder (Table~\ref{tab:uw-action-decoder-latency}).

End-to-end latency is measured from decoded CPU observations and includes ten denoising steps and each model's native action decoding, with T5 text embeddings cached. UniWAVE with visual memory and CNN decoding achieves an average latency of 803\,ms, compared with 840\,ms for FastWAM under similar settings but without memory input (Table~\ref{tab:uw-latency-a800}). Both models generate bimanual actions, in end-effector space for UniWAVE and joint space for FastWAM. Action Images additionally estimates camera parameters from RGB observations and generates single-arm position and direction actions. Overall, UniWAVE achieves lower inference latency than FastWAM while substantially reducing computational cost compared with Action Images, demonstrating its efficiency and practicality for closed-loop robot control.

\subsection{Point Map Accuracy}
\begin{table}[tbp]
  \centering
  \caption{\textbf{Point-map accuracy in ACWM.} Accuracy of current and future geometry predictions conditioned on recorded action trajectories.}
  \label{tab:pointmap-accuracy}
  \begingroup\small
    \setlength{\tabcolsep}{2.5pt}
    \renewcommand{\arraystretch}{1.05}
    \begin{tabularx}{\columnwidth}{l>{\centering\arraybackslash}X>{\centering\arraybackslash}X>{\centering\arraybackslash}X>{\centering\arraybackslash}X}
      \toprule
      \textbf{Camera} & \shortstack{\textbf{XYZ EPE}\\\textbf{(mm)} $\downarrow$} & \shortstack{\textbf{Z RMSE}\\\textbf{(mm)} $\downarrow$} & \textbf{AbsRel} $\downarrow$ & \textbf{$\delta_1$ (\%)} $\uparrow$ \\
      \midrule
      \rowcolor{UWGroupBackground}
      \multicolumn{5}{l}{\textbf{\textit{(a) Current frame, all valid pixels}}} \\
      Head & 50.86 & 39.32 & 0.013 & 99.47 \\
      Left wrist & 12.39 & 17.73 & 0.037 & 97.52 \\
      Right wrist & 11.73 & 16.92 & 0.034 & 97.86 \\
      \midrule
      \rowcolor{UWGroupBackground}
      \multicolumn{5}{l}{\textbf{\textit{(b) Current frame, within bounds}}} \\
      Head & 11.13 & 20.09 & 0.013 & 99.66 \\
      Left wrist & 12.25 & 17.57 & 0.037 & 97.52 \\
      Right wrist & 11.64 & 16.61 & 0.034 & 97.86 \\
      \midrule
      \rowcolor{UWGroupBackground}
      \multicolumn{5}{l}{\textbf{\textit{(c) Future frames, all valid pixels}}} \\
      Head & 50.72 & 42.28 & 0.019 & 98.92 \\
      Left wrist & 17.21 & 26.51 & 0.061 & 95.57 \\
      Right wrist & 15.29 & 23.96 & 0.051 & 96.11 \\
      \midrule
      \rowcolor{UWGroupBackground}
      \multicolumn{5}{l}{\textbf{\textit{(d) Future frames, within bounds}}} \\
      Head & 13.43 & 27.65 & 0.018 & 99.09 \\
      Left wrist & 16.80 & 25.46 & 0.061 & 95.58 \\
      Right wrist & 15.01 & 23.16 & 0.051 & 96.11 \\
      \bottomrule
    \end{tabularx}
  \endgroup
\end{table}

To evaluate future geometry prediction under known robot motions, we use the ACWM model with PM within the UniWAVE architecture, conditioned on recorded end-effector trajectories. Neither current nor future point maps are provided as inputs. We compare the decoded XYZ coordinates against camera-space points reconstructed from synchronized depth maps and camera intrinsics, without scale alignment.

We evaluate 3D endpoint error, depth RMSE, absolute relative depth error, and $\delta_1$~\cite{eigen2014depth}, defined as the fraction of valid pixels satisfying $\widehat Z>0$ and $\max(\widehat Z/Z,Z/\widehat Z)<1.25$, where $\widehat Z$ and $Z$ denote the predicted and reference depths, respectively. We report results for all valid reference pixels and the subset within the encoding bounds. For each camera, we average per-frame metrics within replays, then across replays within each task, and finally across tasks. Non-positive predicted depths are treated as failures for $\delta_1$ and set to $10^{-6}$\,m when computing depth errors.

Within the encoding bounds, UniWAVE predicts future geometry with a 3D endpoint error of 13.43--16.80\,mm across the head and wrist views, compared with 11.13--12.25\,mm for the current frame. Overall, these results indicate that UniWAVE captures both current scene geometry and its action-conditioned evolution with centimeter-level accuracy within the modeled workspace.

\section{Additional Qualitative Results}
\label{appendix:qualitative_results}
\subsection{RoboDojo}
\begin{figure*}[p]
  \centering
  \captionsetup{font=footnotesize,skip=1pt}
  \includegraphics[width=\textwidth]{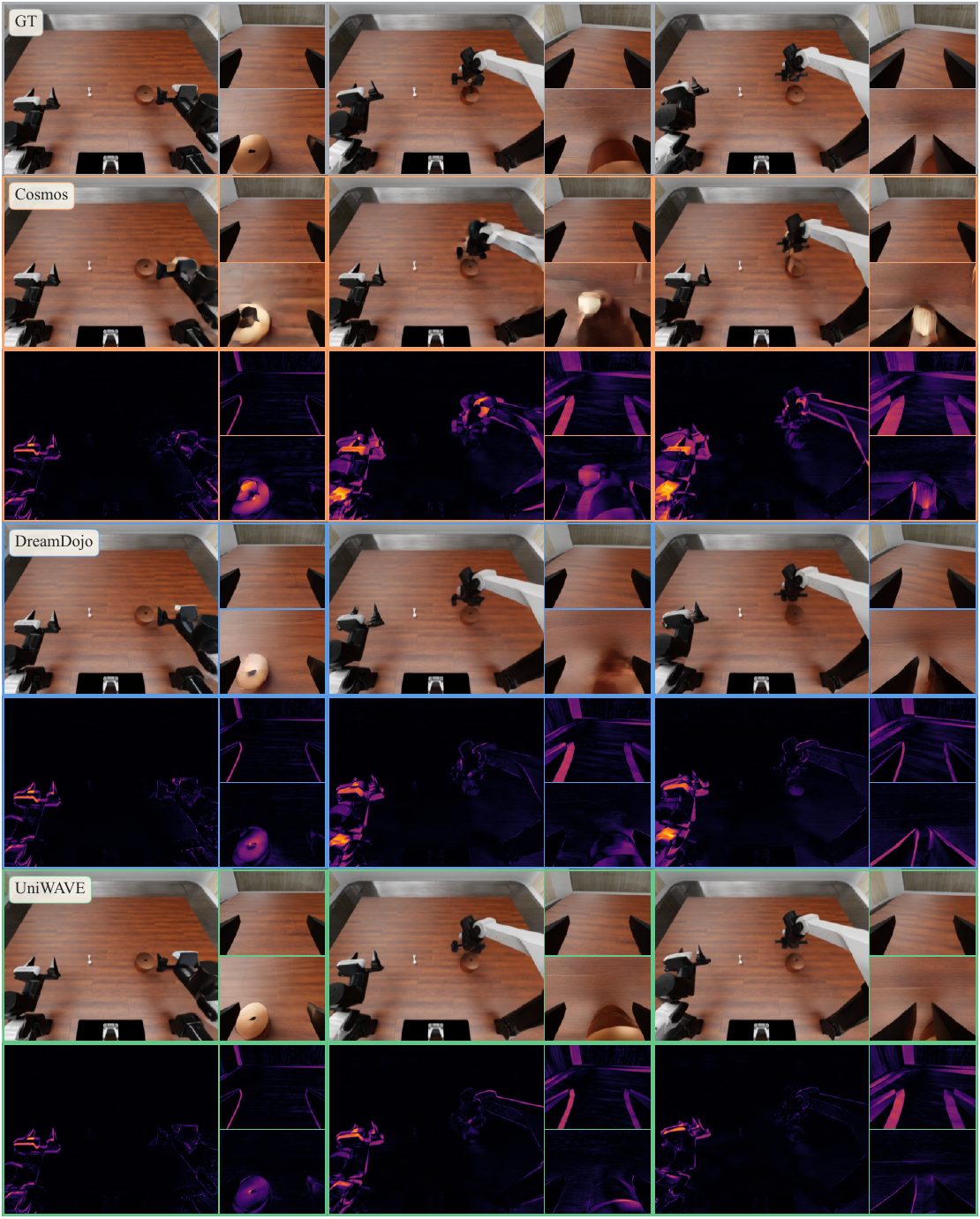}
  \caption{\textbf{Action-conditioned predictions on Insert Key (6\,cm, task-irrelevant OOD perturbation).} Rows show ground truth (GT), followed by predicted RGB frames and corresponding error maps for Cosmos (orange), DreamDojo (blue), and UniWAVE (green). Columns show steps 8, 20, and 32, with the head view on the left and wrist views on the right. Absolute RGB errors are visualized on a shared $[0,1]$ scale.}
  \label{fig:supp-acwm-moderate-059-new-trajectory}
\end{figure*}

\begin{figure*}[p]
  \centering
  \captionsetup{font=footnotesize,skip=1pt}
  \includegraphics[width=\textwidth]{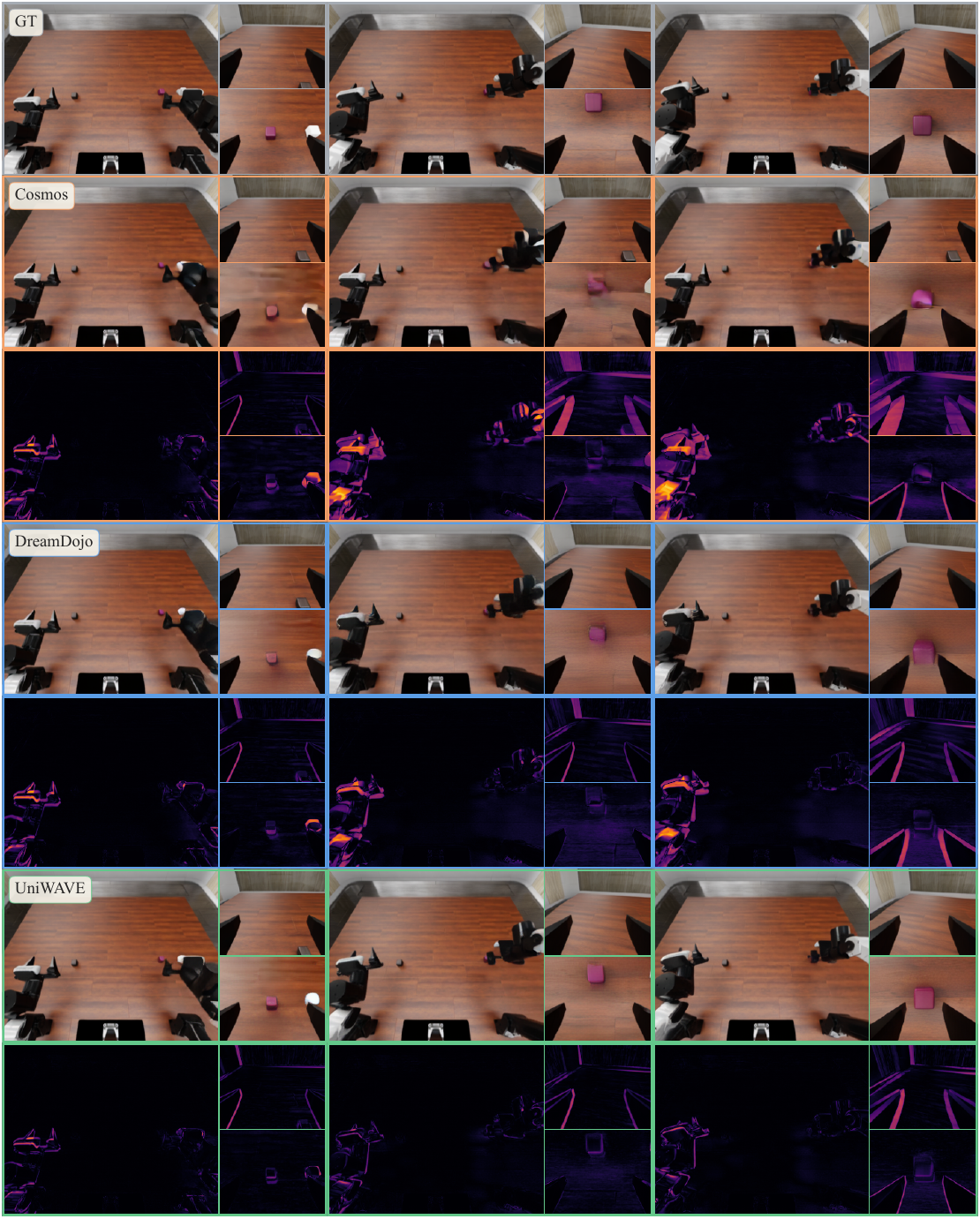}
  \caption{\textbf{Action-conditioned predictions on Stack Blocks (6\,cm, task-irrelevant OOD perturbation).} Rows show ground truth (GT), followed by predicted RGB frames and corresponding error maps for Cosmos (orange), DreamDojo (blue), and UniWAVE (green). Columns show steps 8, 20, and 32, with the head view on the left and wrist views on the right. Absolute RGB errors are visualized on a shared $[0,1]$ scale.}
  \label{fig:supp-acwm-moderate-143-new-trajectory}
\end{figure*}

\begin{figure*}[p]
  \centering
  \captionsetup{font=footnotesize,skip=1pt}
  \includegraphics[width=\textwidth]{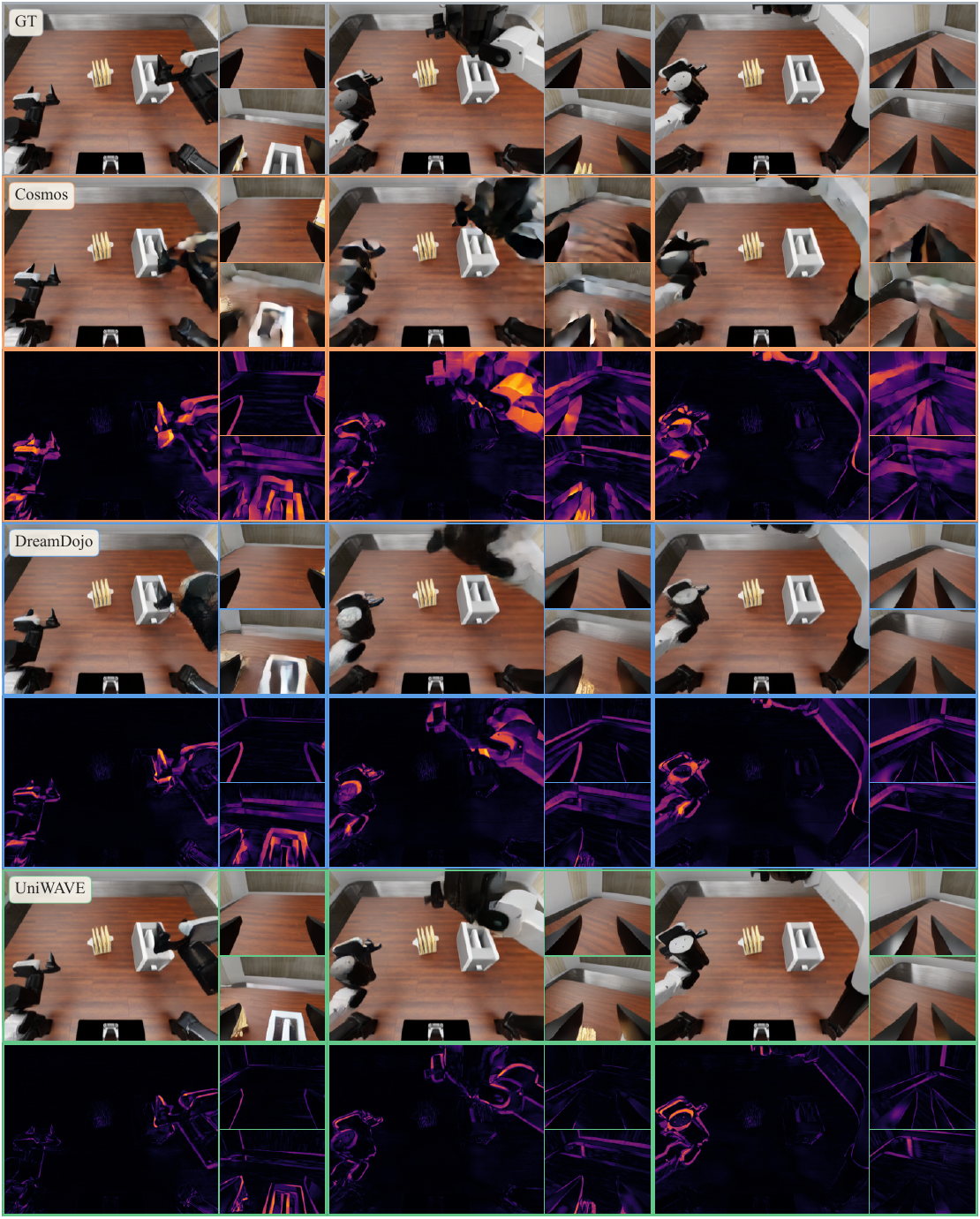}
  \caption{\textbf{Action-conditioned predictions on Make Toast (15\,cm, task-irrelevant OOD perturbation).} Rows show ground truth (GT), followed by predicted RGB frames and corresponding error maps for Cosmos (orange), DreamDojo (blue), and UniWAVE (green). Columns show steps 8, 20, and 32, with the head view on the left and wrist views on the right. Absolute RGB errors are visualized on a shared $[0,1]$ scale.}
  \label{fig:supp-acwm-larger-073-new-trajectory}
\end{figure*}

\begin{figure*}[p]
  \centering
  \captionsetup{font=footnotesize,skip=1pt}
  \includegraphics[width=\textwidth]{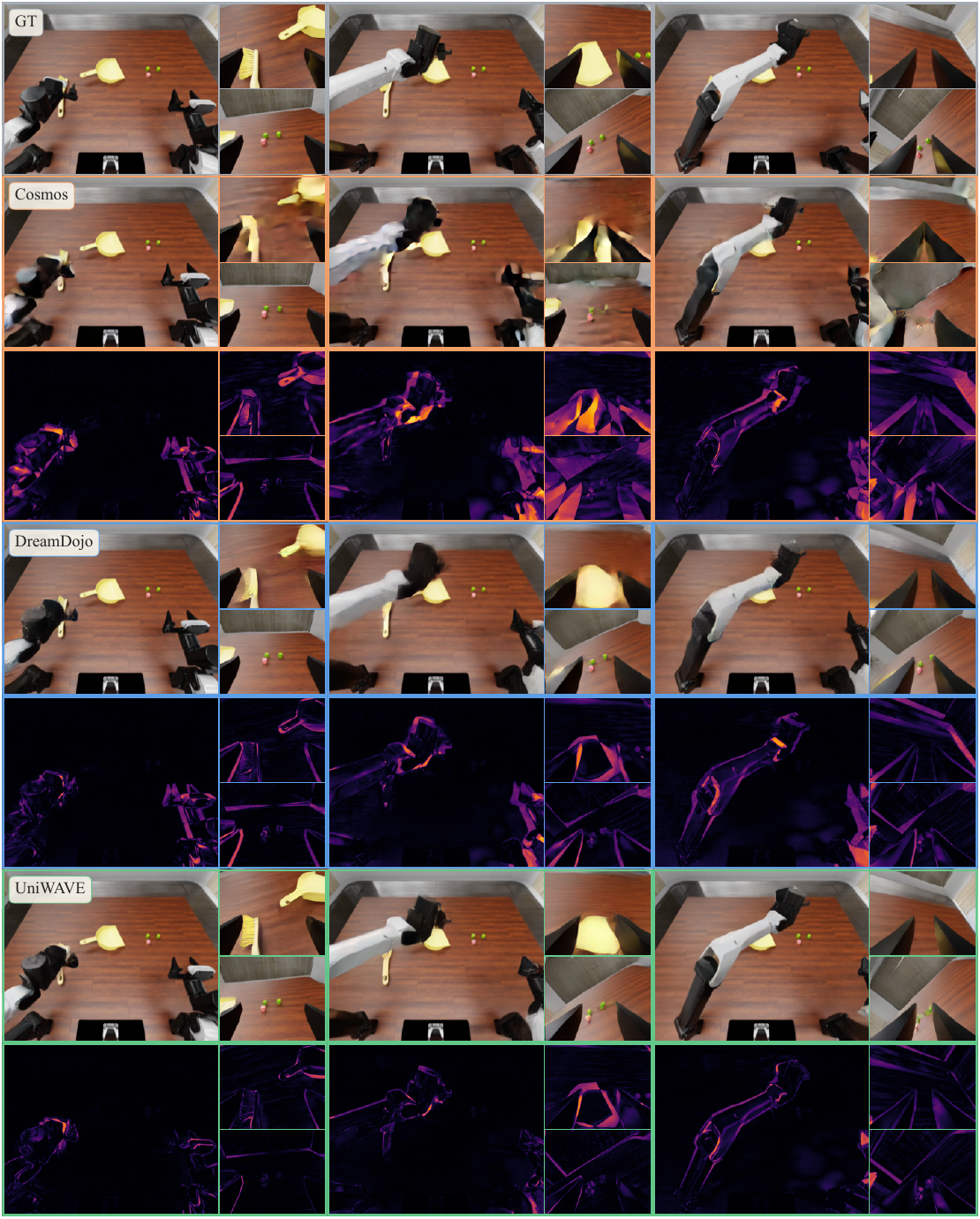}
  \caption{\textbf{Action-conditioned predictions on Sweep Blocks (15\,cm, task-irrelevant OOD perturbation).} Rows show ground truth (GT), followed by predicted RGB frames and corresponding error maps for Cosmos (orange), DreamDojo (blue), and UniWAVE (green). Columns show steps 8, 20, and 32, with the head view on the left and wrist views on the right. Absolute RGB errors are visualized on a shared $[0,1]$ scale.}
  \label{fig:supp-acwm-larger-168-new-trajectory}
\end{figure*}

\begin{figure*}[p]
  \centering
  \captionsetup{font=footnotesize,skip=1pt}
  \includegraphics[width=\textwidth]{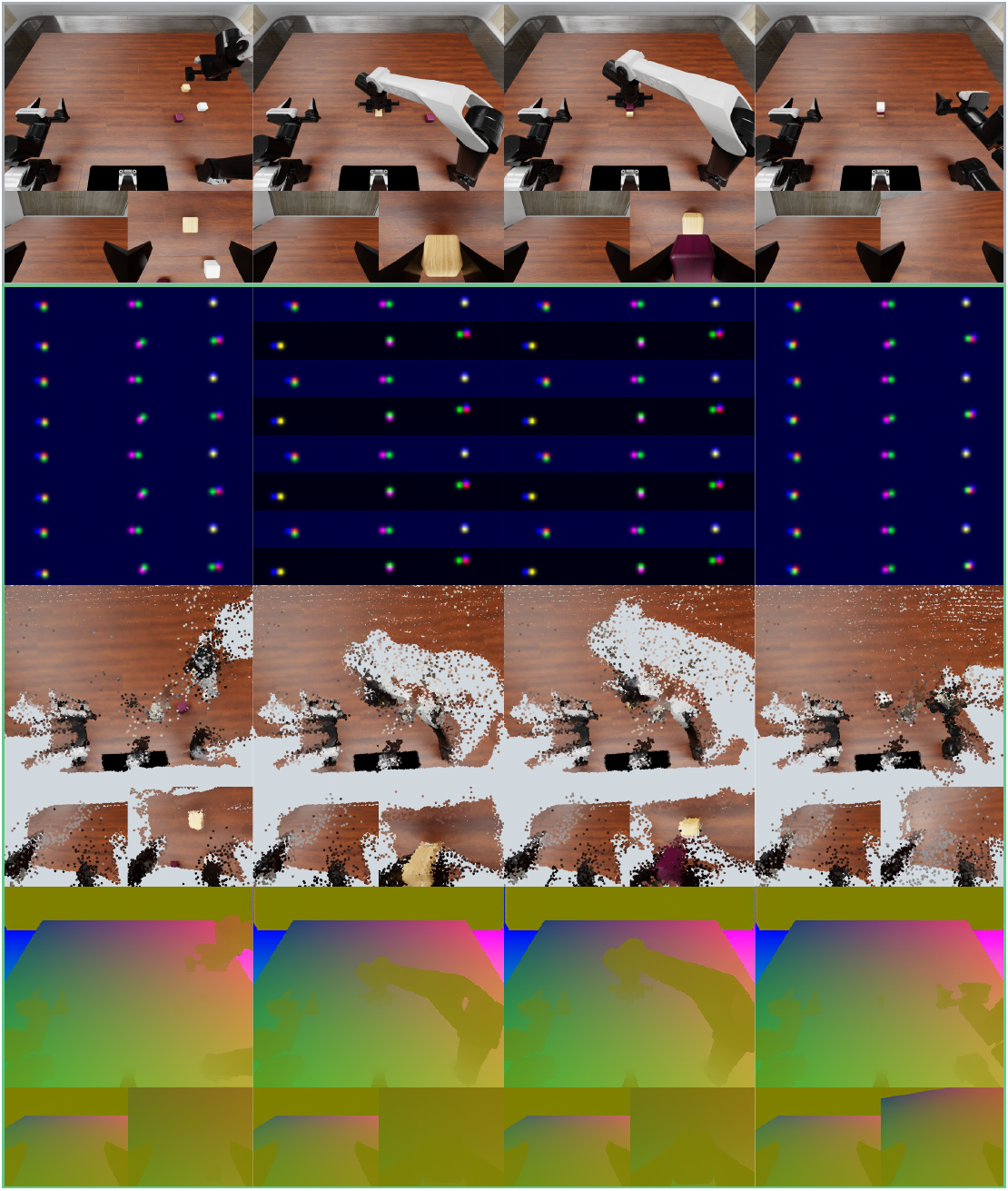}
  \caption{\textbf{Closed-loop execution on Stack Blocks.} Columns show control steps 16, 64, 136, and 256 from left to right. The gray border indicates observed RGB frames, while the green border groups predicted action videos, colored point clouds, and raw point maps, arranged from top to bottom. RGB and geometry panels show the head view above the left and right wrist views.}
  \label{fig:supp-execution-stack-blocks--layout0}
\end{figure*}

\begin{figure*}[p]
  \centering
  \captionsetup{font=footnotesize,skip=1pt}
  \includegraphics[width=\textwidth]{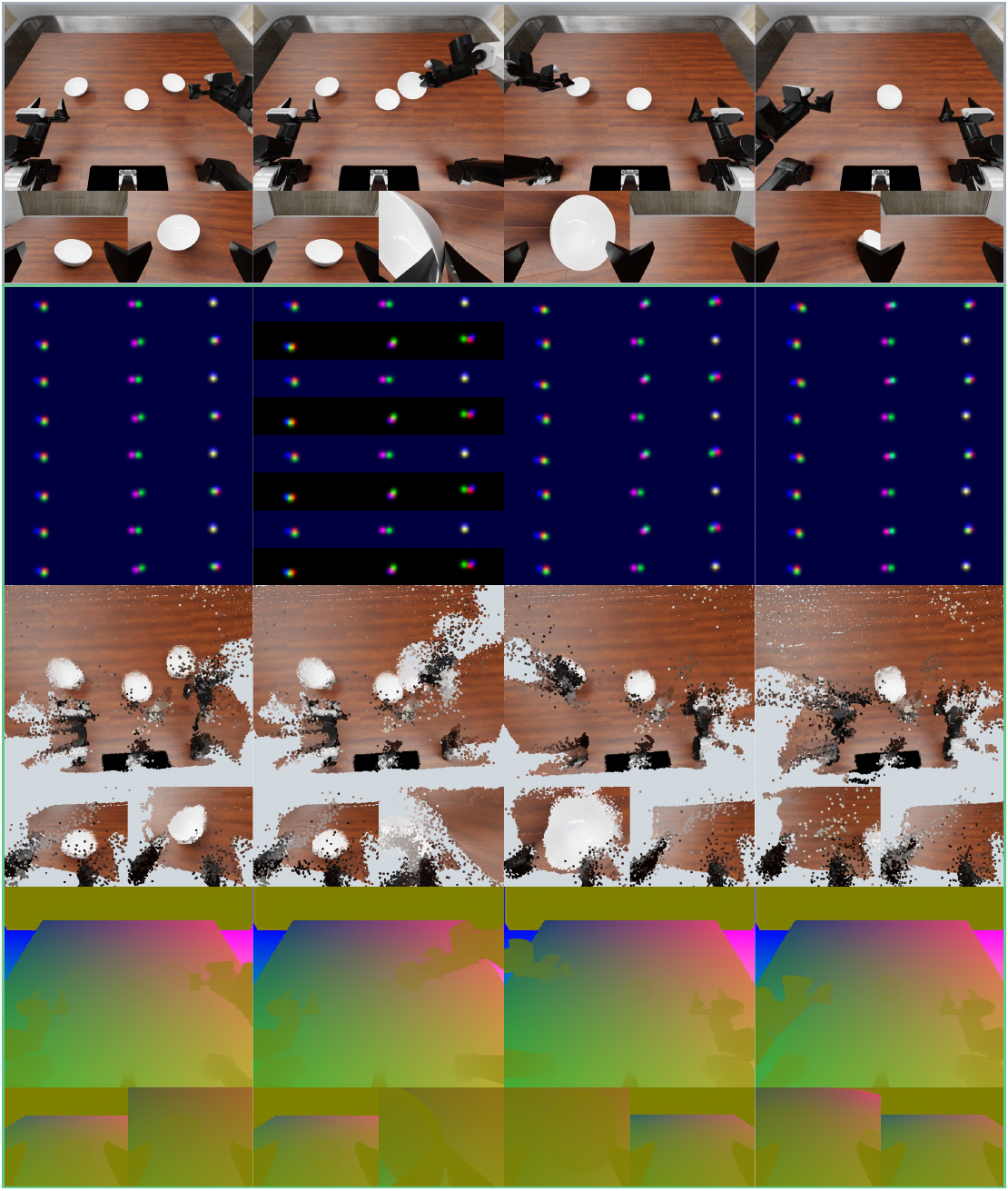}
  \caption{\textbf{Closed-loop execution on Stack Bowls.} Columns show control steps 16, 88, 184, and 308 from left to right. The gray border indicates observed RGB frames, while the green border groups predicted action videos, colored point clouds, and raw point maps, arranged from top to bottom. RGB and geometry panels show the head view above the left and right wrist views.}
  \label{fig:supp-execution-stack-bowls--layout0}
\end{figure*}

\begin{figure*}[p]
  \centering
  \captionsetup{font=footnotesize,skip=1pt}
  \includegraphics[width=\textwidth]{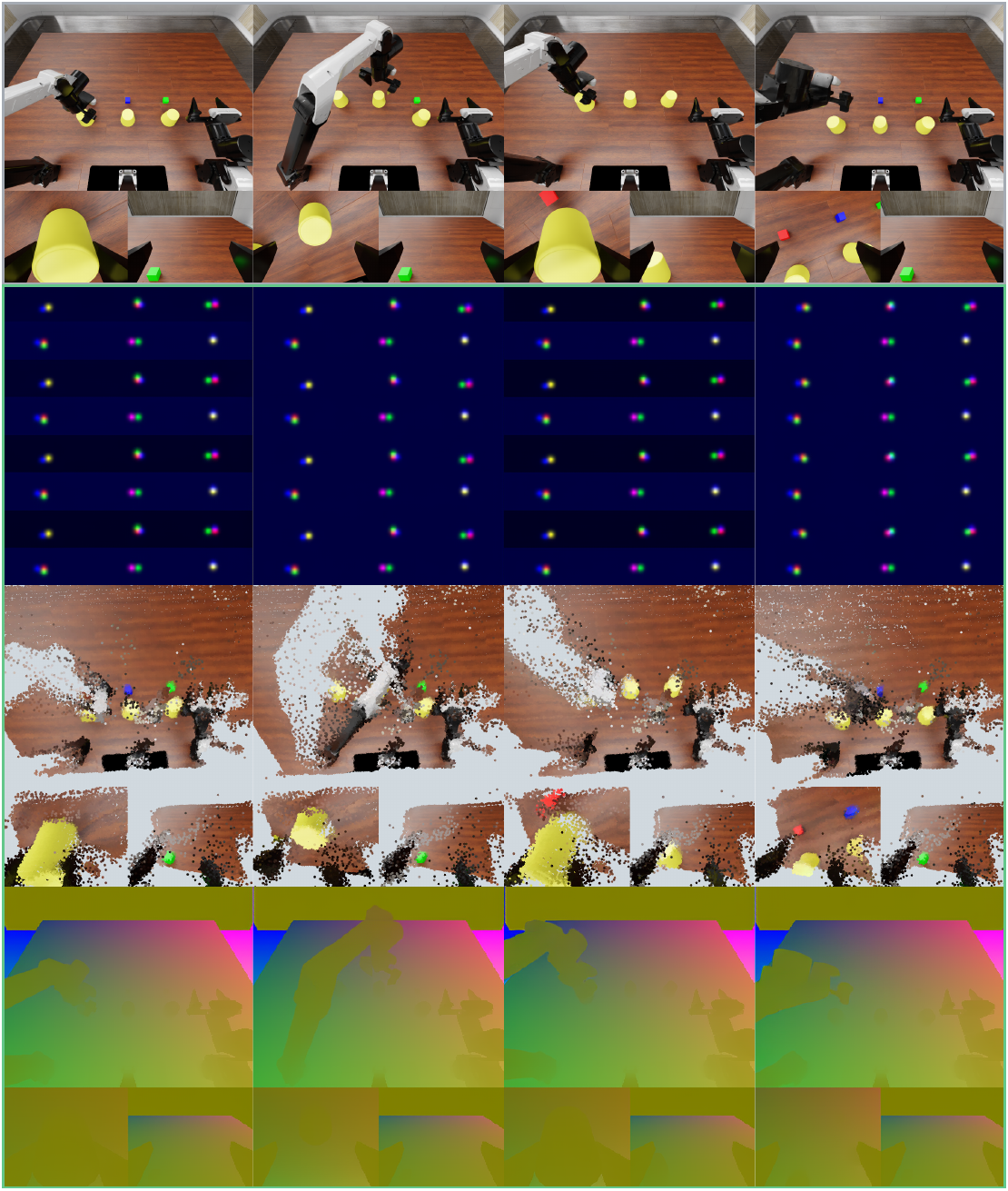}
  \caption{\textbf{Closed-loop execution on Cover Blocks.} Columns show control steps 32, 160, 324, and 540 from left to right. The gray border indicates observed RGB frames, while the green border groups predicted action videos, colored point clouds, and raw point maps, arranged from top to bottom. RGB and geometry panels show the head view above the left and right wrist views.}
  \label{fig:supp-execution-cover-blocks--layout0}
\end{figure*}

\begin{figure*}[p]
  \centering
  \captionsetup{font=footnotesize,skip=1pt}
  \includegraphics[width=\textwidth]{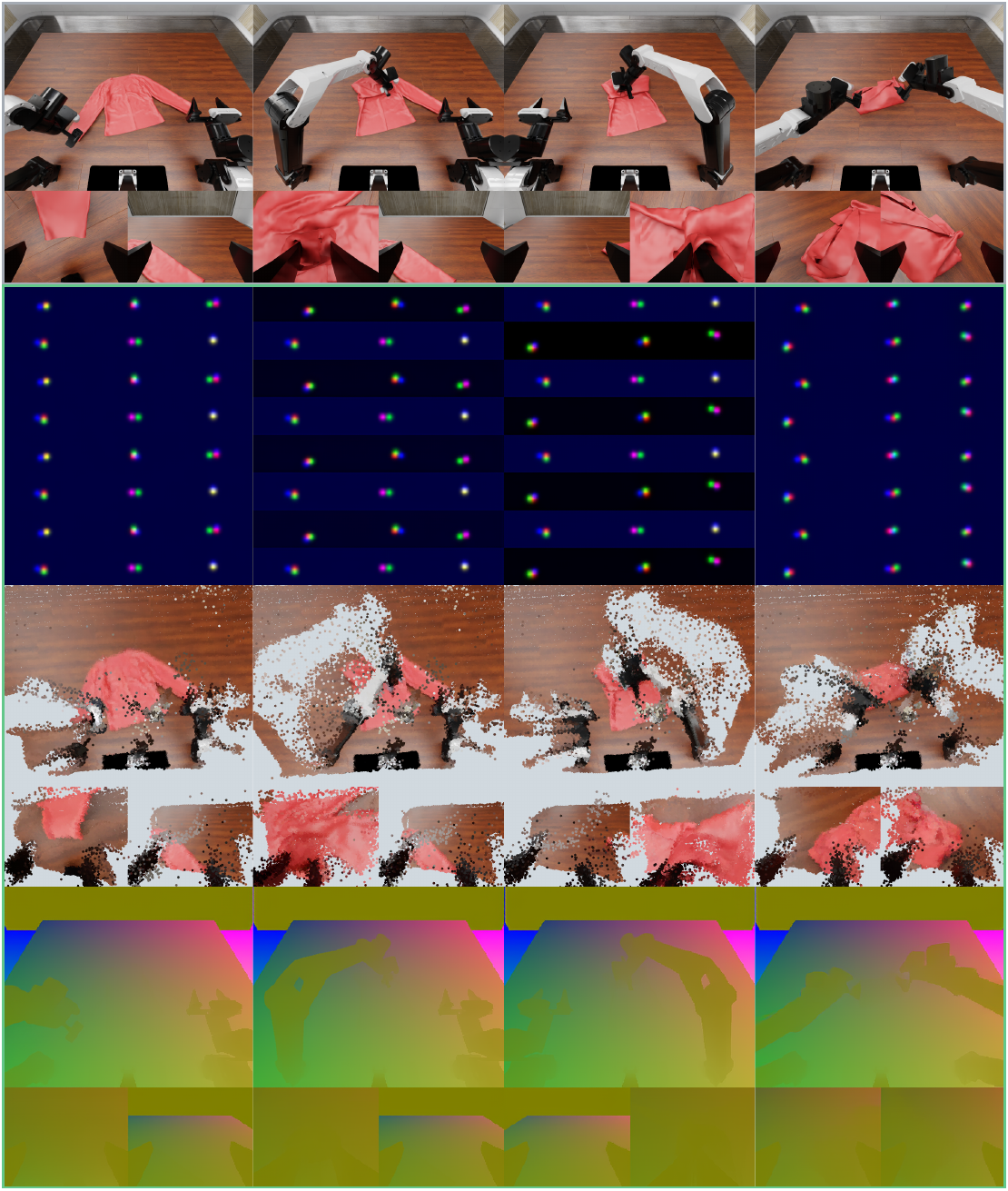}
  \caption{\textbf{Closed-loop execution on Fold Clothes.} Columns show control steps 16, 84, 172, and 284 from left to right. The gray border indicates observed RGB frames, while the green border groups predicted action videos, colored point clouds, and raw point maps, arranged from top to bottom. RGB and geometry panels show the head view above the left and right wrist views.}
  \label{fig:supp-execution-fold-clothes--layout0}
\end{figure*}

Figures~\ref{fig:supp-acwm-moderate-059-new-trajectory}--\ref{fig:supp-acwm-larger-168-new-trajectory} compare ACWM predictions along perturbed trajectories. UniWAVE produces more accurate visual predictions under OOD, task-irrelevant action conditions. In the Stack Blocks wrist view at step 32, UniWAVE predicts the purple block closer to its recorded position, while DreamDojo and Cosmos place it lower. The closed-loop examples (Figs.~\ref{fig:supp-execution-stack-blocks--layout0}--\ref{fig:supp-execution-fold-clothes--layout0}) further illustrate how the predicted geometry follows the executed arm motions.

\section{Discussion}
\label{appendix:discussion}

\subsection{Future Directions}
We see several promising directions for extending UniWAVE. Despite achieving strong performance without embodied pretraining, UniWAVE may further benefit from large-scale pretraining. By bringing action and video representations into closer alignment, our architecture could enable more effective learning of their underlying relationships from large-scale data. Moreover, the general and transferable nature of our pixel-space action representation offers the potential for learning across diverse robotic settings. Another promising direction is to jointly train policy generation, action-conditioned world modeling, and inverse dynamics within the UniWAVE framework, enabling a more causality-aware understanding of world dynamics and potentially improving policies through imagined interactions.

\subsection{Limitations}
Although our action video representation achieves accurate and robust action recovery, its current design still contains some redundancy and inefficient use of image space, leaving room for further improvement. In addition, while UniWAVE achieves inference latency comparable to or even lower than existing WAMs, its efficiency could be further improved through fewer denoising steps, model distillation, and other acceleration techniques.

\FloatBarrier

\ifUWSuppHasCitations
\clearpage
{
  \small
  \renewcommand{\refname}{Supplementary References}

}
\fi


{
  \small
  \begin{thebibliography}{58}
\providecommand{\natexlab}[1]{#1}
\providecommand{\url}[1]{\texttt{#1}}
\expandafter\ifx\csname urlstyle\endcsname\relax
  \providecommand{\doi}[1]{doi: #1}\else
  \providecommand{\doi}{doi: \begingroup \urlstyle{rm}\Url}\fi

\bibitem[Agarwal et~al.(2025)Agarwal, Ali, Bala, Balaji, Barker, Cai, Chattopadhyay, Chen, Cui, Ding, et~al.]{agarwal2025cosmos}
Niket Agarwal, Arslan Ali, Maciej Bala, Yogesh Balaji, Erik Barker, Tiffany Cai, Prithvijit Chattopadhyay, Yongxin Chen, Yin Cui, Yifan Ding, et~al.
\newblock Cosmos world foundation model platform for physical ai.
\newblock \emph{arXiv preprint arXiv:2501.03575}, 2025.

\bibitem[Alzayer et~al.(2026)Alzayer, Huang, Chen, Luey, Zhang, Agrawala, Wetzstein, Fei-Fei, Du, Wu, et~al.]{alzayer2026masked}
Hadi Alzayer, Wenlong Huang, Haonan Chen, Christopher Luey, Lvmin Zhang, Maneesh Agrawala, Gordon Wetzstein, Li Fei-Fei, Yilun Du, Jiajun Wu, et~al.
\newblock Masked visual actions for unified world modeling.
\newblock \emph{arXiv preprint arXiv:2607.19343}, 2026.

\bibitem[Bao et~al.(2023)Bao, Nie, Xue, Li, Pu, Wang, Yue, Cao, Su, and Zhu]{bao2023one}
Fan Bao, Shen Nie, Kaiwen Xue, Chongxuan Li, Shi Pu, Yaole Wang, Gang Yue, Yue Cao, Hang Su, and Jun Zhu.
\newblock One transformer fits all distributions in multi-modal diffusion at scale.
\newblock In \emph{International Conference on Machine Learning}, pages 1692--1717. PMLR, 2023.

\bibitem[Bi et~al.(2026)Bi, Tan, Xie, Wang, Huang, Liu, Zhao, Feng, Xiang, Rong, et~al.]{bi2026motus}
Hongzhe Bi, Hengkai Tan, Shenghao Xie, Zeyuan Wang, Shuhe Huang, Haitian Liu, Ruowen Zhao, Yao Feng, Chendong Xiang, Yinze Rong, et~al.
\newblock Motus: A unified latent action world model.
\newblock In \emph{Proceedings of the IEEE/CVF Conference on Computer Vision and Pattern Recognition}, pages 35101--35113, 2026.

\bibitem[Bjorck et~al.(2025)Bjorck, Casta{\~n}eda, Cherniadev, Da, Ding, Fan, Fang, Fox, Hu, Huang, et~al.]{bjorck2025gr00t}
Johan Bjorck, Fernando Casta{\~n}eda, Nikita Cherniadev, Xingye Da, Runyu Ding, Linxi Fan, Yu Fang, Dieter Fox, Fengyuan Hu, Spencer Huang, et~al.
\newblock Gr00t n1: An open foundation model for generalist humanoid robots.
\newblock \emph{arXiv preprint arXiv:2503.14734}, 2025.

\bibitem[Cai et~al.(2026{\natexlab{a}})Cai, Ling, Chu, Liu, Kang, Liang, Xu, Mao, Zhang, Yang, et~al.]{cai2026aha}
Jisong Cai, Long Ling, Shiwei Chu, Zhongshan Liu, Jiayue Kang, Zhixuan Liang, Wenjie Xu, Yinan Mao, Weinan Zhang, Xiaokang Yang, et~al.
\newblock Aha-wam: Asynchronous horizon-adaptive world-action modeling with observation-guided context routing.
\newblock \emph{arXiv preprint arXiv:2606.09811}, 2026{\natexlab{a}}.

\bibitem[Cai et~al.(2026{\natexlab{b}})Cai, Guo, He, Jin, Li, Lin, Liu, Liu, Ma, Ma, et~al.]{cai2026xiaomi}
Rui Cai, Jun Guo, Xinze He, Piaopiao Jin, Jie Li, Bingxuan Lin, Futeng Liu, Wei Liu, Fei Ma, Kun Ma, et~al.
\newblock Xiaomi-robotics-0: An open-sourced vision-language-action model with real-time execution.
\newblock \emph{arXiv preprint arXiv:2602.12684}, 2026{\natexlab{b}}.

\bibitem[Chen et~al.(2026{\natexlab{a}})Chen, Song, Wang, Zhou, Gong, Fan, Zhou, Yan, Li, Yu, et~al.]{chen2026uniwam}
Jiayi Chen, Wenxuan Song, Jingbo Wang, Shuai Zhou, Xicheng Gong, Zehua Fan, Ziyang Zhou, Haodong Yan, Fuhao Li, Qize Yu, et~al.
\newblock Uniwam: Unified world-action model.
\newblock \emph{arXiv preprint arXiv:2610.02054}, 2026{\natexlab{a}}.

\bibitem[Chen et~al.(2026{\natexlab{b}})Chen, Wang, Chen, Chen, Gao, Tang, Li, Liu, Yao, Li, et~al.]{chen2026lawam}
Jialei Chen, Kai Wang, Kang Chen, Shuaihang Chen, Feng Gao, Wenhao Tang, Zhiyuan Li, Weilin Liu, Zhuyu Yao, Boxun Li, et~al.
\newblock Lawam: Latent world action models for efficient dynamics-aware robot policies.
\newblock \emph{arXiv preprint arXiv:2606.15768}, 2026{\natexlab{b}}.

\bibitem[Chen et~al.(2026{\natexlab{c}})Chen, Yang, Tang, Huo, Lin, Wu, Liu, Chen, Zheng, Yuan, et~al.]{chen2026abot}
Ronghan Chen, Yandan Yang, Zuojin Tang, Dongjie Huo, Tong Lin, Haoning Wu, Haoyun Liu, Yuzhi Chen, Lulu Zheng, Botai Yuan, et~al.
\newblock Abot-m0. 5: Unified mobility-and-manipulation world action model.
\newblock \emph{arXiv preprint arXiv:2607.00678}, 2026{\natexlab{c}}.

\bibitem[Chen et~al.(2025)Chen, Chen, Chen, Cai, Liu, Li, Liang, Lin, Ge, Gu, et~al.]{chen2025robotwin}
Tianxing Chen, Zanxin Chen, Baijun Chen, Zijian Cai, Yibin Liu, Zixuan Li, Qiwei Liang, Xianliang Lin, Yiheng Ge, Zhenyu Gu, et~al.
\newblock Robotwin 2.0: A scalable data generator and benchmark with strong domain randomization for robust bimanual robotic manipulation.
\newblock \emph{arXiv preprint arXiv:2506.18088}, 2025.

\bibitem[Chen et~al.(2026{\natexlab{d}})Chen, Chen, Li, Tang, Su, Lu, Wan, Chen, Liu, Yan, et~al.]{chen2026robodojo}
Tianxing Chen, Yue Chen, Zixuan Li, Junyuan Tang, Kailun Su, Haoran Lu, Weijie Wan, Baijun Chen, Songling Liu, Haowen Yan, et~al.
\newblock Robodojo: A unified sim-and-real benchmark for comprehensive evaluation of generalist robot manipulation policies.
\newblock \emph{arXiv preprint arXiv:2607.04434}, 2026{\natexlab{d}}.

\bibitem[Community(2026)]{community2026starvla}
StarVLA Community.
\newblock Starvla: A lego-like codebase for vision-language-action model developing.
\newblock \emph{arXiv preprint arXiv:2604.05014}, 2026.

\bibitem[{Dexmal Team}(2026)]{dexmal2026dm05}
{Dexmal Team}.
\newblock {DM0.5}: An open-world foundation model for general-purpose embodied intelligence, 2026.

\bibitem[Gao et~al.(2026{\natexlab{a}})Gao, Yang, Xu, Chen, and Wang]{gao2026lome}
Quankai Gao, Jiawei Yang, Qiangeng Xu, Le Chen, and Yue Wang.
\newblock Lome: Learning human-object manipulation with action-conditioned egocentric world model.
\newblock \emph{arXiv preprint arXiv:2603.27449}, 2026{\natexlab{a}}.

\bibitem[Gao et~al.(2026{\natexlab{b}})Gao, Liang, Zheng, Malik, Ye, Yu, Tseng, Dong, Mo, Lin, et~al.]{gao2026dreamdojo}
Shenyuan Gao, William Liang, Kaiyuan Zheng, Ayaan Malik, Seonghyeon Ye, Sihyun Yu, Wei-Cheng Tseng, Yuzhu Dong, Kaichun Mo, Chen-Hsuan Lin, et~al.
\newblock Dreamdojo: A generalist robot world model from large-scale human videos.
\newblock \emph{arXiv preprint arXiv:2602.06949}, 2026{\natexlab{b}}.

\bibitem[Gu et~al.(2026)Gu, Yu, Zhang, Lin, Zhang, Wang, Jin, Xie, Jiang, and Wang]{gu2026geniworld}
Chenghao Gu, Hanyang Yu, Jingbo Zhang, Haitao Lin, Wenyao Zhang, Jinghe Wang, Hanglei Jin, Shuzhao Xie, Jingyan Jiang, and Zhi Wang.
\newblock Geniworld: A generalizable interactive world model for robotic manipulation via visual actions.
\newblock \emph{arXiv preprint arXiv:2608.06332}, 2026.

\bibitem[Guo et~al.(2026{\natexlab{a}})Guo, Li, Li, Chen, Sun, Su, Wang, Zhang, Li, and Liu]{guo2026unified}
Jun Guo, Qiwei Li, Peiyan Li, Zilong Chen, Nan Sun, Yifei Su, Heyun Wang, Yuan Zhang, Xinghang Li, and Huaping Liu.
\newblock Unified 4d world action modeling from video priors with asynchronous denoising.
\newblock \emph{arXiv preprint arXiv:2604.26694}, 2026{\natexlab{a}}.

\bibitem[Guo et~al.(2026{\natexlab{b}})Guo, Yan, Zhong, Zhang, Yang, Lu, Chen, Wang, Deng, Yang, et~al.]{guo2026video}
Yanjiang Guo, Haodong Yan, Zhide Zhong, Zhongru Zhang, Qingyuan Yang, Qingzhou Lu, Xiaoyu Chen, Yen-Jen Wang, Shuying Deng, Chenghan Yang, et~al.
\newblock Video prediction policy 2: Predict better, act better.
\newblock \emph{arXiv preprint arXiv:2610.10270}, 2026{\natexlab{b}}.

\bibitem[He et~al.(2016)He, Zhang, Ren, and Sun]{he2016deep}
Kaiming He, Xiangyu Zhang, Shaoqing Ren, and Jian Sun.
\newblock Deep residual learning for image recognition.
\newblock In \emph{Proceedings of the IEEE conference on computer vision and pattern recognition}, pages 770--778, 2016.

\bibitem[Intelligence et~al.(2025)Intelligence, Black, Brown, Darpinian, Dhabalia, Driess, Esmail, Equi, Finn, Fusai, et~al.]{intelligence2025pi_}
Physical Intelligence, Kevin Black, Noah Brown, James Darpinian, Karan Dhabalia, Danny Driess, Adnan Esmail, Michael Equi, Chelsea Finn, Niccolo Fusai, et~al.
\newblock {$\pi_{0.5}$: A Vision-Language-Action Model with Open-World Generalization}.
\newblock \emph{arXiv preprint arXiv:2504.16054}, 2025.

\bibitem[Jiang et~al.()Jiang, Yuan, Liu, Lu, Cui, Liu, Cheng, Gao, Xu, and Zhao]{jiang2509galaxea}
Tao Jiang, Tianyuan Yuan, Yicheng Liu, Chenhao Lu, Jianning Cui, Xiao Liu, Shuiqi Cheng, Jiyang Gao, Huazhe Xu, and Hang Zhao.
\newblock Galaxea open-world dataset and g0 dual-system vla model, 2025.
\newblock \emph{URL https://arxiv. org/abs/2509.00576}.

\bibitem[Jiang et~al.(2025)Jiang, Chen, Huang, Chen, Zhou, Liao, He, Liu, Li, Yao, et~al.]{jiang2025enerverse}
Yuxin Jiang, Shengcong Chen, Siyuan Huang, Liliang Chen, Pengfei Zhou, Yue Liao, Xindong He, Chiming Liu, Hongsheng Li, Maoqing Yao, et~al.
\newblock Enerverse-ac: Envisioning embodied environments with action condition.
\newblock \emph{arXiv preprint arXiv:2505.09723}, 2025.

\bibitem[Kim et~al.(2026{\natexlab{a}})Kim, Kim, Cha, and Joo]{kim2026robot}
Byungjun Kim, Taeksoo Kim, Hyunsoo Cha, and Hanbyul Joo.
\newblock Robot-factored world models via robot rendering.
\newblock \emph{arXiv preprint arXiv:2607.22535}, 2026{\natexlab{a}}.

\bibitem[Kim et~al.(2026{\natexlab{b}})Kim, Gao, Lin, Lin, Ge, Lam, Liang, Song, Liu, Finn, et~al.]{kim2026cosmos}
Moo~Jin Kim, Yihuai Gao, Tsung-Yi Lin, Yen-Chen Lin, Yunhao Ge, Grace Lam, Percy Liang, Shuran Song, Ming-Yu Liu, Chelsea Finn, et~al.
\newblock Cosmos policy: Fine-tuning video models for visuomotor control and planning.
\newblock \emph{arXiv preprint arXiv:2601.16163}, 2026{\natexlab{b}}.

\bibitem[Li et~al.(2026{\natexlab{a}})Li, Song, Zhao, Wang, Ding, Wang, Zeng, and Li]{li2026spatial}
Fuhao Li, Wenxuan Song, Han Zhao, Jingbo Wang, Pengxiang Ding, Donglin Wang, Long Zeng, and Haoang Li.
\newblock Spatial forcing: Implicit spatial representation alignment for vision-language-action model.
\newblock In \emph{International Conference on Learning Representations}, pages 132324--132345, 2026{\natexlab{a}}.

\bibitem[Li et~al.(2026{\natexlab{b}})Li, Zhang, Luo, Yang, Wang, Han, Yu, Gao, Xue, Zhu, et~al.]{li2026causal}
Lin Li, Qihang Zhang, Yiming Luo, Shuai Yang, Ruilin Wang, Fei Han, Mingrui Yu, Zelin Gao, Nan Xue, Xing Zhu, et~al.
\newblock Causal world modeling for robot control.
\newblock \emph{arXiv preprint arXiv:2601.21998}, 2026{\natexlab{b}}.

\bibitem[Lipman et~al.(2022)Lipman, Chen, Ben-Hamu, Nickel, and Le]{lipman2022flow}
Yaron Lipman, Ricky~TQ Chen, Heli Ben-Hamu, Maximilian Nickel, and Matt Le.
\newblock Flow matching for generative modeling.
\newblock \emph{arXiv preprint arXiv:2210.02747}, 2022.

\bibitem[Liu et~al.(2026)Liu, Dong, Ye, Yuan, Jiang, Yang, Cao, Liu, Sun, Guo, et~al.]{liu2026g0}
Yicheng Liu, Zibin Dong, Baijun Ye, Tianyuan Yuan, Tao Jiang, Anqi Yang, Shicheng Cao, Haonan Liu, Yue Sun, Zihan Guo, et~al.
\newblock G0. 5: One autoregressive stream for robot reasoning and action.
\newblock \emph{arXiv preprint arXiv:2608.11739}, 2026.

\bibitem[Loshchilov and Hutter(2017)]{loshchilov2017decoupled}
Ilya Loshchilov and Frank Hutter.
\newblock Decoupled weight decay regularization.
\newblock \emph{arXiv preprint arXiv:1711.05101}, 2017.

\bibitem[Ma et~al.(2026{\natexlab{a}})Ma, Li, Tu, Liang, Lv, Deng, Tang, Yang, Bian, Cao, et~al.]{ma2026open}
Juncheng Ma, Jiaxin Li, Jiankai Tu, Bo Liang, Guodong Lv, Yufan Deng, Junzhe Tang, Liangzhu Yang, Chen Bian, Zicong Cao, et~al.
\newblock Open-humanscale: An open recipe for scaling human and robot experience for embodied foundation models.
\newblock \emph{arXiv preprint arXiv:2611.06817}, 2026{\natexlab{a}}.

\bibitem[Ma et~al.(2026{\natexlab{b}})Ma, Liao, Wang, Wang, Feng, Hu, Bao, Xi, Gan, Wang, et~al.]{ma2026scaling}
Shuailei Ma, Jiaqi Liao, Xinyang Wang, Jingjing Wang, Chaoran Feng, Zijing Hu, Chong Bao, Zichen Xi, Yuqi Gan, Weisen Wang, et~al.
\newblock Scaling mixture-of-experts video pretraining for embodied intelligence.
\newblock \emph{arXiv preprint arXiv:2607.07675}, 2026{\natexlab{b}}.

\bibitem[Miao et~al.(2026)Miao, Li, Fang, Song, Wang, Zhang, Wang, Li, He, Wei, et~al.]{miao2026internw0}
Xingyu Miao, Zizun Li, Baole Fang, Kaiwen Song, Tenghui Wang, Hanxue Zhang, Yating Wang, Xudong Li, Yuping He, Xueyuan Wei, et~al.
\newblock Internw0-$∆ $: A world action model bridging predictive dynamics and actions with 20k+ hours of open data.
\newblock \emph{arXiv e-prints}, pages arXiv--2609, 2026.

\bibitem[Ni et~al.(2026)Ni, Zhou, Zhou, Liu, Wang, Zhu, Wang, Deng, Ye, Li, et~al.]{ni2026gigaworld}
Chaojun Ni, Xinyu Zhou, Yukun Zhou, Jingyu Liu, Xiaofeng Wang, Zheng Zhu, Yang Wang, Qiuping Deng, Yun Ye, Hao Li, et~al.
\newblock Gigaworld-policy: An efficient action-centered world--action model.
\newblock In \emph{European Conference on Computer Vision}, pages 315--333. Springer, 2026.

\bibitem[Team et~al.(2026{\natexlab{a}})Team, Ye, Sun, Jin, Cheng, Shi, Shang, Zhang, Huang, Wang, et~al.]{team2026gigabrain}
GigaBrain Team, Angen Ye, Axiang Sun, Can Jin, Chenxi Cheng, Chong Shi, Dengke Shang, Dingqian Zhang, Guan Huang, Guangqiang Wang, et~al.
\newblock Gigabrain-0.7: Scaling embodied foundation models to emergent capabilities with a three-system architecture.
\newblock \emph{arXiv preprint arXiv:2608.15875}, 2026{\natexlab{a}}.

\bibitem[Team et~al.(2026{\natexlab{b}})Team, Guo, Jin, Li, Li, Li, Liu, Peng, Qin, Su, et~al.]{team2026xiaomi}
Xiaomi~Robotics Team, Jun Guo, Piaopiao Jin, Jason Li, Peiyan Li, Yingyan Li, Futeng Liu, Wanli Peng, Optimus Qin, Yifei Su, et~al.
\newblock Xiaomi-robotics-1: Scaling vision-language-action models with over 100k hours of real-world trajectories.
\newblock \emph{arXiv preprint arXiv:2607.15330}, 2026{\natexlab{b}}.

\bibitem[Unterthiner et~al.(2018)Unterthiner, Van~Steenkiste, Kurach, Marinier, Michalski, and Gelly]{unterthiner2018towards}
Thomas Unterthiner, Sjoerd Van~Steenkiste, Karol Kurach, Raphael Marinier, Marcin Michalski, and Sylvain Gelly.
\newblock Towards accurate generative models of video: A new metric \& challenges.
\newblock \emph{arXiv preprint arXiv:1812.01717}, 2018.

\bibitem[Wan et~al.(2025)Wan, Wang, Ai, Wen, Mao, Xie, Chen, Yu, Zhao, Yang, et~al.]{wan2025wan}
Team Wan, Ang Wang, Baole Ai, Bin Wen, Chaojie Mao, Chen-Wei Xie, Di Chen, Feiwu Yu, Haiming Zhao, Jianxiao Yang, et~al.
\newblock Wan: Open and advanced large-scale video generative models.
\newblock \emph{arXiv preprint arXiv:2503.20314}, 2025.

\bibitem[Wang et~al.(2025)Wang, Wen, Guo, Peng, Qin, Bao, Zhou, and Hu]{wang2025precise}
Yuang Wang, Chao Wen, Haoyu Guo, Sida Peng, Minghan Qin, Hujun Bao, Xiaowei Zhou, and Ruizhen Hu.
\newblock Precise action-to-video generation through visual action prompts.
\newblock In \emph{2025 IEEE/CVF International Conference on Computer Vision (ICCV)}, pages 12713--12724. IEEE, 2025.

\bibitem[Wang et~al.(2026)Wang, Huang, Li, Zhang, Liang, Jin, Chen, Chi, Zhou, Yu, et~al.]{wang2026openwam}
Yuran Wang, Siqiao Huang, Mingleyang Li, Chenhao Zhang, Jiaqi Liang, Weiyang Jin, Yue Chen, Xuemin Chi, Donghao Zhou, Qize Yu, et~al.
\newblock Openwam: An open, modular exploration towards systematic world-action model pretraining.
\newblock \emph{arXiv preprint arXiv:2609.07398}, 2026.

\bibitem[Wang et~al.(2004)Wang, Bovik, Sheikh, and Simoncelli]{wang2004image}
Zhou Wang, Alan~C Bovik, Hamid~R Sheikh, and Eero~P Simoncelli.
\newblock Image quality assessment: from error visibility to structural similarity.
\newblock \emph{IEEE transactions on image processing}, 13\penalty0 (4):\penalty0 600--612, 2004.

\bibitem[Xu et~al.(2026)Xu, Zhang, Zhou, Zhu, Shen, Yang, and Xu]{xu2026next}
Gangwei Xu, Qihang Zhang, Jiaming Zhou, Xing Zhu, Yujun Shen, Xin Yang, and Yinghao Xu.
\newblock Next forcing: Causal world modeling with multi-chunk prediction.
\newblock \emph{arXiv preprint arXiv:2606.11187}, 2026.

\bibitem[Yan et~al.(2026)Yan, Liu, Fan, Cai, Liao, Zhang, and Fox]{yan2026flex}
Ge Yan, Jinghao Liu, Yuzhi Fan, Lei Cai, Minwen Liao, Jesse Zhang, and Dieter Fox.
\newblock {Flex-$\pi$: A Multi-Stream World-Action Model with Compute Flexibility}.
\newblock \emph{arXiv preprint arXiv:2608.10860}, 2026.

\bibitem[Yang et~al.(2026{\natexlab{a}})Yang, Tu, Yang, Mao, Dong, Chen, Peng, Xiong, Cao, Dai, et~al.]{yang2026eventvla}
Ganlin Yang, Zhangzheng Tu, Yuqiang Yang, Sitong Mao, Junyi Dong, Tianxing Chen, Jiaqi Peng, Jing Xiong, Jiafei Cao, Jifeng Dai, et~al.
\newblock Eventvla: Event-driven visual evidence memory for long-horizon vision-language-action policies.
\newblock \emph{arXiv preprint arXiv:2606.20092}, 2026{\natexlab{a}}.

\bibitem[Yang et~al.(2026{\natexlab{b}})Yang, Song, Wang, Sheng, Fang, Zhou, He, Yan, Chen, Sun, et~al.]{yang20264d}
Lishan Yang, Wenxuan Song, Xi Wang, Pingyue Sheng, Zheng Fang, Ziyang Zhou, Junjie He, Haodong Yan, Jiayi Chen, Nan Sun, et~al.
\newblock 4d-wam: Infusing spatiotemporal awareness into world action models through trajectory fields.
\newblock \emph{arXiv preprint arXiv:2608.08023}, 2026{\natexlab{b}}.

\bibitem[Ye et~al.(2026{\natexlab{a}})Ye, Gao, Yang, Zheng, Wang, Chen, Chen, Chen, Liu, and Jia]{ye2026starvla}
Jinhui Ye, Ning Gao, Senqiao Yang, Jinliang Zheng, Zixuan Wang, Yuxin Chen, Pengguang Chen, Yilun Chen, Shu Liu, and Jiaya Jia.
\newblock Starvla-$\alpha$: Reducing complexity in vision-language-action systems.
\newblock In \emph{European Conference on Computer Vision}, pages 351--369. Springer, 2026{\natexlab{a}}.

\bibitem[Ye et~al.(2026{\natexlab{b}})Ye, Ge, Zheng, Gao, Yu, Kurian, Indupuru, Tan, Zhu, Xiang, et~al.]{ye2026world}
Seonghyeon Ye, Yunhao Ge, Kaiyuan Zheng, Shenyuan Gao, Sihyun Yu, George Kurian, Suneel Indupuru, You~Liang Tan, Chuning Zhu, Jiannan Xiang, et~al.
\newblock World action models are zero-shot policies.
\newblock \emph{arXiv preprint arXiv:2602.15922}, 2026{\natexlab{b}}.

\bibitem[Yuan et~al.(2026{\natexlab{a}})Yuan, Liang, Chen, Wang, Li, Lin, Huang, Lei, Zhang, Zhang, et~al.]{yuan2026qwen}
Haoqi Yuan, Zhixuan Liang, Anzhe Chen, Ye Wang, Haoyang Li, Pei Lin, Yiyang Huang, Zixing Lei, Tong Zhang, Jiazhao Zhang, et~al.
\newblock Qwen-robotmanip technical report: Alignment unlocks scale for robotic manipulation foundation models.
\newblock \emph{arXiv preprint arXiv:2606.17846}, 2026{\natexlab{a}}.

\bibitem[Yuan et~al.(2026{\natexlab{b}})Yuan, Dong, Liu, and Zhao]{yuan2026fast}
Tianyuan Yuan, Zibin Dong, Yicheng Liu, and Hang Zhao.
\newblock Fast-wam: Do world action models need test-time future imagination?
\newblock \emph{arXiv preprint arXiv:2603.16666}, 2026{\natexlab{b}}.

\bibitem[Zhang et~al.(2026{\natexlab{a}})Zhang, Xiang, Lin, Huang, Wang, Zhong, Dong, Wu, Rao, Zhang, et~al.]{zhang2026hy}
He Zhang, Lingzhu Xiang, Haitao Lin, Zeyu Huang, Minghui Wang, Dingyan Zhong, Yubo Dong, Yihao Wu, Yongming Rao, Dongsheng Zhang, et~al.
\newblock Hy-embodied-0.5-vla: From vision-language-action models to a real-world robot learning stack.
\newblock \emph{arXiv preprint arXiv:2606.14409}, 2026{\natexlab{a}}.

\bibitem[Zhang et~al.(2026{\natexlab{b}})Zhang, Li, Zhang, Yang, Luo, Li, Wang, Wang, Shao, Xu, et~al.]{zhang2026native}
Qihang Zhang, Lin Li, Luyao Zhang, Shuai Yang, Yiming Luo, Shuaiting Li, Ruilin Wang, Junke Wang, Jiahao Shao, Gangwei Xu, et~al.
\newblock Native video-action pretraining for generalizable robot control.
\newblock \emph{arXiv preprint arXiv:2607.08639}, 2026{\natexlab{b}}.

\bibitem[Zhang et~al.(2018)Zhang, Isola, Efros, Shechtman, and Wang]{zhang2018unreasonable}
Richard Zhang, Phillip Isola, Alexei~A Efros, Eli Shechtman, and Oliver Wang.
\newblock The unreasonable effectiveness of deep features as a perceptual metric.
\newblock In \emph{2018 IEEE/CVF conference on computer vision and pattern recognition}, pages 586--595. IEEE, 2018.

\bibitem[Zhang et~al.(2026{\natexlab{c}})Zhang, Zhang, Qi, Zhang, Lin, Zhang, Mu, Yang, Zeng, and Jin]{zhang2026imagewam}
Yuyang Zhang, Wenyao Zhang, Zekun Qi, He Zhang, Haitao Lin, Jingbo Zhang, Yao Mu, Xiaokang Yang, Wenjun Zeng, and Xin Jin.
\newblock Imagewam: Do world action models really need video generation, or just image editing?
\newblock \emph{arXiv preprint arXiv:2606.19531}, 2026{\natexlab{c}}.

\bibitem[Zhao et~al.(2026)Zhao, Zhao, Li, Gong, Li, Huang, Li, Zhao, and Li]{zhao2026rynnworld}
Haoyu Zhao, Xingyue Zhao, Hangyu Li, Biao Gong, Kehan Li, Siteng Huang, Xin Li, Deli Zhao, and Zhongyu Li.
\newblock Rynnworld-teleop: An action-conditioned world model for digital teleoperation.
\newblock \emph{arXiv preprint arXiv:2607.06558}, 2026.

\bibitem[Zhen et~al.(2026)Zhen, Gao, Sun, Zhao, Yang, Du, Guo, Wang, Qiao, and Gan]{zhen2026action}
Haoyu Zhen, Zixian Gao, Qiao Sun, Yilin Zhao, Yuncong Yang, Yilun Du, Pengsheng Guo, Tsun-Hsuan Wang, Yi-Ling Qiao, and Chuang Gan.
\newblock Action images: End-to-end policy learning via multiview video generation.
\newblock \emph{arXiv preprint arXiv:2604.06168}, 2026.

\bibitem[Zheng et~al.(2026)Zheng, Li, Wang, Liu, Kang, Feng, Zheng, Zou, Chen, Zeng, et~al.]{zheng2026x}
Jinliang Zheng, Jianxiong Li, Zhihao Wang, Dongxiu Liu, Xirui Kang, Yuchun Feng, Yinan Zheng, Jiayin Zou, Yilun Chen, Jia Zeng, et~al.
\newblock X-vla: Soft-prompted transformer as scalable cross-embodiment vision-language-action model.
\newblock In \emph{International Conference on Learning Representations}, pages 60580--60606, 2026.

\bibitem[Zheng et~al.(2024)Zheng, Peng, Yang, Shen, Li, Liu, Zhou, Li, and You]{zheng2024open}
Zangwei Zheng, Xiangyu Peng, Tianji Yang, Chenhui Shen, Shenggui Li, Hongxin Liu, Yukun Zhou, Tianyi Li, and Yang You.
\newblock Open-sora: Democratizing efficient video production for all.
\newblock \emph{arXiv preprint arXiv:2412.20404}, 2024.

\bibitem[Zhu et~al.(2025)Zhu, Wu, Guo, Liu, Cheang, and Kong]{zhu2025irasim}
Fangqi Zhu, Hongtao Wu, Song Guo, Yuxiao Liu, Chilam Cheang, and Tao Kong.
\newblock Irasim: A fine-grained world model for robot manipulation.
\newblock In \emph{2025 IEEE/CVF International Conference on Computer Vision (ICCV)}, pages 9834--9844. IEEE, 2025.

\end{thebibliography}

}
\end{document}